%% file: main.tex
\documentclass[letterpaper]{article}
\usepackage[ccby]{aaai2027}
\usepackage[hyphens]{url}
\usepackage{graphicx}
\def\UrlFont{\rm}
\usepackage{natbib}
\usepackage{caption}
\usepackage{algorithm}
\usepackage{algorithmic}
\usepackage{booktabs}
\usepackage{amsfonts}
\usepackage{amsmath}
\usepackage{amssymb}
\usepackage{array}
\usepackage{tabularx}
\usepackage{longtable}
\usepackage{multicol}
\usepackage{float}

\newcolumntype{L}[1]{>{\raggedright\arraybackslash}p{#1}}
\newcolumntype{C}[1]{>{\centering\arraybackslash}p{#1}}
\newcolumntype{M}[1]{>{\raggedright\arraybackslash}m{#1}}
\newcolumntype{N}[1]{>{\centering\arraybackslash}m{#1}}

\newenvironment{breakablealgorithm}
  {\par\medskip\hrule height 0.8pt\kern 2pt}
  {\par\nobreak\kern 2pt\nobreak\hrule height 0.8pt\par\medskip}

\pdfcatalog{/PageMode /UseOutlines}

\title{TabPFN-Informed Priors for High-Dimensional Bayesian Optimization}
\author{Ruinan Wang, Ian T. Nabney, Mohammad Golbabaee}
\affiliations{
    Department of Engineering Mathematics, University of Bristol, United Kingdom\\
    \{zg21696, in17746, an22148\}@bristol.ac.uk
}

\begin{document}
\pdfoutline goto page 1 {/Fit} {Main paper}

\maketitle

\begin{abstract}
Bayesian optimization has long struggled with the curse of dimensionality: in high-dimensional spaces, limited evaluations weakly constrain surrogate models and make performance depend heavily on structural assumptions. Recent high-dimensional BO (HDBO) methods introduce such structure through embeddings, subspaces, learned surrogates, and other restrictions, often reporting gains over standard Gaussian-process BO (GPBO). We show that these comparisons can be confounded by benchmark geometry: many analytic benchmarks commonly used in HDBO place the optimum at the origin or have optima with identical coordinate values, favoring optimizers whose candidate-generation geometry aligns with these structures. We therefore re-evaluate representative HDBO methods under a meta-tuned, 10-seed protocol on 50 shifted-weighted analytic tasks and 20 real-world high-dimensional tasks. This reassessment shows that standard GPBO can remain highly competitive: BO with dimension-scaled priors (BO-DSP), which simply scales its automatic relevance determination (ARD) lengthscale prior with ambient dimension, often matches or outperforms specialized HDBO methods. Motivated by these findings, we propose TabPFN-Informed Priors for Bayesian Optimization (TIPBO), which uses a Tabular Prior-Data Fitted Network (TabPFN) to strengthen rather than replace the GP surrogate. TIPBO converts TabPFN predictive means and input gradients into a prior-mean signal and an ARD lengthscale prior for a residual GP, preserving GP posterior uncertainty for acquisition. Against six representative baseline methods, TIPBO achieves a mean rank of 1.49 in regret-AUC across 70 benchmark tasks and ranks in the top two on 65 of 70 tasks.
\end{abstract}

\section{Introduction}

In high-dimensional Bayesian optimization (HDBO), the curse of dimensionality affects both surrogate modeling and acquisition search. As the ambient dimension grows, a fixed evaluation budget covers a vanishing fraction of the domain, leaving observations sparse and weakly informative about unexplored regions. For Gaussian process (GP) surrogates, automatic relevance determination (ARD) lengthscales and the resulting distance-based correlations become difficult to infer reliably, while acquisition optimization is itself high-dimensional \cite{jones1998efficient,snoek2012practical,shahriari2016taking,frazier2018tutorial,binois2022survey}. Many HDBO methods therefore impose structural restrictions, such as embeddings and adaptive subspaces, to make the problem tractable \cite{wang2016bayesian,papenmeier2023increasing}. Some of these restrictions shape where candidates can be generated and may align with the optimum geometry of common analytic benchmarks. A separate evaluation risk arises when specialized HDBO methods are compared against Gaussian-process BO (GPBO) baselines that retain dimension-insensitive default priors.

\begin{figure*}[t]
    \centering
    \includegraphics[width=\textwidth]{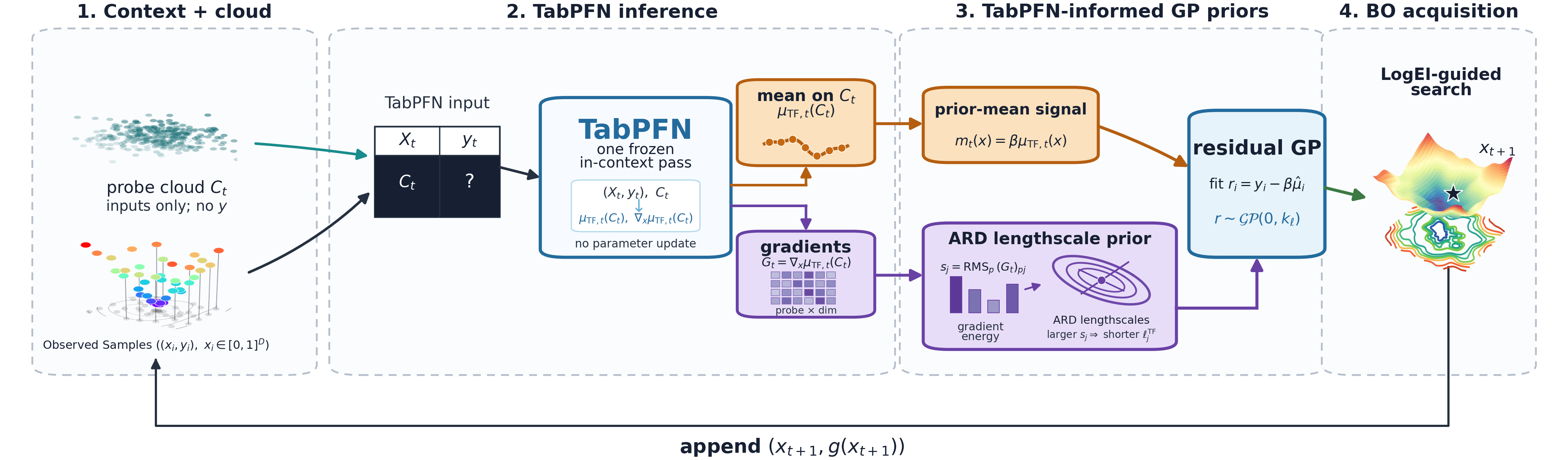}
    \caption{Overview of TIPBO. At an accepted TabPFN pulse, a frozen TabPFN V3 model is conditioned on the current observations \(\mathcal{D}_t\) and queried on a probe cloud \(C_t\). The resulting means \(\mu_{\mathrm{TF},t}(C_t)\) define the Gaussian-process (GP) prior-mean signal \(m_t(x)=\beta\mu_{\mathrm{TF},t}(x)\), while input gradients \(G_t=\nabla_x\mu_{\mathrm{TF},t}(C_t)\) are aggregated into per-dimension root-mean-square sensitivities \(s_j\) and automatic relevance determination (ARD) lengthscale priors \(\ell_j^{\mathrm{TF}}\). A residual GP fits targets formed from stored forecasts, and log expected improvement (LogEI) selects the next query.}
    \label{fig:tipbo-overview}
\end{figure*}

We begin with the benchmark-geometry risk. Many analytic benchmarks commonly used in HDBO place the optimum at the origin or assign the same optimal value to many coordinates. This geometry can favor linear embeddings that always contain the origin, sparse embeddings that tie multiple ambient coordinates to shared latent variables, and centroid-referenced candidate generators whose search regions can remain near the observed-input center. Performance on such tasks may therefore partly reflect optimizer--benchmark alignment rather than general HDBO capability.

We diagnose this effect by comparing standard analytic functions with shifted-weighted variants that move the optimum off the origin, break repeated-coordinate patterns, and induce heterogeneous sensitivities. ALEBO, BAxUS, and GIT-BO lose much of their apparent advantage on the shifted-weighted tasks, whereas BO with dimension-scaled priors (BO-DSP), standard GPBO with a dimension-scaled ARD lengthscale prior \cite{hvarfner2024vanilla}, achieves the lowest regret-AUC among the four methods \cite{letham2020reexamining,papenmeier2023increasing,yu2026gitbo}. To study the effect more broadly, we then form a 70-task suite from 50 such analytic tasks and 20 real-world HDBO tasks \cite{jamil2013literature,hansen2021coco}, and evaluate fixed configurations selected by per-task meta-tuning with shared initializations across 10 seeds.

Many HDBO studies compare against GPBO baselines whose priors and hyperparameter settings do not adapt as the ambient dimension grows. Under our protocol, BO-DSP is the strongest baseline and outperforms most specialized HDBO optimizers in aggregate. This is consistent with recent evidence that careful prior specification and lengthscale regularization make GPBO far more competitive in high dimensions than default configurations suggest \cite{hvarfner2024vanilla,papenmeier2025understanding,doumont2025still}. This does not mean that research on specialized HDBO methods is unnecessary. Rather, it raises the bar: new HDBO methods should be held to a higher and more rigorous evaluation standard, including comparison against strong, dimension-aware GPBO baselines.

The strong performance of BO-DSP suggests a more nuanced lesson: mitigating the curse of dimensionality does not necessarily require imposing explicit low-dimensional structure on the original search space or replacing the GP surrogate. Useful high-dimensional inductive bias can instead be encoded through the GP prior while retaining full-dimensional search and GP posterior uncertainty. This perspective motivates a different use of a Tabular Prior-Data Fitted Network (TabPFN), a pretrained model for in-context tabular prediction \cite{muller2022transformers}. GIT-BO replaces the GP with a frozen TabPFN, constructs an active subspace from predictive-mean gradients, and anchors candidate generation at the observed-input centroid \cite{yu2026gitbo}. We instead propose TabPFN-Informed Priors for Bayesian Optimization (TIPBO), which retains the dimension-scaled GP backbone and uses TabPFN predictive means and input gradients to provide a prior-mean signal and modulate the ARD lengthscale prior (Figure~\ref{fig:tipbo-overview}). TIPBO preserves GP posterior uncertainty for acquisition while decoupling TabPFN-derived information from candidate placement.

Our contributions are as follows.
\begin{itemize}
    \item We identify structural bias in common HDBO analytic benchmarks and introduce shifted-weighted tasks that remove origin-centered and repeated-coordinate shortcuts.
    \item We establish a 70-task analytic and real-world suite with a task-tuned, shared-initialization, 10-seed protocol that shows BO-DSP \cite{hvarfner2024vanilla} remains a strong HDBO baseline.
    \item We diagnose GIT-BO's reference-geometry dependence and introduce GIT-BO with augmented references and axis rescue (GIT-BO-AR), which improves GIT-BO but remains behind BO-DSP on most tasks.
    \item We propose TIPBO, which achieves a mean regret-AUC rank of 1.49 against six representative HDBO baselines and ranks in the top two on 65 of 70 tasks.
\end{itemize}

\section{Background and Related Work}

\paragraph{Structured high-dimensional BO.}
HDBO methods broadly address dimensionality either by restricting candidate search through low-dimensional or local geometry or by regularizing the surrogate directly in ambient space. Random-embedding methods optimize in a low-dimensional latent space and map candidates back to the ambient domain \cite{wang2016bayesian,nayebi2019framework}, with ALEBO refining the embedding and kernel geometry \cite{letham2020reexamining}. BAxUS and Bounce adapt or expand the searched representation as observations accumulate \cite{papenmeier2023increasing,papenmeier2023bounce}, while TuRBO confines acquisition search to local trust regions \cite{eriksson2019scalable}. Sparsity-inducing GP priors and additive decompositions instead regularize the ambient-space surrogate \cite{eriksson2021high,kandasamy2015high,rolland2018high,han2021tree}, and RD-UCB shows that random additive decompositions can remain competitive \cite{ziomek2023random}. These methods impose different assumptions, and embedding or reference-anchored mechanisms can make performance sensitive to benchmark geometry.

\paragraph{Foundation models for black-box optimization.} Prior-Data Fitted Networks (PFNs) amortize Bayesian predictive inference by training on synthetic prior tasks \cite{muller2022transformers}. TabPFN instantiates this paradigm for fast in-context tabular prediction \cite{hollmann2023tabpfn}, while recent variants support larger contexts and higher-dimensional inputs \cite{grinsztajn2026tabpfn3}. These models have increasingly been used as optimization surrogates: PFNs4BO incorporates PFNs directly into Bayesian optimization \cite{muller2023pfns4bo}, while, outside single-objective HDBO, DB-SAEA employs TabPFN in multi-objective surrogate-assisted evolutionary optimization \cite{du2026metabbo}. GIT-BO is the closest TabPFN-based HDBO method to our work: it replaces the GP with a frozen TabPFN, constructs an active subspace from predictive-mean gradients, and generates candidates around the observed-input centroid \cite{yu2026gitbo}. Existing approaches mostly use pretrained tabular models as replacement surrogates or candidate-generation machinery. TIPBO instead retains the GP surrogate and uses TabPFN predictive means and input gradients to provide a prior-mean signal and an ARD lengthscale prior.

\paragraph{Dimension-aware GPBO baselines.} Many specialized HDBO methods are evaluated against GPBO baselines that retain default priors and hyperparameter settings even as the ambient dimension increases. Recent work shows that this can substantially underestimate standard GPBO: when its ARD lengthscale priors and estimation procedures are adapted to dimension, GPBO remains highly competitive \cite{hvarfner2024vanilla,papenmeier2025understanding,doumont2025still}. Motivated by this evidence, we use BO-DSP, standard GPBO with a dimension-scaled ARD lengthscale prior, as our GPBO baseline.

\section{Rethinking HDBO Evaluation}

This section examines how candidate-generation geometry can align with standard analytic benchmarks. We analyze dense embeddings that always contain the origin, sparse embeddings that tie ambient coordinates, and centroid-anchored candidate generation, and use shifted-weighted tasks to break these alignments. We then introduce GIT-BO-AR (GIT-BO with augmented references and axis rescue) to test whether GIT-BO's reference-anchoring failure can be mitigated. These findings motivate TIPBO in the next section.

\paragraph{Geometry shortcuts in analytic benchmarks.}

Standard analytic benchmarks make this optimizer--benchmark alignment problem concrete. Many classical scalable families place the optimum at the origin (e.g., Sphere, Ackley, Rastrigin, Griewank, and Powell) or at identical coordinates across dimensions (e.g., Rosenbrock and Levy with \(x_j^\star=1\) for all \(j\), and Styblinski--Tang). These optimum locations are not problematic by themselves, but they can inadvertently favor common HDBO candidate-generation mechanisms.

First, dense random linear-embedding methods such as REMBO and ALEBO \cite{wang2016bayesian,letham2020reexamining} sample a matrix \(A\in\mathbb{R}^{D\times d}\), where \(D\) is the ambient dimension and \(d\ll D\) is the embedding dimension, optimize \(y\in\mathcal{Y}\subset\mathbb{R}^{d}\), and map it linearly to the ambient space. The embedded candidate set is \(A\mathcal{Y}=\{Ay:y\in\mathcal{Y}\}\), which lies within the random linear subspace \(\mathcal{S}_A=\operatorname{col}(A)\subset\mathbb{R}^{D}\). Because \(\mathbf{0}\in\mathcal{Y}\) and \(A\mathbf{0}=\mathbf{0}\), the origin belongs to \(A\mathcal{Y}\) for every sampled embedding and every \(d\). An origin-centered optimum is therefore always representable. By contrast, a shifted optimum \(a\neq\mathbf{0}\) is representable only if there exists \(y\in\mathcal{Y}\) such that \(Ay=a\); otherwise, the embedding cannot represent that optimum exactly.

Second, sparse random-embedding methods such as HeSBO and BAxUS \cite{nayebi2019framework,papenmeier2023increasing} map \(y\in\mathbb{R}^{d}\) to \(x\in\mathbb{R}^{D}\) through \(x=S^\top y\), where \(S\in\{0,\pm1\}^{d\times D}\) has exactly one nonzero entry per column. Equivalently, a mapping \(h:\{1,\ldots,D\}\rightarrow\{1,\ldots,d\}\) and signs \(\sigma_j\in\{-1,1\}\) define \(x_j=\sigma_jy_{h(j)}\). Because \(d<D\), at least one latent variable must control multiple ambient coordinates. If \(h(j)=h(k)\), both coordinates are determined by the same latent variable and every generated candidate satisfies \(|x_j|=|x_k|\). A target point can therefore be represented only if the coordinates tied to each latent variable satisfy these shared-magnitude constraints. The origin always satisfies them, and optima with repeated coordinate magnitudes are more compatible with this geometry, whereas shifted optima with heterogeneous magnitudes may lie outside the embedded search space. BAxUS progressively increases \(d\) by splitting coordinate groups, thereby relaxing the constraints over time; nevertheless, while \(d<D\), its candidates remain restricted by the current sparse embedding.

\begin{figure}[t]
    \centering
    \includegraphics[width=\columnwidth]{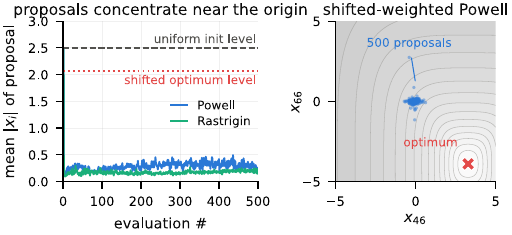}
    \caption{GIT-BO candidate geometry on \(D{=}500\) Powell and Rastrigin. Left: the per-candidate mean coordinate magnitude \(D^{-1}\sum_{j=1}^{D}|x_j^{(t)}|\); dashed lines indicate the expected level under uniform sampling and the corresponding level at the shifted optimum. Right: coordinates \(x_{46}\) and \(x_{66}\) of the full-dimensional Powell candidates, with the shifted optimum marked by a red cross.}
\label{fig:gitbo-origin-pin}
\end{figure}

Third, GIT-BO uses TabPFN predictive-mean gradients to construct a basis \(V_r\in\mathbb{R}^{D\times r}\) for a gradient-informed subspace \cite{yu2026gitbo}. In coordinates centered at the midpoint of the symmetric analytic domain, let \(\bar{x}_t=t^{-1}\sum_{i=1}^{t}x_i\) denote the centroid of the \(t\) observed inputs. GIT-BO samples \(z\sim\mathrm{U}([-1,1]^r)\) and generates candidates in the affine search region \(\mathcal{A}_t=\{\bar{x}_t+V_rz:z\in[-1,1]^r\}\), where \(V_r\) determines the search directions and \(\bar{x}_t\) determines the region's location. The initial Sobol centroid typically lies near the origin. If the acquisition selects \(x_{t+1}\in\mathcal{A}_t\), appending this point changes the reference by \(\bar{x}_{t+1}-\bar{x}_t=(x_{t+1}-\bar{x}_t)/(t+1)\). Thus, when selected candidates remain near the current centroid, the reference moves only slightly and can sustain a self-reinforcing concentration near the origin, favoring nearby optima while impeding sufficiently shifted ones. Figure~\ref{fig:gitbo-origin-pin} shows this failure mode in the \(D{=}500\), seed-0 shifted-weighted Powell and Rastrigin runs. In both tasks, the per-candidate mean coordinate magnitude remains near zero and far below the shifted-optimum level. In the Powell run, 498 of 500 candidates satisfy \(|x_{46}|{<}1\) and \(|x_{66}|{<}1\), far from the corresponding optimum coordinates. And the concentration is not confined to the two coordinates displayed in the right panel: two-thirds of all dimensions have a 90th-percentile candidate magnitude below \(0.5\). 

\paragraph{Shifted-weighted analytic tasks.}

\begin{figure}[t]
    \centering
    \includegraphics[width=\columnwidth]{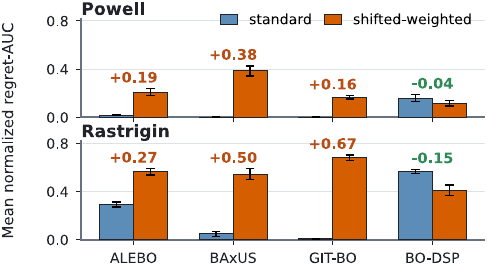}
    \caption{Mean normalized regret-AUC on standard and shifted-weighted Powell and Rastrigin; lower is better.}
    \label{fig:structural-bias}
\end{figure}

To remove these shortcuts systematically, we construct shifted-weighted variants of standard analytic functions. Let \(f_{\mathrm{std}}\) be a standard analytic objective and let \(z^\star\in\arg\min_z f_{\mathrm{std}}(z)\) denote one of its canonical global minimizers. On the common raw domain \(\mathcal{X}_{\mathrm{raw}}=[-5,5]^D\) used in our analytic suite, we define
\begin{equation}
    \label{eq:shifted-weighted}
    f_{\mathrm{sw}}(x)=f_{\mathrm{std}}\!\left(z^\star+w\odot(x-a)\right),
\end{equation}
where, for each function--dimension task, the shifted minimizer \(a\sim\mathrm{U}([-4,4]^D)\) is sampled once and fixed across all optimizers and random seeds. We set \(w_j=10^{-3(j-1)/(D-1)}\) for \(j=1,\ldots,D\), and \(\odot\) denotes coordinate-wise multiplication. By construction, \(a\) is a global minimizer of \(f_{\mathrm{sw}}\), with \(f_{\mathrm{sw}}(a)=f_{\mathrm{std}}(z^\star)\). The raw domain can equivalently be parameterized coordinate-wise by \(x_j=-5+10u_j\), with \(u\in[0,1]^D\); the corresponding minimizer satisfies \(u_j^\star=(a_j+5)/10\in[0.1,0.9]\) for every \(j\) and therefore remains strictly inside the search domain. The construction places the optimum at a random interior location, breaks repeated-coordinate patterns, and introduces heterogeneous sensitivity across dimensions. Figure~\ref{fig:structural-bias} reports mean normalized regret-AUC over three seeds at each \(D\in\{100,300,500\}\), giving nine matched dimension--seed runs per bar; error bars show SEM across these runs, and annotations show the shifted-weighted-minus-standard difference. ALEBO, BAxUS, and GIT-BO rank ahead of BO-DSP on both standard functions. BO-DSP achieves the lowest normalized regret-AUC among the four methods on both shifted-weighted functions. This ranking reversal (protocol in App.~D.1) suggests that standard analytic performance can partly reflect optimizer--benchmark alignment rather than general HDBO performance. On five matched tasks, mean GIT-BO and BAxUS raw regret-AUC ratios to BO-DSP are \(0.176\) and \(0.132\) under weighting alone vs.\ \(2.722\) and \(2.970\) under shifting alone, with unweighted rotations showing the same reversal (App.~H.1).

\paragraph{GIT-BO-AR: repairing the centroid reference.} We test whether this failure can be mitigated while retaining TabPFN as the surrogate. GIT-BO-AR replaces GIT-BO's single centroid reference with a portfolio comprising the observed-input centroid, the incumbent, an elite centroid, and diverse acquisition-guided references. It samples gradient-subspace candidates around these references with adaptive scales and adds axis-aligned perturbations for dimensions weakly represented by the subspace. App.~A.2 gives the candidate-allocation, scale-adaptation, and axis-rescue details, while App.~B.2 reports the meta-tuning space. As detailed in the \emph{Empirical Findings} section, the combined repair improves GIT-BO in aggregate but remains behind BO-DSP on most tasks; App.~D.2 provides the taskwise repair comparison. This motivates using TabPFN signals to inform GP priors rather than to define candidate-generation geometry.

\section{TIPBO: TabPFN-Informed Priors}
\label{sec:tipbo}

TIPBO builds on the dimension-scaled GP backbone of BO-DSP and uses a TabPFN V3 model \cite{grinsztajn2026tabpfn3} to provide two signals: TabPFN predictive means supply a prior-mean signal, and its input gradients modulate the ARD lengthscale prior. The GP remains the uncertainty-bearing surrogate for acquisition. TIPBO applies these signals at scheduled TabPFN pulses and uses a BO-DSP-style fallback between pulses; Algorithm~\ref{alg:tipbo} summarizes this overall procedure. For notational convenience, we formulate TIPBO on the normalized domain \(\mathcal{X}=[0,1]^D\) for maximizing a score \(g\); a minimization objective \(f\) is handled by setting \(g=-f\). Let \(\mathcal{D}_t=\mathcal{D}_0\cup\{(x_i,y_i)\}_{i=1}^{t}\), with \(y_i=g(x_i)\), denote the observations after \(t\) charged evaluations beyond the initial design. A TabPFN pulse is scheduled before proposing \(x_{t+1}\) whenever \((t+1)\bmod K=0\), so the first \(K-1\) rounds use the fallback and the \(K\)-th round is the first scheduled pulse.

\begin{algorithm}[t]
\caption{TIPBO optimization loop}
\label{alg:tipbo}
\small
\begin{algorithmic}[1]
\REQUIRE Score \(g:\mathcal{X}\to\mathbb{R}\), domain \(\mathcal{X}=[0,1]^D\), initial data \(\mathcal{D}_0\), budget \(T\), mean weight \(\beta\), pulse period \(K\)
\STATE Associate a cached mean of \(0\) with every observation in \(\mathcal{D}_0\)
\FOR{\(t=0,\ldots,T-1\)}
    \IF{\((t+1)\bmod K=0\) and any enabled audit accepts}
        \STATE construct a probe cloud \(C_t\subset\mathcal{X}\)
        \STATE obtain TabPFN means \(\mu_{\mathrm{TF},t}\) and input gradients \(G_t\) on \(C_t\)
        \STATE set \(m_t(x)=\beta\mu_{\mathrm{TF},t}(x)\) and construct \(\ell_{1:D}^{\mathrm{TF}}\) using Eq.~(\ref{eq:tipbo-lengthscale})
        \STATE form residuals using Eq.~(\ref{eq:tipbo-residual}) and fit the residual GP
        \STATE select \(x_{t+1}\in C_t\) by LogEI under Eq.~(\ref{eq:tipbo-composite})
    \ELSE
        \STATE select \(x_{t+1}\in\mathcal{X}\) using the BO-DSP-style fallback
    \ENDIF
    \STATE store the available pre-query mean as \(\hat{\mu}_{t+1}\), or use \(0\)
    \STATE evaluate \(y_{t+1}=g(x_{t+1})\) and update \(\mathcal{D}_{t+1}\)
\ENDFOR
\RETURN \(\arg\max_{(x,y)\in\mathcal{D}_T} y\)
\end{algorithmic}
\end{algorithm}

\paragraph{One TabPFN pulse, two prior signals.}

At a pulse round, TIPBO constructs a probe cloud \(C_t=\{c_p\}_{p=1}^{P}\subset[0,1]^D\) by combining global Sobol points with local perturbations derived from elite observations. A frozen TabPFN is conditioned on the current observations \(\mathcal{D}_t\), with targets standardized for inference. Let \(\mu_{\mathrm{TF},t}(x)\) denote its predictive mean transformed back to the original objective scale. Evaluating the cloud yields \(\mu_{\mathrm{TF},t}(c_p)\), and differentiating these predictive means with respect to the normalized cloud inputs yields \(G_t\in\mathbb{R}^{P\times D}\), where \((G_t)_{pj}=\frac{\partial\mu_{\mathrm{TF},t}(c_p)}{\partial c_{p,j}}\). The same cloud supplies the pulse-round acquisition candidates. Only cloud inputs are differentiated; TabPFN parameters remain frozen.

\paragraph{Prior mean from TabPFN predictions.}

On the current cloud, TIPBO defines \(m_t(x)=\beta\,\mu_{\mathrm{TF},t}(x)\), where \(\beta\in[0,1]\) controls the TabPFN mean signal. For each evaluated \(x_i\), TIPBO stores an original-scale pre-query forecast \(\hat{\mu}_i\) before observing \(y_i\) and sets
\begin{equation}
    \label{eq:tipbo-residual}
    r_i=y_i-\beta\,\hat{\mu}_i,
\end{equation}
with optional pre-block audit updates or resets to \(0\) (App.~A.1). If no pre-query prediction is available, including for points in the initial design, we set \(\hat{\mu}_i=0\). The residual GP fits the resulting residual targets, whereas the current \(m_t\) provides the TabPFN baseline used when scoring new candidates. This yields a prequential correction to TabPFN without applying the current fit to its own context.

\paragraph{ARD lengthscale priors from TabPFN input gradients.}

BO-DSP places the dimension-scaled prior \(\log\ell_j\sim\mathcal{N}(\mu_0+\tfrac12\log D,\sigma_0^2)\) on each ARD lengthscale. The corresponding prior median is \(\ell_{\mathrm{base}}=\exp(\mu_0+\tfrac12\log D)\), which TIPBO retains as a common dimension-scaled reference. At each pulse, TIPBO aggregates the cloud gradients into a root-mean-square sensitivity \(s_j=(P^{-1}\sum_{p=1}^{P}(G_t)_{pj}^2)^{1/2}\) for each dimension \(j\). With the same gradients and equal weights, these squared sensitivities form the diagonal of GIT-BO's gradient second-moment matrix. It then sets \(u_j=\log(s_j+\varepsilon)\), where \(\varepsilon>0\) is a small stabilizing constant, and robustly standardizes \(\{u_j\}_{j=1}^{D}\) across dimensions using their median and median absolute deviation, yielding scores \(z_j\). TIPBO first sets \(\widetilde q_j=\exp(\alpha z_j)\), where \(\alpha\geq0\) controls the contrast across dimensions, and then normalizes these values and bounds extreme modulation to obtain positive relative-sensitivity factors \(q_j\). The resulting prior median is
\begin{equation}
    \label{eq:tipbo-lengthscale}
    \ell_j^{\mathrm{TF}}
    =
    \ell_{\mathrm{base}}q_j^{-\gamma/2},
\end{equation}
where \(\gamma\in[0,1]\) controls the overall gradient modulation. Setting \(\gamma=0\) recovers the BO-DSP lengthscale prior, while a larger \(q_j\) gives dimension \(j\) a shorter prior lengthscale and allows the GP to represent faster variation along that coordinate. TIPBO then places \(\log\ell_j\sim\mathcal{N}(\log\ell_j^{\mathrm{TF}},\sigma_0^2)\) and estimates the GP hyperparameters by maximum a posteriori (MAP) estimation. So, the TabPFN gradients shift the ARD prior locations rather than fixing the fitted GP lengthscales.

\paragraph{Residual GP and acquisition.} On a pulse round, TIPBO fits a GP with an ARD radial basis function (RBF) kernel to the residual pairs \(\{(x_i,r_i):(x_i,y_i)\in\mathcal{D}_t\}\) using the lengthscale priors above. Let \(\mu_{r,t}(x)\) and \(\sigma_{r,t}^2(x)\) denote its posterior mean and variance. The resulting composite surrogate has
\begin{equation}
    \label{eq:tipbo-composite}
    \mu_t(x)=m_t(x)+\mu_{r,t}(x),
    \qquad
    \sigma_t^2(x)=\sigma_{r,t}^2(x).
\end{equation}
Thus, all acquisition uncertainty comes from the residual GP, conditional on \(m_t\) (Apps.~H.3--H.5). With \(y_t^{\mathrm{best}}=\max_{(x_i,y_i)\in\mathcal{D}_t}y_i\), TIPBO selects \(x_{t+1}\) by maximizing log expected improvement (LogEI) relative to \(y_t^{\mathrm{best}}\) over \(C_t\). On non-pulse rounds, it fits a BO-DSP-style GP to raw targets, selects by LogEI over \(\mathcal{X}\), and, while a valid pulse state is available, reuses its gradient-informed ARD prior with modulation decaying by 0.8 per round. A frozen approximation to the latest TabPFN mean supplies the pre-query cache when available; App.~A.1 gives the full implementation.

\begin{figure*}[!t]
    \centering
    \includegraphics[width=\textwidth]{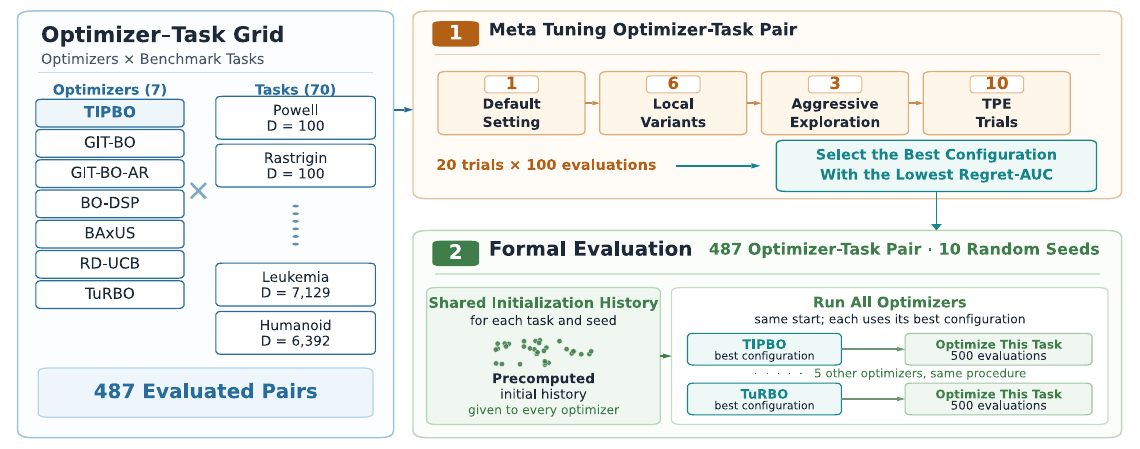}
    \caption{Taskwise tuning across 487 optimizer--task pairs. TIPBO also tests five 100-evaluation pulse schedules. Each frozen configuration receives 500 charged evaluations per seed from shared initial histories.}
    \label{fig:evaluation-pipeline}
\end{figure*}

\section{Evaluation Protocol}
\label{sec:evaluation-protocol}

Figure~\ref{fig:evaluation-pipeline} summarizes taskwise meta-tuning, then frozen-configuration 10-seed evaluation from shared histories. Baselines are BO-DSP, GIT-BO, GIT-BO-AR, TuRBO, RD-UCB, and BAxUS. TIPBO, GIT-BO, and GIT-BO-AR share the same frozen TabPFN V3 backend. ALEBO is diagnostic-only owing to costly Mahalanobis posterior sampling and \(2D\)-constraint acquisition. RD-UCB omits three \(D>500\) tasks because graph updates, GP refits, and message-passing acquisition are impractical. The suite has 50 shifted-weighted analytic tasks and 20 real-world tasks from LassoBench, Mazda, MuJoCo, MOPTA08, SVM tuning, Ehrlich sequence design, CEC power-system benchmarks, PMO molecular design, and rover trajectory planning \cite{sehic2022lassobench,kohira2018proposal,todorov2012mujoco,mania2018simple,jones2025mopta08,graf2011relative,eriksson2021high,stanton2024closed,yu2026gitbo}. App.~B.1 details all 487 pairs.

\paragraph{Stage 1: Meta-tuning.} Each optimizer is tuned independently for every benchmark task using a common 20-trial schedule. The first ten trials evaluate one default configuration, six local variants, and three aggressive exploratory configurations; the remaining ten are proposed sequentially by a Tree-structured Parzen estimator (TPE), a model-based hyperparameter sampler. Each trial receives 100 objective evaluations and is scored by normalized regret-AUC. For optimizer \(m\) on task \(b\), the lowest-AUC configuration is retained; TIPBO also tests five 100-evaluation pulse schedules, selecting \(K\in\{1,5,10\}\) on \(16,22,32\) tasks (Apps.~B.2,~E.3), before freezing \(\hat{\theta}_{m,b}\).

\paragraph{Stage 2: Formal evaluation.} For every benchmark task \(b\) and random seed \(s\), we precompute an initialization history \(\mathcal{D}_{\mathrm{init}}^{b,s}\) and provide exactly the same observations to all evaluated optimizers. Deterministic tasks use 100 unique Sobol observations. For stochastic MuJoCo tasks, 80 unique Sobol points are evaluated once, ten of these points are evaluated twice more, and each triplicate is averaged, yielding 80 optimizer-visible observations from 100 offline evaluations. The initialization history does not count toward the formal evaluation budget. Starting from \(\mathcal{D}_{\mathrm{init}}^{b,s}\), optimizer \(m\) uses \(\hat{\theta}_{m,b}\) for \(T=500\) objective evaluations (Apps.~B.3,~H.2).

\paragraph{Metrics.} For optimizer \(m\), benchmark task \(b\), and seed \(s\), let \(b_t^{m,b,s}\) denote the best score in \(\mathcal{D}_{\mathrm{init}}^{b,s}\) or observed within the first \(t\) formal evaluations. For each task \(b\), let \(b_{\mathrm{obs}}^\star(b)\) and \(b_{\mathrm{obs}}^{\mathrm{worst}}(b)\) be the best and worst incumbent scores observed across all methods, seeds, and evaluation steps. We define normalized regret as

\begin{equation}
    r_t^{m,b,s}
    =
    \frac{b_{\mathrm{obs}}^\star(b)-b_t^{m,b,s}}
    {\max\!\left(
        b_{\mathrm{obs}}^\star(b)
        -b_{\mathrm{obs}}^{\mathrm{worst}}(b),
        10^{-12}
    \right)}.
\end{equation}
These bounds are computed retrospectively after all formal runs and are never supplied to an optimizer. Our primary metric is normalized regret-AUC,
\begin{equation}
    \mathrm{RegretAUC}^{m,b,s}
    =
    \frac{1}{T-1}
    \sum_{t=2}^{T}
    \frac{r_{t-1}^{m,b,s}+r_t^{m,b,s}}{2},
\end{equation}
where lower values reward earlier and sustained improvement. We first average regret-AUC over the 10 seeds, rank the available methods within each task, and then average these task ranks; ties receive average ranks, so every task contributes equally. All methods are ranked over 70 tasks except RD-UCB, which is ranked over its 67 evaluated tasks.

We report complete-trajectory wall-clock time separately from quality ranks. The extended version gives protocols (Apps.~B.3,~F) and controlled experiments (App.~H).

\section{Empirical Findings}

\begin{table}[t]
\caption{Normalized regret-AUC ranks across the 70-task suite (lower is better).}
\label{tab:tipbo-v3-main}
\centering
\small
\setlength{\tabcolsep}{2.2pt}
\begin{tabular}{lcccccc}
\toprule
Method & Overall & Analytic & Real & Rank-1 & Top-2 & Tasks \\
\midrule
TIPBO & \textbf{1.49} & \textbf{1.38} & \textbf{1.75} & \textbf{43} & \textbf{65} & 70 \\
BO-DSP & 2.24 & 2.08 & 2.65 & 16 & 53 & 70 \\
GIT-BO-AR & 3.86 & 3.84 & 3.90 & 2 & 4 & 70 \\
GIT-BO & 4.36 & 4.62 & 3.70 & 5 & 8 & 70 \\
TuRBO & 5.00 & 4.94 & 5.15 & 3 & 5 & 70 \\
RD-UCB & 5.34 & 5.32 & 5.41 & 1 & 3 & 67 \\
BAxUS & 5.64 & 5.82 & 5.20 & 0 & 2 & 70 \\
\bottomrule
\end{tabular}
\end{table}

\paragraph{TIPBO leads broadly across tasks and dimensions.} TIPBO achieves the best overall mean normalized regret-AUC rank, \(1.49\), and ranks in the top two on 65 of 70 tasks (Table~\ref{tab:tipbo-v3-main}). It leads on both the 50 analytic and 20 real-world tasks, with mean ranks of \(1.38\) and \(1.75\), respectively, while remaining between \(1.20\) and \(1.60\) across all tested analytic dimensions. Apps.~C.1 and~G provide the complete taskwise metrics and evaluation-index and wall-clock trajectories.

\paragraph{BO-DSP changes the strong-baseline picture.} BO-DSP is the strongest baseline, ranking second overall with a mean normalized regret-AUC rank of \(2.24\) and placing in the top two on 53 of 70 tasks. It achieves lower task-mean regret-AUC than GIT-BO-AR, GIT-BO, TuRBO, and BAxUS on 59, 62, 63, and 64 tasks, respectively. Together with the standard-versus-shifted reversal in Figure~\ref{fig:structural-bias}, these results show that optimizer--benchmark alignment can materially affect HDBO comparisons and that dimension-aware full-space GPBO is itself a demanding baseline.

\paragraph{Repairing GIT-BO helps but does not close the gap.} GIT-BO-AR improves GIT-BO's mean rank from \(4.36\) to \(3.86\) and achieves lower task-mean regret-AUC on 44 of 70 tasks in their direct comparison. The improvement is concentrated on the analytic suite, where GIT-BO-AR records 34 wins and 16 losses, while the real-world comparison is tied at 10--10. These results support the diagnosis that a single centroid reference can constrain GIT-BO and that broadening the reference geometry mitigates this problem. Nevertheless, GIT-BO-AR is still outperformed by BO-DSP on 59 tasks and by TIPBO on 68. Repairing candidate placement therefore improves the TabPFN-surrogate pipeline but does not close its overall gap to strong GP-based BO. App.~D.2 gives taskwise results.

\begin{figure}[t]
    \centering
    \includegraphics[width=\columnwidth]{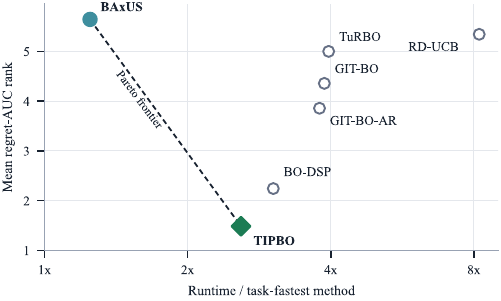}
    \caption{Empirical quality--runtime Pareto frontier over 500 evaluations; lower-left is better. Timings exclude tuning and initialization.}
    \label{fig:wallclock-pareto}
\end{figure}

\paragraph{TIPBO improves the quality--runtime trade-off.} Figure~\ref{fig:wallclock-pareto} is a quality--runtime Pareto plot. Its vertical axis is the mean normalized regret-AUC rank, while its horizontal axis is the geometric mean, across tasks, of each method's complete 500-evaluation runtime divided by the fastest runtime on that task; lower and farther left are better. The dashed line marks the empirical Pareto frontier. TIPBO lies at its high-quality end, combining the best quality rank, \(1.49\), with a runtime ratio of \(2.59\times\) and improving on BO-DSP along both aggregate axes; the corresponding values for BO-DSP are \(2.24\) and \(3.03\times\). BAxUS lies at the speed-oriented end with a runtime ratio of \(1.25\times\), but its quality rank is substantially worse at \(5.64\). Despite its periodic TabPFN calls, TIPBO retains a lower aggregate runtime ratio than BO-DSP, although taskwise runtimes vary substantially; Apps.~C.1 and~C.2 provide the taskwise and aggregate timing results. This advantage may partly reflect computational reuse and periodic refreshing (\(K>1\) on 54/70 tasks; stage profiling in App.~H.6): each accepted pulse supplies both prior signals and the candidate cloud scored by LogEI, replacing continuous full-domain acquisition optimization on those rounds and thereby offsetting part of the inference overhead.

\begin{figure}[t]
    \centering
    \includegraphics[width=\columnwidth]{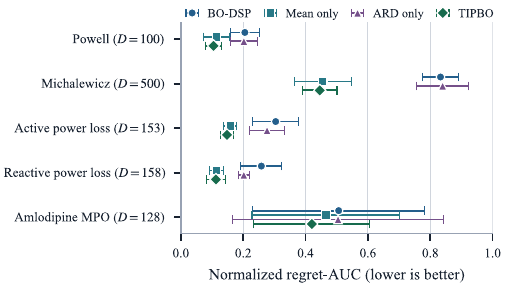}
    \caption{TIPBO component ablation on five tasks (five-seed means with 95\% confidence intervals).}
    \label{fig:component-ablation}
\end{figure}

\paragraph{Ablation: The prior mean signal provides most of the gain.} Figure~\ref{fig:component-ablation} separates TIPBO's prior-mean signal and gradient-informed ARD signal, using BO-DSP as an external reference. Full TIPBO ranks first and mean-only second on all five representative tasks. Using unweighted averages across the five tasks, mean-only captures \(91.4\%\) of Full TIPBO's regret-AUC reduction relative to BO-DSP. Nevertheless, Full TIPBO has \(1.2\%\)--\(9.7\%\) lower mean regret-AUC than mean-only on every task. ARD-only has lower mean regret-AUC than BO-DSP on four tasks and is only \(0.8\%\) higher on the remaining Michalewicz task. However, when combined with the prior mean, ARD provides a stable complementary gain and reduces the across-seed standard deviation on three of the five tasks, lowering the unweighted average standard deviation by \(22.7\%\). This suggests that ARD primarily reinforces the prior-mean signal rather than driving performance independently, improving average optimization quality while also enhancing run-to-run robustness on some tasks (ablation protocol in App.~D.3).

\paragraph{Where other optimizers perform better.} TIPBO falls outside the top two on only five tasks: shifted-weighted Michalewicz at \(D=100\), SVM at \(D=388\), and three CEC power-system tasks involving active-power-plus-fuel, active-power flow, and fuel cost. On the independently generated \(D=100\) Michalewicz task, it improves steadily but trails TuRBO in all ten seeds; since TIPBO ranks first or second at \(D=200\)--\(500\), this appears task-specific rather than a dimensional trend. TuRBO nonetheless ranks in the top two at every Michalewicz dimension, suggesting that local trust-region search suits this multimodal family. GIT-BO-AR leads SVM and GIT-BO the three CEC tasks, showing that specialized candidate geometry can outperform when aligned with task structure. Thus, although TIPBO leads overall, other optimizers remain stronger on a few tasks (App.~C.1).

\section{Discussion and Conclusion}

This paper has shown that candidate geometry can favor specialized HDBO methods on common analytic benchmarks and that dimension-aware full-space GPBO is itself a demanding baseline. Under a protocol that meta-tunes 487 optimizer--task pairs across seven optimizers and 70 tasks before matched 10-seed, 500-evaluation formal runs, TIPBO achieves the best mean normalized regret-AUC rank in both task families. Structured HDBO nevertheless remains valuable when search geometry matches task structure, as GIT-BO's lead on the three CEC power-system tasks where TIPBO falls outside the top two illustrates. When such geometry is unknown, as is common in real-world black-box optimization, TIPBO offers another route: TabPFN predictive means and input gradients shape the GP prior mean and ARD lengthscale prior while retaining full-dimensional search and GP posterior uncertainty. Taken together, these results suggest a broader HDBO principle: explicit structure is most compelling when reliable task geometry is available, whereas learned GP priors offer a flexible alternative otherwise.

\label{end-of-main}
\section*{Ethical Statement}
On the leukemia and CT-slice benchmarks, we use existing datasets to evaluate how efficiently an optimizer finds model hyperparameters. Using models selected on these benchmarks to inform clinical decisions would require separate validation in the intended patient population.

\section*{Acknowledgments}
RW gratefully acknowledges the support from the China Scholarship Council.
MG acknowledges the support from the EPSRC project EP/X001091/1.
We used generative AI tools to assist with text editing, section organization, consistency checks, and the interpretation and presentation of experimental results; the authors reviewed all outputs and take full responsibility for the content of this paper.

\bibliography{main}

\FloatBarrier
\clearpage
\setlength{\oddsidemargin}{-0.366in}
\setlength{\evensidemargin}{-0.366in}
\urlstyle{same}
\def\UrlFont{\itshape}
\renewcommand{\figurename}{App.~Figure}
\renewcommand{\tablename}{App.~Table}
\floatname{algorithm}{App.~Algorithm}
\raggedbottom
\setlength{\textfloatsep}{8pt plus 2pt minus 2pt}
\setlength{\dbltextfloatsep}{9pt plus 2pt minus 2pt}
\setcounter{secnumdepth}{2}
\setcounter{figure}{0}
\setcounter{table}{0}
\setcounter{algorithm}{0}
\setcounter{equation}{0}
\appendix
\makeatletter
\@addtoreset{equation}{section}
\makeatother
\renewcommand{\theequation}{\thesection.\arabic{equation}}
\pdfoutline goto name{appendix-title} count -8 {Technical appendix}
\twocolumn[%
  \vbox{%
    \pdfdest name{appendix-title} xyz
    \hsize\textwidth
    \linewidth\hsize
    \vskip 0.45in
    \centering
    {\LARGE\bf TabPFN-Informed Priors for High-Dimensional Bayesian Optimization\\Technical Appendix\par}
    \vskip 0.12in
    {\Large\textbf{Ruinan Wang, Ian T. Nabney, Mohammad Golbabaee}\par}
    \vskip 0.25em
    {\normalsize Department of Engineering Mathematics, University of Bristol, United Kingdom\\\{zg21696, in17746, an22148\}@bristol.ac.uk\par}
    \vskip 1.2em
  }%
]

The appendix first details the formal implementations of \emph{TIPBO} and \emph{GIT-BO-AR}, then documents the benchmark suite and evaluation protocol and reports complete taskwise quality and efficiency results for the seven evaluated optimizers over the 70-task suite. Geometry diagnostics for \emph{ALEBO}, \emph{BAxUS}, \emph{GIT-BO}, and \emph{BO-DSP}, taskwise repair evidence for \emph{GIT-BO-AR}, the \emph{TIPBO} component ablation, and selected-hyperparameter and pulse-period analyses further explain these empirical findings. Sections F and G give reproduction details and the full trajectory atlas. Section H reports controlled tests of benchmark geometry, initialization, predictive uncertainty, the choice of tabular predictor, and stage-level runtime.

\FloatBarrier

\pdfdest name{appendix-s1} xyz
\pdfoutline goto name{appendix-s1} count -2 {Optimizer Implementation Details}

\section{Optimizer Implementation Details}

\pdfdest name{appendix-s1-ss1} xyz
\pdfoutline goto name{appendix-s1-ss1} count -6 {TIPBO Implementation Details}

\subsection{\emph{TIPBO} Implementation Details}

\emph{TIPBO} retains the dimension-scaled GP backbone of \emph{BO-DSP} as its uncertainty-bearing surrogate and uses a frozen TabPFN V3 regressor to provide two prior signals at scheduled pulses: a predictive-mean signal used to form residual targets and a gradient-informed ARD lengthscale prior. Inputs are represented on \([0,1]^D\). Before TabPFN inference, observed targets are standardized, and the resulting predictive means are transformed back to the original objective scale before they are cached or used to form residual targets.

\pdfdest name{appendix-s1-ss1-p1-source-h1} xyz
\pdfoutline goto name{appendix-s1-ss1-p1-source-h1} {GP Backbone}

\subsubsection{GP Backbone}

The formal \emph{BO-DSP} and \emph{TIPBO} implementations both use BoTorch's {\itshape SingleTaskGP} with an ARD RBF kernel, no separate output-scale kernel, a Gaussian likelihood with a log-normal noise prior, an input {\itshape Normalize} transform, and an outcome {\itshape Standardize} transform. All GP computations use float64, and every ARD lengthscale is constrained to exceed 0.025. \emph{BO-DSP} uses the dimension-scaled log-normal ARD prior defined in the paper, whereas \emph{TIPBO} retains that dimension-scaled baseline and shifts the per-dimension prior medians using TabPFN gradients at scheduled pulses. GP hyperparameters are fitted by maximizing the exact marginal log likelihood with the registered prior terms, corresponding to MAP estimation. All formal runs use the RBF branch. The residual GP retains {\itshape SingleTaskGP}'s learnable constant mean rather than forcing an identically zero mean.

\pdfdest name{appendix-s1-ss1-p1-source-h2} xyz
\pdfoutline goto name{appendix-s1-ss1-p1-source-h2} {Shared Probe Cloud}

\subsubsection{Shared Probe Cloud}

At each accepted TabPFN pulse, \emph{TIPBO} evaluates a 5,000-point probe cloud comprising 40\% global scrambled Sobol points, 30\% Gaussian perturbations of the elite centroid, and 30\% RAASP-style perturbations around up to three diverse elite medoids. Both local components use coordinate-wise Gaussian noise with standard deviation 0.1; for each RAASP point, every coordinate is perturbed independently with probability \(\min(1,20/D)\), and all local points are clipped to \([0,1]^D\). The per-task elite fraction is selected during meta-tuning from \(\{0.05,0.10,0.20,0.30\}\), while the number of elite observations is constrained to lie between 10 and 50.

At each accepted TabPFN pulse, the frozen TabPFN is conditioned on the current observations and evaluated on the probe cloud, with the observed targets standardized for inference. Let \(\widetilde{\mu}_{\mathrm{TF},t}\) denote the resulting predictive mean on the standardized target scale, and let \(\bar{y}_t\) and \(\tau_t>0\) denote the corresponding target shift and scale. The predictive mean is transformed back to the original objective scale as \(\mu_{\mathrm{TF},t}(x)=\bar{y}_t+\tau_t\widetilde{\mu}_{\mathrm{TF},t}(x)\). Automatic differentiation of this original-scale predictive mean with respect to the normalized probe inputs then yields \(G_t=\nabla_x\mu_{\mathrm{TF},t}(C_t)\), equivalently obtained by multiplying the standardized-scale gradients by \(\tau_t\), while the TabPFN parameters remain frozen. These original-scale gradients provide the relative-sensitivity signal used to modulate the ARD lengthscale prior, and the same probe cloud supplies the scheduled-pulse acquisition candidates.

\pdfdest name{appendix-s1-ss1-p1-source-h3} xyz
\pdfoutline goto name{appendix-s1-ss1-p1-source-h3} {Prequential Mean Signal}

\subsubsection{Prequential Mean Signal}

At an accepted pulse, \emph{TIPBO} uses the current TabPFN mean \(m_t(x)=\beta\mu_{\mathrm{TF},t}(x)\) on the probe cloud. The historical residual target is \(r_i=y_i-\beta\hat\mu_i\), where \(\hat\mu_i\) is the stored mean for observation \(i\) on the original score scale. At the time a point is selected, its cache entry comes from a direct TabPFN prediction on a pulse or from the frozen mean approximation between pulses. Initial observations and points without a prediction receive zero. The optional refresh audit described below may update entries from the most recent block. In both cases the TabPFN context used to predict a point excludes its label. The residual GP learns from these historical prediction errors. Its posterior mean corrects the current baseline, yielding \(\mu_t(x)=m_t(x)+\mu_{r,t}(x)\) and \(\sigma_t^2(x)=\sigma_{r,t}^2(x)\).

\pdfdest name{appendix-s1-ss1-p1-source-h4} xyz
\pdfoutline goto name{appendix-s1-ss1-p1-source-h4} {Gradient-Informed ARD Prior}

\subsubsection{Gradient-Informed ARD Prior}

\emph{BO-DSP} places the dimension-scaled prior \(\log\ell_j\sim\mathcal{N}(\mu_0+\tfrac12\log D,\sigma_0^2)\) on each ARD lengthscale. Its prior median is \(\ell_{\mathrm{base}}=\exp(\mu_0+\tfrac12\log D)\), which \emph{TIPBO} retains as a common dimension-scaled reference. At each accepted TabPFN pulse, \emph{TIPBO} aggregates the probe-gradient matrix \(G_t\in\mathbb{R}^{P\times D}\) into a root-mean-square sensitivity for each input dimension \(j\),

\[
s_j=\left(\frac{1}{P}\sum_{p=1}^{P}(G_t)_{pj}^{2}\right)^{1/2}.
\]

For equal weights and a common probe-gradient matrix, \(s_j^2=H_{jj}\), where \(H=G_t^\top G_t/P\) is the gradient second-moment matrix used in subspace construction. \emph{GIT-BO} uses its leading eigenvectors to generate candidates. \emph{TIPBO} uses the diagonal to set a prior for a full-dimensional GP. Numerically we add \(\varepsilon\) inside the square root defining \(s_j\). We take the logarithm of the stabilized sensitivity and standardize it across dimensions by the median and scaled median absolute deviation (MAD). If the MAD is below \(10^{-8}\), we use the mean and standard deviation. After clipping the standardized scores to \([-z_{\mathrm{clip}},z_{\mathrm{clip}}]\), we exponentiate \(\alpha z_j\), divide by the mean across coordinates, clip to \([q_{\min},q_{\max}]\), and renormalize to mean one to obtain \(q_j\).

The resulting gradient-informed prior median for dimension \(j\) is
\[
\ell_j^{\mathrm{TF}} =
\ell_{\mathrm{base}}q_j^{-\gamma/2}
\]

where \(\gamma\in[0,1]\) controls the overall strength of the gradient modulation. Setting \(\gamma=0\) recovers the \emph{BO-DSP} lengthscale prior, whereas a larger \(q_j\) assigns dimension \(j\) a shorter prior lengthscale and allows the GP to represent faster variation along that coordinate. \emph{TIPBO} then places \(\log\ell_j\sim\mathcal{N}(\log\ell_j^{\mathrm{TF}},\sigma_0^2)\) and estimates the GP hyperparameters by maximum a posteriori estimation. Thus, the TabPFN gradients shift the ARD prior locations rather than fixing the fitted GP lengthscales.

The formal implementation fixes \(\alpha=0.1\), \(\gamma=1\), \(\varepsilon=10^{-12}\), \(q_{\min}=0.1\), and \(q_{\max}=12\). The contrast parameter \(\alpha\) controls how strongly differences among the standardized gradient scores are separated, while \(\gamma\) controls how strongly the resulting relative-sensitivity factors shift the ARD prior medians. The stabilizer \(\varepsilon\) prevents numerical instability in the logarithm and robust standardization, and the clipping bounds limit extreme relative sensitivities before the final normalization. The implementation also clips the prior median to \([10^{-3},10^3]\).

\pdfdest name{appendix-s1-ss1-p1-source-h5} xyz
\pdfoutline goto name{appendix-s1-ss1-p1-source-h5} {Pulse Schedule, Fallback, and Acquisition}

\subsubsection{Pulse Schedule, Fallback, and Acquisition}

A TabPFN pulse is scheduled before proposing \(x_{t+1}\) whenever \((t+1)\bmod K=0\), counting only charged evaluations. On schedules with a refresh audit, the method saves the labeled context at initialization and at each scheduled pulse. Before the next pulse, it uses the saved context to predict the block of outcomes acquired since then. It accepts the refresh when the rank correlation between predictions and outcomes is nonnegative, the root-mean-square error divided by the context target standard deviation is at most 1.25, and the residual-to-outcome variance ratio within the block is at most one. If the context target scale degenerates, the implementation uses the standard deviation over all current outcomes. An accepted audit replaces the block's cached means with these predictions. A rejected audit sets them to zero and triggers the raw-target fallback. Thus, the block's labels enter the acceptance decision, while the predictions themselves use the earlier context.

On each accepted pulse, \emph{TIPBO} constructs a probe cloud \(C_t\subset\mathcal{X}\) and conditions the frozen TabPFN on the current observations \(\mathcal{D}_t\). The resulting predictive means and input gradients are used to form the prior-mean signal \(m_t(x)=\beta\mu_{\mathrm{TF},t}(x)\) and the gradient-informed ARD lengthscale priors. \emph{TIPBO} then forms the residual targets \(r_i=y_i-\beta\hat{\mu}_i\) and fits an ARD RBF residual GP. If \(\mu_{r,t}(x)\) and \(\sigma_{r,t}^2(x)\) denote its posterior mean and variance, the composite surrogate satisfies \(\mu_t(x)=m_t(x)+\mu_{r,t}(x)\) and \(\sigma_t^2(x)=\sigma_{r,t}^2(x)\), so all acquisition uncertainty is supplied by the residual GP. With \(y_t^{\mathrm{best}}=\max_{(x_i,y_i)\in\mathcal{D}_t}y_i\), the method selects \(x_{t+1}\in C_t\) by maximizing log expected improvement (LogEI) relative to \(y_t^{\mathrm{best}}\).

Between pulses, \emph{TIPBO} fits a GP to raw outcomes and optimizes LogEI over the full domain. If the last successful pulse occurred \(a\) rounds earlier, the prior uses \(\gamma(0.8)^a\) in place of \(\gamma\). The method also rescores up to 16 unobserved candidates saved from the last pulse alongside the continuous optimizer's proposal. It selects the point with the highest raw-target GP LogEI. A rejected pulse or unavailable pulse signal clears the saved modulation, candidate set and mean approximation, restoring the base GP prior until the next successful pulse.

\pdfdest name{appendix-s1-ss1-p1-source-h6} xyz
\pdfoutline goto name{appendix-s1-ss1-p1-source-h6} {Detailed TIPBO Pseudocode}

\subsubsection{Detailed \emph{TIPBO} Pseudocode}
\label{sec:tipbo-detailed-pseudocode}

The algorithm below shows how the pulse and raw-target fits share observations. The stored pulse state contains the last valid gradient factors and their age, a small candidate set, and, when \(K>1\), a frozen GP approximation \(h_{\mathrm{last}}\) to the TabPFN mean. The approximation supplies a mean for the cache before the next outcome is observed.

\begin{breakablealgorithm}
\captionof{algorithm}{Detailed \emph{TIPBO} implementation}
\label{alg:tipbo-detailed}
\kern 2pt
\hrule height 0.4pt
\kern 3pt
\footnotesize
\raggedright
\begin{algorithmic}[1]
\REQUIRE Score \(g:\mathcal{X}\to\mathbb{R}\), normalized domain \(\mathcal{X}=[0,1]^D\), initial data \(\mathcal{D}_0\), budget \(T\), pulse period \(K\), mean weight \(\beta\), and run seed \(\xi\)
\REQUIRE Prior and modulation parameters \(\mu_0,\sigma_0,\alpha,\gamma,\varepsilon,z_{\mathrm{clip}},q_{\min},q_{\max}\), and refresh-audit setting
\STATE Associate a cached mean \(\hat{\mu}_i=0\) with every observation in \(\mathcal{D}_0\)
\STATE Set \(\ell_{\mathrm{base}}\leftarrow\exp(\mu_0+\tfrac12\log D)\)
\STATE Initialize the pulse state as empty and save \(\mathcal D_0\) as the first audit context
\STATE Set the latest frozen pulse-mean function \(h_{\mathrm{last}}\leftarrow\bot\)
\FOR{\(t=0,\ldots,T-1\)}
    \STATE Set \(y_t^{\mathrm{best}}\leftarrow\max_{(x_i,y_i)\in\mathcal{D}_t}y_i\)
    \STATE On a scheduled pulse, clear the previous pulse state. If the audit is enabled, check the new block, update its cached means, and save the current context as described above
    \IF{a pulse is scheduled and passes any enabled audit, with the required probe signals available}
        \STATE Construct the \(P=5{,}000\) point probe cloud \(C_t=\{c_p\}_{p=1}^{P}\) using the global, elite-centroid, and RAASP components described above
        \STATE Compute the target shift \(\bar y_t\) and positive scale \(\tau_t\), and set \(\widetilde y_i\leftarrow(y_i-\bar y_t)/\tau_t\) for every \((x_i,y_i)\in\mathcal{D}_t\)
        \STATE Condition the frozen TabPFN on \(\{(x_i,\widetilde y_i)\}\) and obtain standardized-scale means \(\widetilde{\mu}_{\mathrm{TF},t}(C_t)\)
        \STATE Set \(\mu_{\mathrm{TF},t}(c_p)\leftarrow\bar y_t+\tau_t\widetilde{\mu}_{\mathrm{TF},t}(c_p)\) for \(p=1,\ldots,P\)
        \STATE Set \((G_t)_{pj}\leftarrow\tau_t\,\partial\widetilde{\mu}_{\mathrm{TF},t}(c_p)/\partial(c_p)_j\), keeping the TabPFN parameters frozen
        \FOR{\(j=1,\ldots,D\)}
            \STATE Set \(s_j\leftarrow\bigl(P^{-1}\sum_{p=1}^{P}(G_t)_{pj}^{2}\bigr)^{1/2}\) and \(u_j\leftarrow\log\big(\sqrt{s_j^2+\varepsilon}\big)\)
        \ENDFOR
        \STATE Set \(a_t\leftarrow\operatorname{median}(u_{1:D})\) and \(d_t\leftarrow\operatorname{median}(|u_{1:D}-a_t|)\)
        \STATE Set \(z_j\leftarrow(u_j-a_t)/(1.4826\,d_t+\varepsilon)\) for \(j=1,\ldots,D\), using mean and standard deviation if the MAD is below \(10^{-8}\)
        \STATE Set \(z_j\leftarrow\operatorname{clip}(z_j,-z_{\mathrm{clip}},z_{\mathrm{clip}})\) for \(j=1,\ldots,D\)
        \STATE Set \(\widetilde q_j\leftarrow\exp(\alpha z_j)\) for \(j=1,\ldots,D\)
        \STATE Set \(q_j^{\mathrm{norm}}\leftarrow\widetilde q_j/\left(D^{-1}\sum_{k=1}^{D}\widetilde q_k\right)\) for \(j=1,\ldots,D\)
        \STATE Clip \(q_j^{\mathrm{norm}}\) to \([q_{\min},q_{\max}]\) and divide each result by the average of the clipped values to obtain \(q_j\)
        \STATE Set \(\ell_j^{\mathrm{TF}}\leftarrow\operatorname{clip}(\ell_{\mathrm{base}}q_j^{-\gamma/2},10^{-3},10^3)\) for \(j=1,\ldots,D\)
        \STATE Set \(\Pi_t\leftarrow\{\log\ell_j\sim\mathcal{N}(\log\ell_j^{\mathrm{TF}},\sigma_0^2)\}_{j=1}^{D}\)
        \STATE Form \(r_i\leftarrow y_i-\beta\hat{\mu}_i\) for every \((x_i,y_i)\in\mathcal{D}_t\)
        \STATE Fit the ARD RBF residual GP by MAP estimation under \(\Pi_t\), obtaining \(\mu_{r,t}\) and \(\sigma_{r,t}^{2}\)
        \STATE Set \(\mu_t(c_p)\leftarrow\beta\mu_{\mathrm{TF},t}(c_p)+\mu_{r,t}(c_p)\) and \(\sigma_t^2(c_p)\leftarrow\sigma_{r,t}^2(c_p)\)
        \STATE Select \(x_{t+1}\in C_t\) by maximizing LogEI relative to \(y_t^{\mathrm{best}}\)
        \STATE Store the pre-query mean \(\hat{\mu}_{t+1}\leftarrow\mu_{\mathrm{TF},t}(x_{t+1})\)
        \STATE Save \(q_{1:D}\) and the current round. For \(K>1\), retain up to 16 diverse high-scoring cloud candidates
        \IF{\(K>1\) and \(\beta>0\)}
            \STATE Using seed \(\xi+t\), select a subset \(S_t\subseteq\{1,\ldots,P\}\) with \(|S_t|=\min(256,P)\)
            \STATE Fit an exact {\itshape SingleTaskGP} to the TabPFN means on \(S_t\) with input {\itshape Normalize} and outcome {\itshape Standardize}. Set \(h_{\mathrm{last}}\) to its original-scale posterior mean
        \ENDIF
    \ELSE
        \STATE Fit a GP to the raw targets by MAP using the saved factors with decayed modulation, or the base prior if the state is empty
        \STATE Optimize full-domain LogEI and rescore the proposal alongside eligible saved candidates. Select the highest-scoring point
        \IF{\(h_{\mathrm{last}}\neq\bot\)}
            \STATE Store the original-scale pre-query mean \(\hat{\mu}_{t+1}\leftarrow h_{\mathrm{last}}(x_{t+1})\)
        \ELSE
            \STATE Store \(\hat{\mu}_{t+1}\leftarrow0\)
        \ENDIF
    \ENDIF
    \STATE Evaluate \(y_{t+1}\leftarrow g(x_{t+1})\)
    \STATE Update \(\mathcal{D}_{t+1}\leftarrow\mathcal{D}_t\cup\{(x_{t+1},y_{t+1})\}\), retaining the associated pre-query cache \(\hat{\mu}_{t+1}\)
\ENDFOR
\RETURN \(\arg\max_{(x,y)\in\mathcal{D}_T}y\)
\end{algorithmic}
\end{breakablealgorithm}

\FloatBarrier

\pdfdest name{appendix-s1-ss2} xyz
\pdfoutline goto name{appendix-s1-ss2} count -4 {GIT-BO-AR Implementation Details}

\subsection{\emph{GIT-BO-AR} Implementation Details}

\emph{GIT-BO-AR} retains the frozen TabPFN surrogate and predictive-mean-gradient subspace of \emph{GIT-BO}. It replaces the single observed-input-centroid reference with a portfolio comprising the observed-input centroid, incumbent, elite centroid, and diverse acquisition-guided references. Candidates are sampled around these references using source-type-specific adaptive scales, while axis rescue adds axis-aligned perturbations in dimensions weakly represented by the subspace. \emph{GIT-BO-AR}, \emph{GIT-BO}, and \emph{TIPBO} share the same frozen TabPFN V3 backend.

\pdfdest name{appendix-s1-ss2-p1-source-h1} xyz
\pdfoutline goto name{appendix-s1-ss2-p1-source-h1} {Reference Portfolio and Candidate Allocation}

\subsubsection{Reference Portfolio and Candidate Allocation}

Let \(n_t=|\mathcal{D}_t|\), and let \(\mathcal{E}_t\) contain the inputs associated with the \(m_t\) largest observed scores, where
\[
m_t=\max\{5,\min\{20,\lfloor0.1n_t\rfloor\}\}.
\]
Because every formal run starts from at least 80 optimizer-visible observations, \(m_t\leq n_t\) throughout. The three observation-based references are:
\begin{enumerate}
\setlength{\itemsep}{1pt}
\setlength{\parsep}{0pt}
\setlength{\topsep}{2pt}
\item the observed-input centroid \(x_t^{\mathrm{cent}}=n_t^{-1}\sum_{(x_i,y_i)\in\mathcal{D}_t}x_i\);
\item the incumbent \(x_t^{\mathrm{inc}}\in\arg\max_{x_i:\,(x_i,y_i)\in\mathcal{D}_t}y_i\); and
\item the elite centroid \(x_t^{\mathrm{elite}}=m_t^{-1}\sum_{x_i\in\mathcal{E}_t}x_i\).
\end{enumerate}

Let \(\mathcal{U}_t^{(8)}\) contain the eight highest-acquisition points in the acquisition-scored pool supplied by the inherited \emph{GIT-BO} step. The first acquisition-guided reference is \(x_{t,1}^{\mathrm{acq}}\in\arg\max_{x\in\mathcal{U}_t^{(8)}}a_t(x)\). For \(q=2,3,4\), let \(\mathcal{S}_{t,q-1}=\{x_{t,p}^{\mathrm{acq}}\}_{p=1}^{q-1}\) and
\[
d_{\perp,t}(x,\mathcal{S})=\min_{x^{\mathrm{ref}}\in\mathcal{S}}
\left\|\mathcal{P}_{V_{r,t}}^{\perp}(x-x^{\mathrm{ref}})\right\|_2,
\]
where \(\mathcal{P}_{V_{r,t}}^{\perp}\) is the orthogonal projection onto the complement of the current subspace. With \(\mathcal{A}_{t,q}=\mathcal{U}_t^{(8)}\setminus\mathcal{S}_{t,q-1}\), the remaining references satisfy
\[
x_{t,q}^{\mathrm{acq}}\in\arg\max_{x\in\mathcal{A}_{t,q}}
\left[\widetilde a_t(x)+0.5\,\widetilde d_{\perp,t}(x,\mathcal{S}_{t,q-1})\right],
\]
where the acquisition and diversity terms are normalized on the available pool.

Define \(\mathcal{K}_{\mathrm{ref}}=\{\mathrm{cent},\mathrm{inc},\mathrm{elite},\mathrm{acq}\}\) and \(\mathcal{K}=\mathcal{K}_{\mathrm{ref}}\cup\{\mathrm{axis}\}\). The labeled portfolio is
\[
\begin{aligned}
\mathcal{R}_t={}&\{(x_t^{\mathrm{cent}},\mathrm{cent}),(x_t^{\mathrm{inc}},\mathrm{inc}),
(x_t^{\mathrm{elite}},\mathrm{elite})\}\\
&{}\uplus\{(x_{t,q}^{\mathrm{acq}},\mathrm{acq}):q=1,\ldots,4\}.
\end{aligned}
\]
We denote this construction by
\[
\mathcal{R}_t=\mathsf{Portfolio}(\mathcal{D}_t,a_t,V_{r,t},\mathcal{U}_t).
\]

Before axis rescue, the candidate shares are 25\% centroid, 25\% incumbent, 20\% elite centroid, and 30\% acquisition-guided references. The tuned share \(\rho_{\mathrm{axis}}\in\{0,0.05,0.10\}\) is taken from the acquisition-guided share. For \(P=5{,}000\), the allocations are:
\begin{center}
\footnotesize
\setlength{\tabcolsep}{2.8pt}
\renewcommand{\arraystretch}{1.05}
\begin{tabular}{@{}c r r r r r@{}}
\toprule
\(\rho_{\mathrm{axis}}\) & Cent. & Inc. & Elite & Acq. & Axis\\
\midrule
0    & 1250 & 1250 & 1000 & 1500 & 0\\
0.05 & 1250 & 1250 & 1000 & 1250 & 250\\
0.10 & 1250 & 1250 & 1000 & 1000 & 500\\
\bottomrule
\end{tabular}
\end{center}
The resulting allocation vector is
\[
\begin{aligned}
\mathbf{P}
&=\mathsf{Allocate}(P,\rho_{\mathrm{axis}})\\
&=(P_{\mathrm{cent}},P_{\mathrm{inc}},P_{\mathrm{elite}},
P_{\mathrm{acq}},P_{\mathrm{axis}}).
\end{aligned}
\]
The acquisition-guided allocation is divided as evenly as possible among its four references, with any remainder assigned to the final reference.

\pdfdest name{appendix-s1-ss2-p1-source-h2} xyz
\pdfoutline goto name{appendix-s1-ss2-p1-source-h2} {Subspace and Axis-Rescue Candidate Operators}

\subsubsection{Subspace and Axis-Rescue Candidate Operators}

For \(\kappa\in\mathcal{K}_{\mathrm{ref}}\), write \(\mathcal{R}_{t,\kappa}=\{(x_{t,\kappa,q}^{\mathrm{ref}},\kappa)\}_{q=1}^{M_\kappa}\), where \(M_{\mathrm{acq}}=4\) and the other types have \(M_\kappa=1\). Let \(P_{\kappa,q}\) be the integer allocation for reference \(q\), with \(\sum_qP_{\kappa,q}=P_\kappa\). The ordinary candidates are
\[
\mathcal{C}_{t,\kappa}^{\mathrm{sub}}
=\biguplus_{q=1}^{M_\kappa}
\{(x_{q,b}^{(\kappa)},\kappa):b=1,\ldots,P_{\kappa,q}\},
\]
where
\[
\begin{aligned}
x_{q,b}^{(\kappa)}
&=\Pi_{\mathcal{X}}\left(x_{t,\kappa,q}^{\mathrm{ref}}+V_{r,t}z_{q,b}^{(\kappa)}\right),\\
(z_{q,b}^{(\kappa)})_\ell
&\overset{\mathrm{iid}}{\sim}\mathrm{U}[-s_{t,\kappa},s_{t,\kappa}],
\qquad \ell=1,\ldots,r.
\end{aligned}
\]
Here, \(\biguplus\) denotes a label-preserving multiset union, and \(\Pi_{\mathcal{X}}\) maps a generated point back to the feasible domain. Thus,
\[
\begin{aligned}
\mathcal{C}_t^{\mathrm{sub}}
&=\mathsf{Subspace}(\mathcal{R}_t,V_{r,t},\Theta_t,\mathbf{P})\\
&=\biguplus_{\kappa\in\mathcal{K}_{\mathrm{ref}}}\mathcal{C}_{t,\kappa}^{\mathrm{sub}}.
\end{aligned}
\]

For axis rescue, define
\[
E_{t,j}=\|(V_{r,t})_{j,:}\|_2^2,\qquad
p_{t,j}=\frac{(E_{t,j}+10^{-9})^{-1}}
{\sum_{d=1}^{D}(E_{t,d}+10^{-9})^{-1}}.
\]
For \(b=1,\ldots,P_{\mathrm{axis}}\), let \((x_b^{\mathrm{ref}},\kappa_b^{\mathrm{ref}})\in\mathcal{R}_t\) be assigned by a round-robin traversal. Generate
\[
\begin{aligned}
x_b^{\mathrm{axis}}
&=\Pi_{\mathcal{X}}\left(x_b^{\mathrm{ref}}+V_{r,t}z_b+\delta_be_{J_b}\right),\\
(z_b)_\ell
&\overset{\mathrm{iid}}{\sim}
\mathrm{U}[-s_{t,\kappa_b^{\mathrm{ref}}},s_{t,\kappa_b^{\mathrm{ref}}}],
\qquad \ell=1,\ldots,r,
\end{aligned}
\]
with
\[
\begin{aligned}
J_b&\sim\operatorname{Cat}(p_{t,1},\ldots,p_{t,D}),\\
\bar{s}_{t,\mathrm{axis}}&=\max\{s_{t,\mathrm{axis}},0.05\},\\
\delta_b&\sim\mathrm{U}[-c\bar{s}_{t,\mathrm{axis}},c\bar{s}_{t,\mathrm{axis}}],
\end{aligned}
\]
where \(e_{J_b}\in\mathbb{R}^D\) is the corresponding standard coordinate vector and \(c\in[0.05,0.30]\). Hence,
\[
\begin{aligned}
\mathcal{C}_t^{\mathrm{axis}}
&=\mathsf{Axis}(\mathcal{R}_t,V_{r,t},\Theta_t,P_{\mathrm{axis}},c)\\
&=\{(x_b^{\mathrm{axis}},\mathrm{axis}):b=1,\ldots,P_{\mathrm{axis}}\}.
\end{aligned}
\]
The subspace displacement uses the anchor-reference scale, the axis displacement uses \(s_{t,\mathrm{axis}}\), and selection of an axis candidate updates the axis-source state. The full labeled candidate multiset is \(\mathcal{C}_t=\mathcal{C}_t^{\mathrm{sub}}\uplus\mathcal{C}_t^{\mathrm{axis}}\).

\pdfdest name{appendix-s1-ss2-p1-source-h3} xyz
\pdfoutline goto name{appendix-s1-ss2-p1-source-h3} {Scale-Adaptation Operator}

\subsubsection{Scale-Adaptation Operator}

Each \(\kappa\in\mathcal{K}\) maintains \(\theta_{t,\kappa}=(s_{t,\kappa},u_{t,\kappa},v_{t,\kappa})\), containing its sampling scale and consecutive-success and consecutive-failure counters, with \(\Theta_t=(\theta_{t,\kappa})_{\kappa\in\mathcal{K}}\). Define
\[
y_t^{\mathrm{best}}=\max_{(x_i,y_i)\in\mathcal{D}_t}y_i,\qquad
\eta_{t+1}=\mathbf{1}\{y_{t+1}>y_t^{\mathrm{best}}+10^{-9}\}.
\]
For a generic state \(\theta=(s,u,v)\), the provisional counters are
\[
(\widetilde u,\widetilde v)=
\begin{cases}
(u+1,0),&\eta=1,\\
(0,v+1),&\eta=0.
\end{cases}
\]
The updated scale is
\[
s^+=
\begin{cases}
\min\{1,1.2s\},&\widetilde u=3,\\
\max\{0.03,0.5s\},&\widetilde v=10,\\
s,&\text{otherwise}.
\end{cases}
\]
The updated counters are
\[
u^+=\widetilde u\,\mathbf{1}\{\widetilde u<3\},\qquad
v^+=\widetilde v\,\mathbf{1}\{\widetilde v<10\}.
\]
Let \(\mathsf{ScaleUpdate}(\theta;\eta)=(s^+,u^+,v^+)\). Only the selected source type changes:
\[
[\mathsf{Adapt}(\Theta_t;\kappa,\eta)]_{\kappa'}=
\begin{cases}
\mathsf{ScaleUpdate}(\theta_{t,\kappa};\eta),&\kappa'=\kappa,\\
\theta_{t,\kappa'},&\kappa'\neq\kappa.
\end{cases}
\]

\pdfdest name{appendix-s1-ss2-p1-source-h4} xyz
\pdfoutline goto name{appendix-s1-ss2-p1-source-h4} {Formal Candidate-Generation and Scale-Update Procedure}

\subsubsection{Formal Candidate-Generation and Scale-Update Procedure}

Let \(M_{\mathrm{TF}}\) denote the shared frozen TabPFN V3 backend. Under this fixed backend, we write
\[
(a_t,V_{r,t},\mathcal{U}_t)=\mathsf{GITBOState}(\mathcal{D}_t;r)
\]
for the inherited \emph{GIT-BO} computation that produces the acquisition function \(a_t\), constructs \(V_{r,t}\in\mathbb{R}^{D\times r}\) from predictive-mean gradients, and supplies the acquisition-scored pool \(\mathcal{U}_t\). The augmented-reference and axis-rescue operations are defined above. Selection is denoted by
\[
\mathsf{Select}(a,\mathcal{C})\in\arg\max_{(x,\kappa)\in\mathcal{C}}a(x).
\]

\begin{breakablealgorithm}
\captionof{algorithm}{Detailed \emph{GIT-BO-AR} candidate generation and scale adaptation}
\label{alg:gitbo-ar-detailed}
\kern 2pt
\hrule height 0.4pt
\kern 3pt
\footnotesize
\raggedright
\begin{algorithmic}[1]
\REQUIRE \(g:\mathcal{X}\to\mathbb{R}\), \(\mathcal{D}_0\), \(T\), \(r\), and \(M_{\mathrm{TF}}\)
\REQUIRE \(P=5{,}000\), \(s_0\), \(\rho_{\mathrm{axis}}\), and \(c\)
\STATE \(\theta_{0,\kappa}\leftarrow(s_0,0,0)\quad(\kappa\in\mathcal{K})\)
\STATE \(\Theta_0\leftarrow(\theta_{0,\kappa})_{\kappa\in\mathcal{K}}\)
\STATE \(\mathbf{P}\leftarrow\mathsf{Allocate}(P,\rho_{\mathrm{axis}})\)
\FOR{\(t=0,\ldots,T-1\)}
    \STATE \((a_t,V_{r,t},\mathcal{U}_t)\leftarrow\mathsf{GITBOState}(\mathcal{D}_t;r)\)
    \STATE \(\mathcal{R}_t\leftarrow\mathsf{Portfolio}(\mathcal{D}_t,a_t,V_{r,t},\mathcal{U}_t)\)
    \STATE \(\mathcal{C}_t^{\mathrm{sub}}\leftarrow\mathsf{Subspace}(\mathcal{R}_t,V_{r,t},\Theta_t,\mathbf{P})\)
    \STATE \(\mathcal{C}_t^{\mathrm{axis}}\leftarrow\mathsf{Axis}(\mathcal{R}_t,V_{r,t},\Theta_t,P_{\mathrm{axis}},c)\)
    \STATE \(\mathcal{C}_t\leftarrow\mathcal{C}_t^{\mathrm{sub}}\uplus\mathcal{C}_t^{\mathrm{axis}}\)
    \STATE \((x_{t+1},\kappa_{t+1})\leftarrow\mathsf{Select}(a_t,\mathcal{C}_t)\)
    \STATE \(y_t^{\mathrm{best}}\leftarrow\max_{(x_i,y_i)\in\mathcal{D}_t}y_i\)
    \STATE \(y_{t+1}\leftarrow g(x_{t+1})\)
    \STATE \(\eta_{t+1}\leftarrow\mathbf{1}\{y_{t+1}>y_t^{\mathrm{best}}+10^{-9}\}\)
    \STATE \(\Theta_{t+1}\leftarrow\mathsf{Adapt}(\Theta_t;\kappa_{t+1},\eta_{t+1})\)
    \STATE \(\mathcal{D}_{t+1}\leftarrow\mathcal{D}_t\cup\{(x_{t+1},y_{t+1})\}\)
\ENDFOR
\RETURN \(\arg\max_{(x,y)\in\mathcal{D}_T}y\)
\end{algorithmic}
\end{breakablealgorithm}

\FloatBarrier

\pdfoutline goto name{appendix-s2} count -3 {Benchmark Suite and Evaluation Protocol}
\section[Benchmark Suite and Evaluation Protocol]{\raisebox{.8\baselineskip}[0pt][0pt]{\pdfdest name{appendix-s2} xyz}Benchmark Suite and Evaluation Protocol}

\pdfdest name{appendix-s2-ss1} xyz
\pdfoutline goto name{appendix-s2-ss1} count -1 {Benchmark Suite and Instance Construction}

\subsection{Benchmark Suite and Instance Construction}

\tablename~\ref{tab:benchmark-inventory} inventories the 50 shifted-weighted analytic and 20 real-world tasks underlying the formal comparison. Six methods are evaluated on all 70 tasks, whereas \emph{RD-UCB} omits Leukemia, MuJoCo Ant, and MuJoCo Humanoid because their dimensions exceed 500 and is therefore evaluated on 67 tasks, yielding \(6\times70+67=487\) evaluated optimizer--task pairs. Section B.3 details these protocol-fixed exclusions and the resulting coverage.

The standard analytic definitions follow Momin Jamil and Xin-She Yang (2013). The shifted-weighted instances used in this study apply a shift and coordinate-wise weighting to these base functions, as specified later in this subsection. In \tablename~\ref{tab:benchmark-inventory}, the Scenario column summarizes the corresponding optimization setting for each real-world task and is left blank for analytic tasks. All optimizers maximize a score \(g\); a benchmark natively posed as minimizing \(f\) is exposed as \(g=-f\). The accompanying source guide provides public links and task-specific context.

\begin{table*}[t]
\centering
\scriptsize
\setlength{\tabcolsep}{2.2pt}
\renewcommand{\arraystretch}{0.92}
\begin{tabularx}{\textwidth}{@{}r l >{\hsize=.80\hsize\linewidth=\hsize\raggedright\arraybackslash}X l l >{\hsize=1.20\hsize\linewidth=\hsize\raggedright\arraybackslash}X c@{}}
\toprule
\textbf{ID(s)} & \textbf{Type} & \textbf{Task} & \textbf{D} & \textbf{Source} & \textbf{Scenario} & \textbf{Stoch.} \\
\midrule
1--5 & Analytic & Ackley & 100, 200, 300, 400, 500 & Jamil and Yang (2013) &  & No \\
6--10 & Analytic & Dixon Price & 100, 200, 300, 400, 500 & Jamil and Yang (2013) &  & No \\
11--15 & Analytic & Griewank & 100, 200, 300, 400, 500 & Jamil and Yang (2013) &  & No \\
16--20 & Analytic & Levy & 100, 200, 300, 400, 500 & Jamil and Yang (2013) &  & No \\
21--25 & Analytic & Michalewicz & 100, 200, 300, 400, 500 & Jamil and Yang (2013) &  & No \\
26--30 & Analytic & Powell & 100, 200, 300, 400, 500 & Jamil and Yang (2013) &  & No \\
31--35 & Analytic & Rastrigin & 100, 200, 300, 400, 500 & Jamil and Yang (2013) &  & No \\
36--40 & Analytic & Rosenbrock & 100, 200, 300, 400, 500 & Jamil and Yang (2013) &  & No \\
41--45 & Analytic & Sphere & 100, 200, 300, 400, 500 & Jamil and Yang (2013) &  & No \\
46--50 & Analytic & Styblinski Tang & 100, 200, 300, 400, 500 & Jamil and Yang (2013) &  & No \\
\midrule
51 & Real-world & active power loss & 153 & CEC2020 via \emph{GIT-BO} & Power-system operation & No \\
52 & Real-world & power ap plus fuel & 126 & CEC2020 via \emph{GIT-BO} & Power-system operation & No \\
53 & Real-world & power flow ap & 126 & CEC2020 via \emph{GIT-BO} & Power-system operation & No \\
54 & Real-world & power fuel cost & 126 & CEC2020 via \emph{GIT-BO} & Power-system operation & No \\
55 & Real-world & reactive power loss & 158 & CEC2020 via \emph{GIT-BO} & Power-system operation & No \\
56 & Real-world & reactive power phase & 118 & CEC2020 via \emph{GIT-BO} & Power-system operation & No \\
57 & Real-world & protein like & 64 & Stanton et al. (2024) & Protein-like sequence design & No \\
58 & Real-world & dna & 180 & LassoBench & Weighted-Lasso tuning & No \\
59 & Real-world & leukemia & 7129 & LassoBench & Weighted-Lasso tuning & No \\
60 & Real-world & mazda & 222 & JAXA Mazda & Three-car structural design & No \\
61 & Real-world & mazda sca & 148 & JAXA Mazda & Two-car structural design & No \\
62 & Real-world & mopta08 car & 124 & MOPTA08 & Automotive mass optimization & No \\
63 & Real-world & ant & 888 & MuJoCo/ARS & Locomotion policy search & Yes \\
64 & Real-world & humanoid & 6392 & MuJoCo/ARS & Locomotion policy search & Yes \\
65 & Real-world & walker policy & 102 & MuJoCo/ARS & Locomotion policy search & Yes \\
66 & Real-world & amlodipine mpo & 128 & PMO via HDBO & Molecular multi-property design & No \\
67 & Real-world & celecoxib rediscovery & 128 & PMO via HDBO & Molecule rediscovery & No \\
68 & Real-world & gsk3 beta & 128 & PMO via HDBO & GSK3$\beta$ activity optimization & No \\
69 & Real-world & rover 500 & 500 & Ensemble BO & Rover trajectory planning & No \\
70 & Real-world & svm & 388 & UCI CT slices & CT-slice SVR tuning & No \\
\bottomrule
\end{tabularx}
\caption{Formal 70-task inventory with sources and real-world optimization scenarios.}
\label{tab:benchmark-inventory}
\end{table*}

\paragraph{Benchmark sources and scenarios.}
\begingroup
\footnotesize
\begin{itemize}
\setlength{\itemsep}{2pt}
\setlength{\parsep}{0pt}
\setlength{\topsep}{2pt}
\item \textbf{Shifted-weighted analytic tasks (IDs 1--50).} The unshifted base functions and their standard definitions follow Momin Jamil and Xin-She Yang, \emph{A Literature Survey of Benchmark Functions for Global Optimization Problems} (\url{https://arxiv.org/abs/1308.4008}). The evaluated instances use the fixed shift and coordinate-wise weighting specified later in this subsection.
\item \textbf{CEC2020 power-system tasks (IDs 51--56).} These six constrained power-system tasks come from the CEC2020 real-world benchmark (\url{https://doi.org/10.1016/j.swevo.2020.100693}) and use the implementations distributed with \emph{GIT-BO} (\url{https://github.com/rosenyu304/GITBO}). They cover active-power loss, active-power-plus-fuel cost, active-power flow, fuel cost, reactive-power loss, and reactive-power phase.
\item \textbf{Ehrlich protein-like sequence design (ID 57).} The task follows the Ehrlich test-function paper (\url{https://arxiv.org/abs/2407.00236}) and the HDBO benchmark implementation (\url{https://github.com/MachineLearningLifeScience/hdbo_benchmark}). Within this suite, it is included in the real-world task group and evaluated through the cited closed-form protein-like sequence-design proxy.
\item \textbf{LassoBench DNA and Leukemia (IDs 58--59).} LassoBench (\url{https://github.com/ksehic/LassoBench}) formulates weighted-Lasso hyperparameter-optimization problems on the DNA-sequence classification and leukemia gene-expression datasets. DNA tunes 180 feature weights, whereas Leukemia tunes 7,129 feature weights for leukemia-type prediction.
\item \textbf{Mazda and Mazda SCA (IDs 60--61).} The official JAXA Mazda benchmark (\url{https://ladse.eng.isas.jaxa.jp/benchmark/}) provides constrained structural-design tasks for vehicle crashworthiness. Mazda jointly tunes 222 structural-part thicknesses for three car models, whereas Mazda SCA uses the corresponding 148-dimensional two-car problem.
\item \textbf{MOPTA08 (ID 62).} The official Edinburgh MOPTA08 release (\url{https://datashare.ed.ac.uk/handle/10283/8960}) provides a 124-dimensional large-scale multidisciplinary automotive mass-optimization problem.
\item \textbf{MuJoCo policies (IDs 63--65).} Ant, Humanoid, and Walker optimize locomotion-policy parameters using templates from the Augmented Random Search repository (\url{https://github.com/modestyachts/ARS}). The optimization score is the mean simulated episode return.
\item \textbf{Practical Molecular Optimization (IDs 66--68).} The task oracles follow the Practical Molecular Optimization benchmark (\url{https://github.com/wenhao-gao/mol_opt}) and are accessed through the HDBO benchmark implementation (\url{https://github.com/MachineLearningLifeScience/hdbo_benchmark}). Amlodipine MPO balances multiple molecular properties, Celecoxib rediscovery searches for molecules similar to the target drug, and GSK3 beta optimizes predicted activity against the GSK3 beta target. Each task is searched in a 128-dimensional SELFIES-VAE latent space.
\item \textbf{Rover trajectory planning (ID 69).} The objective follows the Ensemble BO implementation (\url{https://github.com/zi-w/Ensemble-Bayesian-Optimization}). Its 500 variables specify 250 two-dimensional B-spline control points, and the objective combines path cost, obstacle avoidance, and prescribed start and goal locations.
\item \textbf{SVM CT-slice localization (ID 70).} The data come from the UCI Relative Location of CT Slices dataset (\url{https://archive.ics.uci.edu/dataset/206/relative+location+of+ct+slices+on+axial+axis}). This 388-dimensional support-vector regression problem tunes 385 feature length scales together with the \(\varepsilon\), \(\gamma\), and \(C\) hyperparameters to predict axial CT-slice location.
\end{itemize}
\endgroup

\pdfdest name{appendix-s2-ss1-p2} xyz
\pdfoutline goto name{appendix-s2-ss1-p2} {Shifted-Weighted Analytic Construction}

\subsubsection{Shifted-Weighted Analytic Construction}

For each of the ten analytic function families in \tablename~\ref{tab:benchmark-inventory} and each \(D\in\{100,200,300,400,500\}\), let \(f_{\mathrm{std}}\) denote the standard analytic objective and let \(z^\star\in\arg\min_z f_{\mathrm{std}}(z)\) be one of its canonical global minimizers. On the common raw domain \(\mathcal{X}_{\mathrm{raw}}=[-5,5]^D\), the corresponding shifted-weighted task is
\[
f_{\mathrm{sw}}(x)
=
f_{\mathrm{std}}\!\left(z^\star+w\odot(x-a)\right),
\qquad x\in\mathcal{X}_{\mathrm{raw}},
\]
where \(\odot\) denotes coordinate-wise multiplication,
\[
\begin{aligned}
a&\sim\mathrm{U}([-4,4]^D),\\
w_j&=10^{-3(j-1)/(D-1)},\qquad j=1,\ldots,D.
\end{aligned}
\]
The vector \(a\) is sampled once for each function--dimension task and then fixed across all optimizers and random seeds. The ten function families and five dimensions yield the 50 analytic tasks in the formal suite.

At \(x=a\), the transformed input equals \(z^\star\), so
\[
f_{\mathrm{sw}}(a)=f_{\mathrm{std}}(z^\star).
\]
Because \(z^\star\) is a global minimizer of \(f_{\mathrm{std}}\), \(a\) is a global minimizer of \(f_{\mathrm{sw}}\). The shift places this minimizer at a random interior location and breaks the origin-centered and repeated-coordinate optimum patterns of the corresponding standard functions. The geometric weights satisfy \(w_1=1\) and \(w_D=10^{-3}\), introducing heterogeneous coordinate sensitivities over three orders of magnitude.

Optimizers operate on the normalized domain \([0,1]^D\). The raw and normalized coordinates are related by
\[
x_j=-5+10u_j,
\qquad u_j\in[0,1],
\]
and the normalized minimizer satisfies
\[
u_j^\star=\frac{a_j+5}{10}\in[0.1,0.9],
\qquad j=1,\ldots,D.
\]
Hence the optimum remains strictly inside the normalized search domain. Consistent with the maximization convention used throughout the evaluation, every optimizer receives the score
\[
g(u)=-f_{\mathrm{sw}}\!\left(x(u)\right).
\]

\FloatBarrier

\pdfdest name{appendix-s2-ss2} xyz
\pdfoutline goto name{appendix-s2-ss2} count -2 {Meta-Tuning and Search Spaces}

\subsection{Meta-Tuning and Search Spaces}

\begin{table*}[t]
\centering
\small
\setlength{\tabcolsep}{2.5pt}
\renewcommand{\arraystretch}{1.08}
\begin{tabularx}{\textwidth}{@{}l >{\raggedright\arraybackslash}p{0.24\textwidth} l l X@{}}
\toprule
\textbf{Optimizer} & \textbf{Parameter} & \textbf{Type} & \textbf{Default} & \textbf{Search domain} \\
\midrule
\emph{TIPBO} & Robust-score clip \(z_{\mathrm{clip}}\) & categorical & 2 & \(\{1,2,3,4\}\) \\
 & Elite fraction \(\rho_{\mathrm{elite}}\) & categorical & 0.1 & \(\{0.05,0.1,0.2,0.3\}\) \\
 & TabPFN mean weight \(\beta\) & continuous & 1 & \([0,1]\) \\
\addlinespace[1.5pt]
\emph{BO-DSP} & Acquisition restarts & integer & 4 & \([2,20]\), log scale \\
 & Raw acquisition samples & integer & 512 & \([256,2048]\), log scale \\
 & Lengthscale-prior location \(\mu_0\) & continuous & 1.41421 & \([1,2.2]\) \\
 & Lengthscale-prior scale \(\sigma_0\) & continuous & 1.73205 & \([1.5,2.3]\), log scale \\
\addlinespace[1.5pt]
\emph{GIT-BO} & Subspace rank \(r\) & integer & 10 & \(\left[5,\max\{5,\min(40,D)\}\right]\) \\
 & Sampling scale & continuous & 0.2 & \([0.05,1]\), log scale \\
 & Acquisition rule & categorical & Quantile-UCB-95 & \shortstack[l]{SamplingUCB, Quantile-UCB-95,\\ Quantile-UCB-97.5, Quantile-UCB-99.5} \\
\addlinespace[1.5pt]
\emph{GIT-BO-AR} & Subspace rank \(r\) & integer & 10 & \(\left[5,\max\{5,\min(40,D)\}\right]\) \\
 & Sampling scale & continuous & 0.2 & \([0.05,1]\), log scale \\
 & Acquisition rule & categorical & Quantile-UCB-95 & \shortstack[l]{SamplingUCB, Quantile-UCB-95,\\ Quantile-UCB-97.5, Quantile-UCB-99.5} \\
 & Axis-rescue share \(\rho_{\mathrm{axis}}\) & categorical & 0.05 & \(\{0,0.05,0.1\}\) \\
 & Axis-rescue scale factor & continuous & 0.15 & \([0.05,0.3]\), log scale \\
\addlinespace[1.5pt]
\emph{TuRBO} & Batch size & integer & 1 & \([1,8]\) \\
 & Number of candidates & integer & 1024 & \([128,8192]\), log scale \\
 & Initial trust-region length & continuous & 0.8 & \([0.1,1.6]\), log scale \\
\addlinespace[1.5pt]
\emph{BAxUS} & New bins per split & integer & 3 & \([1,5]\) \\
 & Number of candidates & integer & 256 & \([128,4096]\), log scale \\
 & Initial trust-region length & continuous & 0.8 & \([0.1,1.6]\), log scale \\
\addlinespace[1.5pt]
\emph{RD-UCB} & Exploration scale & continuous & 0.5 & \([0.1,2]\), log scale \\
 & Random-graph size fraction & continuous & 0.2 & \([0.05,0.5]\) \\
 & Grid size & integer & 1000 & \([128,2000]\), log scale \\
 & Graph-sampling iterations & integer & 100 & \([20,200]\), log scale \\
 & Kernel lengthscale & continuous & 0.1 & \([0.01,1]\), log scale \\
\bottomrule
\end{tabularx}
\caption{Per-task meta-tuning search spaces.}
\label{tab:search-spaces}
\end{table*}

\pdfdest name{appendix-s2-ss2-p2} xyz
\pdfoutline goto name{appendix-s2-ss2-p2} {Meta-Tuning Procedure}

\subsubsection{Meta-Tuning Procedure}

Each evaluated optimizer--task pair receives a common 20-trial search with 100 objective evaluations per trial. The first ten trials comprise one default configuration, six local variants and three exploratory configurations. A Tree-structured Parzen Estimator (TPE) proposes trials 11--20. We select the lowest normalized regret-AUC among the successful trials. This task-adapted design compares the settings found for each task. Transfer of a single setting to new tasks would require a different evaluation.

\emph{TIPBO} also receives a taskwise schedule-selection stage. We compare five schedules on each task using seed 0 and 100 additional evaluations per schedule. Three schedules use \(K\in\{1,5,10\}\) with the audit disabled. The other two use \(K\in\{5,10\}\) with the audit enabled. We freeze the best-scoring schedule together with the selected optimizer parameters before the ten-seed evaluation. \emph{TIPBO}, \emph{GIT-BO}, and \emph{GIT-BO-AR} use the same frozen TabPFN V3 backend in that evaluation.

The first trial evaluates the method's default configuration. Each of trials 2--7 independently samples a local variant around that default. For each numeric parameter \(\vartheta\) with default value \(\vartheta_0\) and bounds \([l,h]\), a linear-scale value is drawn as \(\vartheta'\sim\mathcal{N}(\vartheta_0,[0.12(h-l)]^2)\), whereas a positive log-scaled value is drawn according to \(\log\vartheta'\sim\mathcal{N}(\log\vartheta_0,\sigma_{\log}^2)\), where \(\sigma_{\log}=\max\{0.05,0.12(\log h-\log l)\}\). Real-valued samples are clipped to \([l,h]\); integer-valued samples are rounded to the nearest integer and then clipped to the integer bounds. Each categorical parameter retains its default with probability \(0.8\) and otherwise selects uniformly from its non-default choices.

Trials 8--10 are aggressive exploratory configurations designed to broaden coverage before the TPE stage. For each trial, every linear-scale numeric parameter \(\vartheta\) with bounds \([l,h]\) is independently sampled uniformly from \(\{l,h,l+0.1(h-l),h-0.1(h-l)\}\). For each positive log-scaled parameter with default value \(\vartheta_0\), the corresponding value is independently sampled uniformly from \(\{l,h,\sqrt{l\vartheta_0},\sqrt{h\vartheta_0}\}\). Integer-valued selections are rounded to the nearest integer and clipped to their integer bounds. Each categorical parameter is sampled uniformly from its non-default choices, retaining the default only when no alternative exists. These three trials emphasize boundary and intermediate settings before the model-based TPE proposals in trials 11--20.

Trials 11--20 are proposed sequentially by a Tree-structured Parzen Estimator (TPE) fitted only to outcomes available before each proposal. At each step, successful completed trials contribute normalized regret-AUC values computed from the currently available successful trajectories. For subsequent TPE proposals, a failed trial is assigned a penalty larger than the worst available successful value, but failed trials are ineligible for final configuration selection. After all 20 trials, the successful trajectories for each optimizer--task pair are rescored using the main-paper normalized-regret and trapezoidal-AUC definitions with \(T=100\), taking the best and worst incumbent scores observed across those successful tuning trajectories as the Stage~1 normalization bounds. The configuration with the smallest resulting regret-AUC in the common search is selected, with an exact tie resolved in favor of the earlier trial.

\pdfdest name{appendix-s2-ss2-p3} xyz
\pdfoutline goto name{appendix-s2-ss2-p3} {Optimizer-Specific Search Spaces}

\subsubsection{Optimizer-Specific Search Spaces}

\tablename~\ref{tab:search-spaces} reports the behaviorally active hyperparameters varied during meta-tuning and their corresponding search spaces for the seven evaluated optimizers.

\pdfdest name{appendix-s2-ss3} xyz
\pdfoutline goto name{appendix-s2-ss3} count -3 {Formal Evaluation Protocol and Coverage}

\subsection{Formal Evaluation Protocol and Coverage}

This subsection supplements the two-stage evaluation protocol in the main paper with the shared-initialization, statistical-comparison, and coverage details used in the formal comparison.

The formal runs reuse 700 precomputed task--seed initialization histories, with every optimizer evaluated on the same task--seed pair receiving identical observations; each point in a proposed batch counts as one charged evaluation.

\pdfdest name{appendix-s2-ss3-p1-source-h2} xyz
\pdfoutline goto name{appendix-s2-ss3-p1-source-h2} {Shared Initial Observation Histories}

\subsubsection{Shared Initial Observation Histories}

For task \(b\) and seed \(s\), every available optimizer receives the same evaluated history \(\mathcal D_0^{b,s}\). The 70 tasks and ten seeds define 700 histories, each identified by task, seed, shape, and content hash. Deterministic tasks use 100 unique scrambled Sobol points. MuJoCo histories contain 80 unique points; ten are evaluated twice more and each triplicate is averaged, producing 80 saved rows from 100 offline evaluations. Exact reproduction reuses these saved averages. The 500 charged evaluations follow the initial history, and each point in a batch counts once. On MuJoCo tasks, the reported incumbent is the best observed score, including these initial averages. The final incumbent is taken from the trajectory without an independent reevaluation.

\pdfdest name{appendix-s2-ss3-p1-source-h5} xyz
\pdfoutline goto name{appendix-s2-ss3-p1-source-h5} {Primary Paired Statistical Comparison}

\subsubsection{Primary Paired Statistical Comparison}

The primary comparison with the strongest baseline uses a two-sided paired Wilcoxon signed-rank test on the 70 task-level, ten-seed mean regret-AUC values; seeds are averaged first and are not treated as independent replicates. \emph{TIPBO} has lower regret-AUC on 51 of 70 tasks, and the test gives \(W=497\) and \(p=1.28\times10^{-5}\). As a dependence sensitivity check, the five dimensions of each analytic function are first averaged into one block, leaving 30 blocks (ten analytic families and 20 real-world tasks); 24 of 30 favor \emph{TIPBO} and the paired test remains significant \((W=82,\ p=0.00134)\). Across all 70 tasks, the unweighted means of task-level normalized regret-AUC are 0.2149 for \emph{TIPBO} and 0.2613 for \emph{BO-DSP}. The paired taskwise difference (\emph{TIPBO} minus \emph{BO-DSP}) has median \(-0.0081\) and quartiles \(-0.0406\) and \(0.0010\). These effects are expressed in units of the empirical taskwise score range. The pointwise trajectory bands do not enter the paired test.

\pdfdest name{appendix-s2-ss3-p2} xyz
\pdfoutline goto name{appendix-s2-ss3-p2} {Coverage and RD-UCB Exclusions}

\subsubsection{Coverage and \emph{RD-UCB} Exclusions}

The formal comparison contains 487 optimizer--task pairs, 4,870 trajectories, and 2,435,000 charged evaluations. Every included trajectory passes optimizer, task, dimension, seed, budget, and shared-initialization checks; six methods aggregate over 70 tasks and \emph{RD-UCB} over 67. On the 67 tasks where all seven methods ran, their mean ranks in ascending order are \emph{TIPBO} 1.51, \emph{BO-DSP} 2.21, \emph{GIT-BO-AR} 3.85, \emph{GIT-BO} 4.34, \emph{TuRBO} 5.01, \emph{RD-UCB} 5.34, and \emph{BAxUS} 5.73.

The three protocol-fixed \(D>500\) exclusions are LassoBench Leukemia \((D=7{,}129)\), MuJoCo Ant \((D=888)\), and MuJoCo Humanoid \((D=6{,}392)\), each corresponding to ten seeded formal trajectories. The protocol restricts the evaluated \emph{RD-UCB} implementation to \(D\leq500\) because each iteration updates a dependency graph over all \(D\) coordinates, refits the additive GP, and performs message-passing acquisition. On the reported platform, using each task's frozen configuration, the pooled median runtime across ten analytic functions and ten seeds at each dimension (100 runs) rises from 1,095 s at \(D=100\) to 10,671 s at \(D=500\), a 9.7-fold increase. Consequently, running the evaluated \emph{RD-UCB} implementation on these \(D>500\) tasks is computationally impractical, and the corresponding optimizer--task pairs are excluded from the formal comparison.

\FloatBarrier

\pdfdest name{appendix-s3} xyz
\pdfoutline goto name{appendix-s3} count -2 {Complete Formal Results and Efficiency}

\section{Complete Formal Results and Efficiency}

\pdfdest name{appendix-s3-ss1} xyz
\pdfoutline goto name{appendix-s3-ss1} count -2 {Real-World and Complete Taskwise Results}

\subsection{Real-World and Complete Taskwise Results}

\pdfdest name{appendix-s3-ss1-p1} xyz
\pdfoutline goto name{appendix-s3-ss1-p1} {Real-World Task Breakdown}

\subsubsection{Real-World Task Breakdown}

\figurename~\ref{fig:appendix-realworld-ranks} reports within-task normalized regret-AUC ranks on the 20 real-world tasks, computed from each method's ten-seed mean regret-AUC. Gray cells mark protocol-fixed \emph{RD-UCB} exclusions, and the outlined row marks SVM CT-slice, the only real-world task led by \emph{GIT-BO-AR}. The matrix complements the aggregate mean ranks in the main paper by showing task-specific variation in method ordering. Across the 20 real-world tasks, \emph{TIPBO} ranks first on 10 and in the top two on 16; \emph{GIT-BO}, \emph{BO-DSP}, and \emph{GIT-BO-AR} rank first on five, four, and one task, respectively. The four real-world tasks on which \emph{TIPBO} falls outside the top two are SVM CT-slice and the three CEC2020 tasks involving active-power-plus-fuel, active-power flow, and fuel cost; \emph{GIT-BO} ranks first on the three CEC2020 tasks. Detailed taskwise results are reported in \tablename~\ref{tab:taskwise-all-results}.

\pdfdest name{appendix-s3-ss1-p2} xyz
\pdfoutline goto name{appendix-s3-ss1-p2} {Complete Taskwise Metrics}

\subsubsection{Complete Taskwise Metrics}

\tablename~\ref{tab:taskwise-all-results} reports, for all 487 evaluated optimizer--task pairs, the ten-seed means of three quantities. Normalized regret-AUC is the trapezoidal average of normalized incumbent regret across the 500 formal evaluations; it rewards improvement that occurs early and is sustained. Final normalized regret (FNR) is the normalized incumbent regret after the 500th evaluation and measures final solution quality. Complete-trajectory wall-clock time is the elapsed time of the full 500-evaluation run and describes computational cost rather than optimization quality. Lower is better for regret-AUC and FNR. These two metrics are shown to three significant digits by default, and their unique taskwise minima among available methods are bolded. Wall-clock times are rounded to the nearest second. Em dashes mark the three protocol-fixed \emph{RD-UCB} exclusions.

Across the 70 tasks, \emph{TIPBO} attains the lowest unrounded mean regret-AUC on 43 tasks and the lowest mean FNR on 40. \emph{BO-DSP} is second by this count, with 16 and 18 tasks, respectively. The remaining regret-AUC minima occur for \emph{GIT-BO} on 5, \emph{TuRBO} on 3, \emph{GIT-BO-AR} on 2, \emph{RD-UCB} on 1, \emph{BAxUS} on 0. For FNR, the corresponding counts are 5, 5, 2, 0, 0 for \emph{GIT-BO-AR}, \emph{GIT-BO}, \emph{TuRBO}, \emph{RD-UCB}, \emph{BAxUS}. Every task has a unique minimum for both measures.

\FloatBarrier

\pdfdest name{appendix-s3-ss2} xyz
\pdfoutline goto name{appendix-s3-ss2} {Wall-Clock Comparison}

\subsection{Wall-Clock Comparison}

For each task, the complete 500-evaluation trajectory time is averaged over ten seeds for every available method. Each task-level mean is divided by the smallest such mean on that task, and the resulting ratios are aggregated geometrically across the method's evaluated tasks.

\tablename~\ref{tab:wallclock-summary} gives the complete seven-method comparison. Quality is each method's available-task mean normalized regret-AUC rank; \emph{RD-UCB} uses its 67 evaluated tasks and all other methods use 70. Main-paper Figure 5 visualizes the same quality--runtime coordinates, while the final trajectory atlas reports the running-time trajectories. \emph{TIPBO} combines the best quality rank (1.49) with a \(2.59\times\) runtime ratio and a median of 969.4 s across the 70 taskwise ten-seed mean runtimes; \emph{BO-DSP} is second in quality (2.24) but has a larger \(3.03\times\) ratio. \emph{BAxUS} occupies the speed-oriented end at \(1.25\times\) and 455.0 s, but its quality rank is 5.64. The table therefore reports an aggregate quality--runtime trade-off, not a claim that one method is fastest on every task.

\setcounter{table}{3}
\begin{table}[H]
\centering
\scriptsize
\setlength{\tabcolsep}{2.5pt}
\begin{tabular}{@{}lrrrr@{}}
\toprule
\textbf{Method} & \textbf{Tasks} & \textbf{Quality rank} & \textbf{Runtime ratio} & \textbf{Median (s)} \\
\midrule
\emph{TIPBO} & 70 & 1.49 & \(2.59\times\) & 969.4 \\
\emph{BO-DSP} & 70 & 2.24 & \(3.03\times\) & 1038.5 \\
\emph{GIT-BO-AR} & 70 & 3.86 & \(3.79\times\) & 1527.3 \\
\emph{GIT-BO} & 70 & 4.36 & \(3.88\times\) & 1373.3 \\
\emph{TuRBO} & 70 & 5.00 & \(3.96\times\) & 1954.2 \\
\emph{RD-UCB} & 67 & 5.34 & \(8.21\times\) & 3542.7 \\
\emph{BAxUS} & 70 & 5.64 & \(1.25\times\) & 455.0 \\
\bottomrule
\end{tabular}
\caption{Optimization quality and wall-clock time over evaluated tasks.}
\label{tab:wallclock-summary}
\end{table}
\setcounter{table}{2}

\FloatBarrier
\onecolumn
\begin{center}
\includegraphics[width=.94\textwidth]{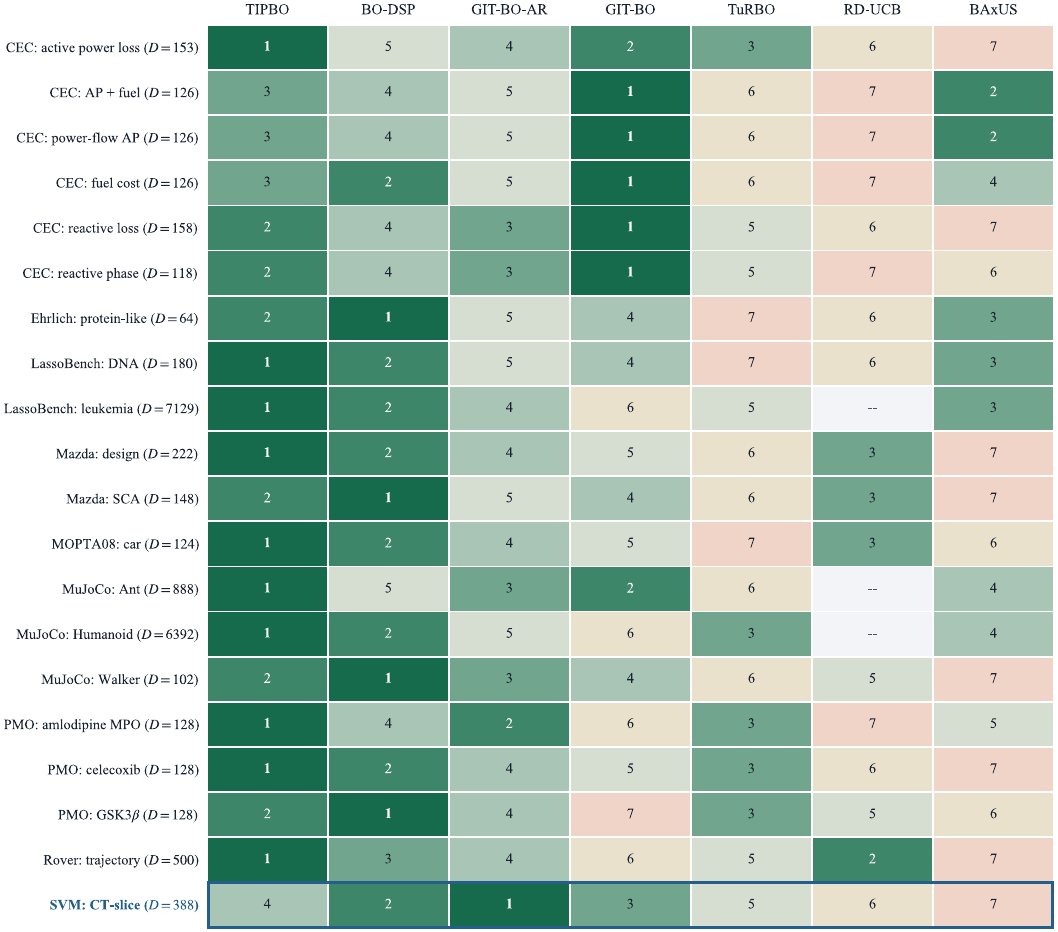}
\captionof{figure}{Within-task normalized regret-AUC ranks on 20 real-world and engineering tasks.}
\label{fig:appendix-realworld-ranks}
\end{center}
\input{appendix_tables/table_complete_taskwise_results.tex}

\setcounter{table}{4}
\begin{multicols*}{2}
\raggedcolumns

\FloatBarrier

\pdfdest name{appendix-s4} xyz
\pdfoutline goto name{appendix-s4} count -3 {Diagnostics, Repairs, and Ablation}

\section{Diagnostics, Repairs, and Ablation}

\pdfdest name{appendix-s4-ss1} xyz
\pdfoutline goto name{appendix-s4-ss1} {Structural-Bias Diagnostic}

\subsection{Structural-Bias Diagnostic}

This diagnostic examines whether optimizer rankings on standard analytic benchmarks are sensitive to optimizer--benchmark geometric alignment. It compares standard and shifted-weighted variants of Powell and Rastrigin; the latter move the optimum from the origin to a random interior location, disrupt repeated-coordinate structure, and introduce heterogeneous coordinate sensitivities. The evaluated methods span dense linear embeddings (ALEBO), adaptive sparse embeddings (\emph{BAxUS}), centroid-anchored gradient-informed subspaces (\emph{GIT-BO}), and full-space GPBO with a dimension-scaled ARD lengthscale prior (\emph{BO-DSP}). Both conditions are evaluated at \(D\in\{100,300,500\}\) using matched seeds \(\{0,1,2\}\) and 500 charged evaluations per run.

For each function--dimension task, the shifted optimum and coordinate weights are shared across methods and seeds. This design yields 144 runs, corresponding to nine matched standard/shifted-weighted trajectory pairs for each function and method.
For each run, normalized regret-AUC is the trapezoidal average of normalized incumbent regret over the 500 evaluations; lower values indicate earlier and more sustained improvement. The annotated contrast is
\[
\Delta=
\overline{\mathrm{AUC}}_{\mathrm{shifted\text{-}weighted}}
-
\overline{\mathrm{AUC}}_{\mathrm{standard}},
\]
where positive values indicate a higher normalized regret-AUC on the shifted-weighted condition. Normalization is performed within each task and condition, so the bars summarize performance on each condition's normalized scale; Section~H.1 complements this comparison by measuring raw regret directly against the known global minimum of zero across shift-only and weight-only controls. Because the conditions are matched one-to-one, \(\Delta\) also equals the mean of the nine paired differences. \tablename~\ref{tab:structural-bias-summary} reports the corresponding numerical values.

\begin{table}[H]
\centering
\scriptsize
\setlength{\tabcolsep}{1.8pt}
\renewcommand{\arraystretch}{1.05}
\begin{tabular}{@{}llrrr@{}}
\toprule
\textbf{Function} & \textbf{Method}
& \shortstack{\textbf{Standard}\\mean \(\pm\) SEM}
& \shortstack{\textbf{Shifted-weighted}\\mean \(\pm\) SEM}
& \(\boldsymbol{\Delta}\) \\
\midrule
Powell
& ALEBO
& \(0.0163\pm0.0031\)
& \(0.2097\pm0.0285\)
& \(+0.1934\) \\
Powell
& \emph{BAxUS}
& \(\mathbf{0.0003}\pm0.0001\)
& \(0.3845\pm0.0429\)
& \(+0.3842\) \\
Powell
& \emph{GIT-BO}
& \(0.0012\pm0.0002\)
& \(0.1655\pm0.0149\)
& \(+0.1643\) \\
Powell
& \emph{BO-DSP}
& \(0.1601\pm0.0284\)
& \(\mathbf{0.1181}\pm0.0232\)
& \(-0.0420\) \\
\midrule
Rastrigin
& ALEBO
& \(0.2916\pm0.0198\)
& \(0.5641\pm0.0265\)
& \(+0.2725\) \\
Rastrigin
& \emph{BAxUS}
& \(0.0477\pm0.0217\)
& \(0.5443\pm0.0448\)
& \(+0.4967\) \\
Rastrigin
& \emph{GIT-BO}
& \(\mathbf{0.0082}\pm0.0022\)
& \(0.6812\pm0.0226\)
& \(+0.6731\) \\
Rastrigin
& \emph{BO-DSP}
& \(0.5665\pm0.0186\)
& \(\mathbf{0.4119}\pm0.0428\)
& \(-0.1546\) \\
\bottomrule
\end{tabular}
\caption{Normalized regret-AUC values corresponding to Main-paper Figure~3. Each condition entry is the mean \(\pm\) SEM over nine dimension--seed runs. \(\Delta\) is shifted-weighted minus standard and is computed from the unrounded condition means; lower is better. Bold marks the lowest mean within each function and condition.}
\label{tab:structural-bias-summary}
\end{table}

In the standard condition, \emph{BAxUS} has the lowest mean regret-AUC on Powell, while \emph{GIT-BO} has the lowest on Rastrigin. Under the shifted-weighted condition, mean regret-AUC increases for ALEBO, \emph{BAxUS}, and \emph{GIT-BO}, whereas \emph{BO-DSP} has \(\Delta<0\) and the lowest mean on both functions. These ranking reversals suggest that performance on these two standard benchmarks can partly reflect optimizer--benchmark alignment. Because the shifted-weighted construction jointly changes optimum location, repeated-coordinate structure, and dimension-wise sensitivity, this diagnostic measures robustness to the combined geometric perturbation rather than isolating the contribution of any single factor.

\FloatBarrier

\pdfdest name{appendix-s4-ss2} xyz
\pdfoutline goto name{appendix-s4-ss2} count -3 {Centroid Anchoring and GIT-BO-AR Repair Evidence}

\subsection{Centroid Anchoring and \emph{GIT-BO-AR} Repair Evidence}

\pdfdest name{appendix-s4-ss2-p1} xyz
\pdfoutline goto name{appendix-s4-ss2-p1} {Centroid-Anchoring Diagnostic Protocol}

\subsubsection{Centroid-Anchoring Diagnostic Protocol}

The centroid-anchoring diagnostic analyzes the complete 500-evaluation seed-0 \emph{GIT-BO} trajectories visualized in Main-paper Figure~2 for shifted-weighted Powell and Rastrigin at \(D=500\), using a 5,000-point acquisition candidate cloud. For each of these function--dimension tasks, the subspace rank, base sampling scale, and acquisition rule reported below are the \emph{GIT-BO} configuration selected by the common 20-trial meta-tuning procedure in Section~B.2, using 100-evaluation normalized regret-AUC as the selection criterion. For this two-task diagnostic comparison, the corresponding \emph{GIT-BO-AR} runs reuse the \emph{GIT-BO}-selected values for all shared hyperparameters rather than being independently retuned. This matching prevents the effect of the repair from being confounded with retuning of the original \emph{GIT-BO} search configuration. The subspace rank determines the number of gradient-informed search directions, the sampling scale controls the extent of candidate generation around the observed-input centroid, and the acquisition rule determines how a proposal is selected from the 5,000-point cloud. The resulting matched settings are:

\begin{center}
\small
\setlength{\tabcolsep}{3pt}
\begin{tabularx}{\linewidth}{@{}>{\raggedright\arraybackslash}X >{\raggedright\arraybackslash}X >{\raggedright\arraybackslash}X@{}}
\toprule
\textbf{Task} & \textbf{Subspace rank} & \textbf{Sampling scale and acquisition} \\
\midrule
Powell & 21 & 0.5616242231; SamplingUCB \\
Rastrigin & 18 & 0.4044105392; Quantile-UCB-0.995 \\
\bottomrule
\end{tabularx}
\end{center}

For each proposed point \(x^{(t)}\), the diagnostic records its mean coordinate magnitude,
\(
m_t=D^{-1}\sum_{j=1}^{D}|x_j^{(t)}|,
\)
where values near zero indicate that the evaluated proposals remain concentrated around the origin. Main-paper Figure~2 compares \(m_t\) with the corresponding levels under uniform sampling and at the shifted optimum and, for Powell, additionally shows the two-dimensional projection \((x_{46}^{(t)},x_{66}^{(t)})\) together with the shifted optimum. In both tasks, \(m_t\) remains near zero and well below the shifted-optimum reference. In the Powell run, 330 of the 500 coordinates have a 90th-percentile value of \(|x_j^{(t)}|\) below \(0.5\), and 498 of the 500 proposals satisfy both \(|x_{46}^{(t)}|<1\) and \(|x_{66}^{(t)}|<1\). These numerical checks show that the concentration is not confined to the two coordinates displayed in the figure.

\pdfdest name{appendix-s4-ss2-p2} xyz
\pdfoutline goto name{appendix-s4-ss2-p2} {GIT-BO-AR Taskwise Evidence}

\subsubsection{\emph{GIT-BO-AR} Taskwise Evidence}

\emph{GIT-BO-AR} augments \emph{GIT-BO}'s reference set, adapts sampling scales by reference type, and allocates part of the candidate budget to axis rescue. Across the 70 tasks, its mean normalized regret-AUC rank is 3.86 and it ranks in the top three on 28 tasks, compared with 4.36 and 18 tasks, respectively, for \emph{GIT-BO}. \tablename~\ref{tab:gitbo-ar-comparison} reports taskwise differences defined as the ten-seed mean regret-AUC of \emph{GIT-BO-AR} minus that of the comparator; negative values favor \emph{GIT-BO-AR}. Against \emph{GIT-BO}, the 44--0--26 win--tie--loss record and the negative mean and median differences indicate that the improvement is distributed across tasks rather than driven by a few large gains. Against \emph{BO-DSP}, however, \emph{GIT-BO-AR} records 11--0--59, with positive mean and median differences. Thus, the combined repair improves \emph{GIT-BO}'s taskwise optimization performance, consistent with the preceding centroid-anchoring diagnosis, but does not close the gap to the dimension-aware GP baseline.

\begin{table}[H]
\centering
\scriptsize
\setlength{\tabcolsep}{2.4pt}
\renewcommand{\arraystretch}{1.04}
\begin{tabular}{@{}lrrrr@{}}
\toprule
\textbf{Comparator} & \textbf{Tasks} & \textbf{W--T--L} & \textbf{Mean \(\Delta\)} & \textbf{Median \(\Delta\)} \\
\midrule
\emph{GIT-BO} & 70 & 44--0--26 & -0.0367 & -0.0307 \\
\emph{BO-DSP} & 70 & 11--0--59 & 0.1259 & 0.1133 \\
\bottomrule
\end{tabular}
\caption{Taskwise normalized regret-AUC differences for \emph{GIT-BO-AR}. Each \(\Delta\) is the ten-seed task mean for \emph{GIT-BO-AR} minus that of the comparator; negative values favor \emph{GIT-BO-AR}. W--T--L denotes wins, ties, and losses for \emph{GIT-BO-AR}.}\label{tab:gitbo-ar-comparison}
\end{table}

\pdfdest name{appendix-s4-ss2-p2-source-h1} xyz
\pdfoutline goto name{appendix-s4-ss2-p2-source-h1} {Selected-Configuration Summary}

\subsubsection{Selected-Configuration Summary}

For the 70-task formal evaluation, the task-specific \emph{GIT-BO-AR} configurations selected by the common meta-tuning procedure in Section~B.2 use Quantile-UCB-0.95 on 35 tasks, SamplingUCB on 17, Quantile-UCB-0.975 on 12, and Quantile-UCB-0.995 on six. Axis-rescue shares of 0, 0.05, and 0.10 are selected on 22, 34, and 14 tasks, respectively. Thus, meta-tuning activates axis rescue on 48 of the 70 tasks rather than selecting it universally.

The selected subspace rank ranges from 5 to 39, with median 14.0. The base sampling scale ranges from 0.0500 to 1.0000, with median 0.1557, and the axis-rescue scale factor ranges from 0.0512 to 0.2954, with median 0.1356.

\FloatBarrier

\pdfdest name{appendix-s4-ss3} xyz
\pdfoutline goto name{appendix-s4-ss3} {TIPBO Component Ablation}

\subsection{\emph{TIPBO} Component Ablation}

\emph{TIPBO}'s two TabPFN-derived signals are compared on five mechanism-oriented gain-case tasks: shifted-weighted Powell at \(D=100\), shifted-weighted Michalewicz at \(D=500\), CEC active-power loss at \(D=153\), CEC reactive-power loss at \(D=158\), and amlodipine MPO at \(D=128\). These tasks were selected because the formal comparison shows a clear \emph{TIPBO} gain over \emph{BO-DSP}. The subset provides an exploratory comparison on those gain-selected cases and is not an unbiased estimate over all 70 tasks.

\begin{center}
\small
\setlength{\tabcolsep}{3pt}
\begin{tabularx}{\linewidth}{@{}>{\raggedright\arraybackslash}X >{\raggedright\arraybackslash}X >{\raggedright\arraybackslash}X@{}}
\toprule
\textbf{Setting} & \textbf{TabPFN mean} & \textbf{TabPFN ARD prior} \\
\midrule
\emph{BO-DSP} (external reference) & off & off \\
mean-only & on & off (\(\gamma=0\)) \\
ARD-only & off (\(\beta=0\)) & on \\
\emph{TIPBO} & on & on \\
\bottomrule
\end{tabularx}
\end{center}

Only the mean-only and ARD-only settings are controlled component variants: they clone \emph{TIPBO}'s remaining configuration. \emph{BO-DSP} is an external reference with its own proposal pipeline, not a no-signal \emph{TIPBO} arm. Each setting uses five matched seeds and 500 charged evaluations on every task, and all four receive the same task--seed initial history. Regret-AUC uses the taskwise normalization bounds from the formal comparison.

\begin{figure}[H]
\centering
\includegraphics[width=\columnwidth]{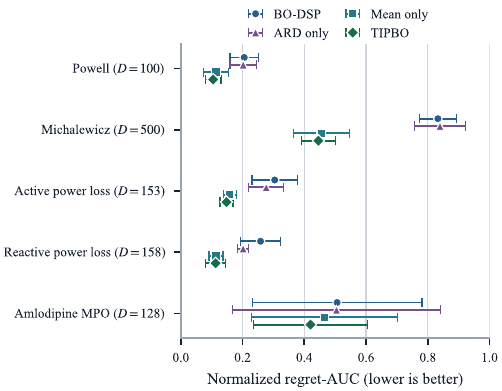}
\caption{Exploratory TIPBO component comparison on five tasks. Points are five-seed mean normalized regret-AUC and bars are pointwise 95\% Student-$t$ confidence intervals; lower is better.}
\label{fig:appendix-component-ablation}
\end{figure}

\figurename~\ref{fig:appendix-component-ablation} visualizes the five-seed comparison, and \tablename~\ref{tab:component-ablation-means} reports the exact arm--task regret-AUC means underlying Main-paper Figure 6. \emph{TIPBO} is best on all five selected tasks; mean-only is second on all five, while ARD-only improves over \emph{BO-DSP} on four. These selected-case comparisons do not identify a suite-wide causal share of improvement. Across these five tasks, the ratio of the average regret-AUC reductions from \emph{BO-DSP} is 91.4\% for mean-only relative to full \emph{TIPBO}. Adding the gradient signal lowers each task mean by 1.2--9.7\% relative to mean-only. The cross-seed standard deviation falls on three tasks and rises on two. Its unweighted mean across the five tasks falls by 22.7\%. The machine-readable run and setting--task files contain the 100 run records and 20 summaries, including the standard deviations used for the plotted two-sided 95\% Student-\(t\) intervals.

\begin{table}[H]
\centering
\scriptsize
\setlength{\tabcolsep}{2.2pt}
\begin{tabular}{@{}lrrrr@{}}
\toprule
\textbf{Task} & \textbf{BO-DSP} & \textbf{Mean} & \textbf{ARD} & \textbf{TIPBO} \\
\midrule
Powell, \(D=100\) & 0.2053 & 0.1140 & 0.2020 & 0.1049 \\
Michalewicz, \(D=500\) & 0.8329 & 0.4551 & 0.8396 & 0.4458 \\
Active-power loss, \(D=153\) & 0.3041 & 0.1585 & 0.2766 & 0.1480 \\
Reactive-power loss, \(D=158\) & 0.2583 & 0.1140 & 0.2020 & 0.1127 \\
Amlodipine MPO, \(D=128\) & 0.5061 & 0.4651 & 0.5043 & 0.4200 \\
\bottomrule
\end{tabular}
\caption{Five-seed mean normalized regret-AUC for the component arms.}
\label{tab:component-ablation-means}
\end{table}

\FloatBarrier

\pdfdest name{appendix-tipbo-selection-profiles} xyz
\pdfoutline goto name{appendix-tipbo-selection-profiles} count -3 {TIPBO Sensitivity Analysis}

\section{\emph{TIPBO} Sensitivity Analysis}
\label{sec:tipbo-selection-profiles}

The common meta-tuning procedure evaluates 20 trials for \emph{TIPBO} on each of the 70 tasks and retains the best-performing hyperparameter configuration observed for that task. The resulting 70 frozen configurations provide a taskwise record of the settings selected after meta-tuning. We use these configurations to examine how the selected prior-mean weight \(\beta\), robust-score clip \(z_{\mathrm{clip}}\), and elite fraction \(\rho_{\mathrm{elite}}\) vary across task groups, function families, and dimensions.

To examine the pulse period \(K\), we use the seed-0 trials from the additional five-schedule selection stage in Section~B.2. Section~E.3 reports the final distribution across the 70 tasks and compares the three unaudited schedules on their 100-evaluation tuning runs.

\pdfdest name{appendix-tipbo-selection-profiles-p1} xyz
\pdfoutline goto name{appendix-tipbo-selection-profiles-p1} {Selected Prior-Mean Strength}

\subsection{Selected Prior-Mean Strength}

The prior-mean weight \(\beta\in[0,1]\) scales the TabPFN predictive mean in the composite surrogate. To summarize the 70 task-specific values selected by meta-tuning, \tablename~\ref{tab:tipbo-beta-profile} partitions the interval into five descriptive bands. The selected values range from \(0.0080\) to \(1.0000\), with first quartile \(0.1000\), median \(0.3519\), and third quartile \(0.8528\).

\begin{table}[H]
\centering
\scriptsize
\setlength{\tabcolsep}{3.0pt}
\renewcommand{\arraystretch}{1.04}
\begin{tabular}{@{}lrrrr@{}}
\toprule
\(\boldsymbol{\beta}\) \textbf{ interval} & \textbf{Analytic} & \textbf{Real-world} & \textbf{All} & \textbf{Share} \\
\midrule
\([0,0.10]\) & 17 & 5 & 22 & 31.4\% \\
\((0.10,0.25]\) & 5 & 1 & 6 & 8.6\% \\
\((0.25,0.50]\) & 6 & 4 & 10 & 14.3\% \\
\((0.50,0.75]\) & 7 & 1 & 8 & 11.4\% \\
\((0.75,1.00]\) & 15 & 9 & 24 & 34.3\% \\
\bottomrule
\end{tabular}
\caption{Distribution of the task-specific prior-mean weights selected for the 70 frozen \emph{TIPBO} configurations. The intervals summarize the selected values and are not separately evaluated experimental settings.}
\label{tab:tipbo-beta-profile}
\end{table}

The two outer bands contain 46 of the 70 configurations (65.7\%): 22 use \(\beta\leq0.10\), whereas 24 use \(\beta>0.75\). This pattern appears in both task groups, covering 32 of the 50 analytic tasks and 14 of the 20 real-world tasks. Meta-tuning therefore selects both weak and strong TabPFN prior-mean contributions rather than concentrating the frozen configurations around one common intermediate value.

The selected strength also does not follow a monotone dimension schedule. Across the ten analytic functions, the mean selected \(\beta\) at \(D=100,200,300,400,\) and \(500\) is \(0.449\), \(0.524\), \(0.383\), \(0.416\), and \(0.430\), respectively. Function-level differences are more pronounced: the median selected values are \(0.791\), \(0.811\), and \(0.791\) for Griewank, Michalewicz, and Rastrigin, but \(0.100\) for Rosenbrock, Sphere, and Styblinski--Tang. In these descriptive summaries, the selected prior-mean strength therefore varies more across function families than across ambient dimensions.

\pdfdest name{appendix-tipbo-selection-profiles-p2} xyz
\pdfoutline goto name{appendix-tipbo-selection-profiles-p2} {Gradient-Contrast and Elite-Set Profiles}

\subsection{Gradient-Contrast and Elite-Set Profiles}

The robust-score clip \(z_{\mathrm{clip}}\) limits the standardized log-gradient scores before they are converted into ARD modulation. Larger values permit greater contrast between the resulting dimension-wise signals. The elite fraction \(\rho_{\mathrm{elite}}\) controls the number of the best observations used to construct the local components of the TabPFN probe cloud.

\begin{table}[H]
\centering
\scriptsize
\setlength{\tabcolsep}{3.0pt}
\renewcommand{\arraystretch}{1.04}
\begin{tabular}{@{}lcrrr@{}}
\toprule
\textbf{Parameter} & \textbf{Value} & \textbf{Analytic} & \textbf{Real-world} & \textbf{All} \\
\midrule
\(z_{\mathrm{clip}}\) & 1 & 5 & 4 & 9 \\
 & 2 & 8 & 5 & 13 \\
 & 3 & 25 & 6 & 31 \\
 & 4 & 12 & 5 & 17 \\
\midrule
\(\rho_{\mathrm{elite}}\) & \(\leq0.10\) & 36 & 15 & 51 \\
 & \(0.20\) & 7 & 1 & 8 \\
 & \(0.30\) & 7 & 4 & 11 \\
\bottomrule
\end{tabular}
\caption{Marginal frequencies of the selected gradient-contrast and elite-set settings in the 70 frozen \emph{TIPBO} configurations.}
\label{tab:tipbo-discrete-profile}
\end{table}

As shown in \tablename~\ref{tab:tipbo-discrete-profile}, a value \(z_{\mathrm{clip}}\in\{3,4\}\) is selected on 48 tasks (68.6\%), while the lower elite-fraction range is selected on 51 tasks (72.9\%). Thus, most frozen configurations retain a relatively broad range of standardized gradient scores while constructing the local probe components from a comparatively small elite set. This pattern appears in both the analytic and real-world task groups.

\pdfdest name{appendix-tipbo-selection-profiles-p3} xyz
\pdfoutline goto name{appendix-tipbo-selection-profiles-p3} {Pulse-Period Selection and Sensitivity}

\subsection{Pulse-Period Selection and Sensitivity}

Among the 70 frozen \emph{TIPBO} configurations, 16 select \(K=1\), 22 select \(K=5\), and 32 select \(K=10\). The corresponding counts are 11, 16, and 23 on the analytic tasks and 5, 6, and 9 on the real-world tasks. Of the 22 configurations with \(K=5\), nine enable the audit, as do 21 of the 32 with \(K=10\). Thus 54 tasks use a period longer than one. Section~A.1 describes how the decaying gradient prior can continue to influence the intervening full-dimensional GP proposals.

\tablename~\ref{tab:tipbo-pulse-period} compares the three unaudited schedules on their original seed-0 tuning runs (70 tasks per schedule, 100 evaluations per run). Each task uses common normalization bounds across the schedules. \(K=5\) has the lowest mean and median regret-AUC in this comparison.

\begin{table}[H]
\centering
\scriptsize
\setlength{\tabcolsep}{2.2pt}
\renewcommand{\arraystretch}{1.04}
\begin{tabular}{@{}lrrrr@{}}
\toprule
\(\boldsymbol{K}\) & \shortstack{\textbf{Evaluated}\\\textbf{tasks}} & \shortstack{\textbf{Mean}\\\textbf{regret-AUC}} & \shortstack{\textbf{Median}\\\textbf{regret-AUC}} & \textbf{W--T--L vs. \(K=1\)} \\
\midrule
1 & 70 & 0.4409 & 0.4246 & -- \\
5 & 70 & \textbf{0.3223} & \textbf{0.2716} & 44--0--26 \\
10 & 70 & 0.3369 & 0.3088 & 45--0--25 \\
\bottomrule
\end{tabular}
\caption{Comparison of the three unaudited schedules during schedule selection. Each entry is based on one seed-0, 100-iteration run per task. W--T--L is computed taskwise against \(K=1\), where a win denotes lower normalized regret-AUC.}
\label{tab:tipbo-pulse-period}
\end{table}

During schedule selection, both \(K=5\) and \(K=10\) obtain lower aggregate regret-AUC than \(K=1\). Relative to \(K=1\), they achieve lower regret-AUC on 44 and 45 tasks, respectively. The difference between \(K=5\) and \(K=10\) is much smaller: their direct taskwise record is 40--3--27, and the mean taskwise difference for \(K=5\) minus \(K=10\) is \(-0.0146\). Under this 100-iteration seed-0 protocol, the lower aggregate regret-AUC is therefore concentrated around \(K\in\{5,10\}\), without a large separation between the two periods.

\FloatBarrier

\pdfdest name{appendix-s5} xyz
\pdfoutline goto name{appendix-s5} count -3 {Reproducibility}

\section{Reproducibility}

\pdfdest name{appendix-s5-ss1} xyz
\pdfoutline goto name{appendix-s5-ss1} {Hardware and Software Environment}

\subsection{Hardware and Software Environment}

The protocol can run on a compatible Linux workstation, server, or cluster; parallelism changes completion time but not optimizer evaluations. Formal experiments were run on a large-scale Linux SLES15/aarch64 compute server. Each compute node contains four NVIDIA GH200 Grace Hopper Superchips. Each combines a 72-core Grace CPU with 120 GB CPU memory and an H100 Tensor Core GPU with 96 GB GPU memory (460 GB usable CPU memory and 384 GB GPU memory per node). A CUDA-capable GPU is strongly recommended for practical TabPFN V3 throughput.

The included formal environment lock records Python 3.10.19, CUDA Toolkit 12.6.3, CUDA Runtime 12.6.77, NumPy 1.26.4, pandas 2.3.3, SciPy 1.12.0, PyTorch 2.11.0+cu126, BoTorch 0.16.1, GPyTorch 1.14.3, scikit-learn 1.2.2, Optuna 4.6.0, Gymnasium 1.2.3, MuJoCo 3.6.0, and TabPFN 8.0.8. GP calculations use float64. The supplied environment-capture script records the host, GPU, CUDA, driver, and Slurm allocation details for a rerun. Wall-clock comparisons should be interpreted as specific to the reported platform; optimization-quality definitions are unaffected.

Runs may be distributed over any worker pool. Retries must preserve optimizer, task, dimension, seed, frozen configuration, and shared-history identity; partial or mixed-configuration plans must not enter aggregate results.

\FloatBarrier

\pdfdest name{appendix-s5-ss2} xyz
\pdfoutline goto name{appendix-s5-ss2} {Reproduction Sequence}

\subsection{Reproduction Sequence}

\begin{enumerate}
\item Install the environment and obtain every external asset from the source or release specified below.
\item Execute the common taskwise search and the additional \emph{TIPBO} schedule selection in Section~B.2, then freeze all configurations before formal evaluation.
\item Reuse the 700 saved task--seed histories from Section B.3, then expand the 487 available pairs over ten seeds and 500 charged evaluations.
\item Accept the result only after verifying 4,870 run identities, 500 charged observations per run, and 2,435,000 trajectory rows; recompute all formal-comparison bounds, metrics, ranks, intervals, and figures from this validated set.
\end{enumerate}

\FloatBarrier

\pdfdest name{appendix-s5-ss3} xyz
\pdfoutline goto name{appendix-s5-ss3} {External Assets and Integrity Checks}

\subsection{External Assets and Integrity Checks}

\begin{itemize}
\item \textbf{TabPFN V3.} Obtain gated access from Prior Labs (\url{https://huggingface.co/Prior-Labs/tabpfn_3}), accept the model license, and use TabPFN 8.0.8.
\item \textbf{LassoBench.} Use LassoBench (\url{https://github.com/ksehic/LassoBench}) together with libsvmdata 0.4.1 and the DNA and Leukemia datasets obtained through libsvmdata.
\item \textbf{Mazda.} Obtain the official JAXA Mazda benchmark (\url{https://ladse.eng.isas.jaxa.jp/benchmark/}). Use the official sample design and the executable appropriate to the host architecture.
\item \textbf{MOPTA08.} Obtain the official Edinburgh release (\url{https://datashare.ed.ac.uk/handle/10283/8960}) and compile the evaluator for the actual host architecture.
\item \textbf{MuJoCo policies.} Use the ARS policy repository (\url{https://github.com/modestyachts/ARS}) for the Ant, Humanoid, and Walker policy templates.
\item \textbf{PMO.} Obtain the molecular VAE and task assets from the HDBO benchmark repository (\url{https://github.com/MachineLearningLifeScience/hdbo_benchmark}).
\item \textbf{SVM CT-slice.} Obtain the UCI Relative Location of CT Slices (\url{https://archive.ics.uci.edu/dataset/206/relative+location+of+ct+slices+on+axial+axis}) dataset.
\end{itemize}

No separately licensed download is required for the shifted-weighted analytic, CEC2020, Ehrlich, or Rover families; their public definitions and implementations are linked in Section B.1.

\FloatBarrier

\columnbreak

\section*{Disclosure of AI Assistance}

Generative AI tools were used to assist with language editing,
structural organization, consistency checking, and the interpretation
and presentation of author-generated experimental results during the
preparation of the manuscript and supplementary material. All AI-assisted suggestions
and revisions were critically reviewed and verified by the authors,
who take full responsibility for the content of the submission.

\end{multicols*}
\clearpage

\pdfdest name{appendix-s6} xyz
\pdfoutline goto name{appendix-s6} {Formal Trajectory Atlas}

\section{Formal Trajectory Atlas}

\figurename~\ref{fig:appendix-trajectories-01-35} and \figurename~\ref{fig:appendix-trajectories-36-70} show evaluation-index trajectories for tasks 1--35 and 36--70, respectively; their captions define the common ten-seed summary and uncertainty band.

\begin{figure*}[p]
\centering
\includegraphics[width=\textwidth,height=.90\textheight,keepaspectratio]{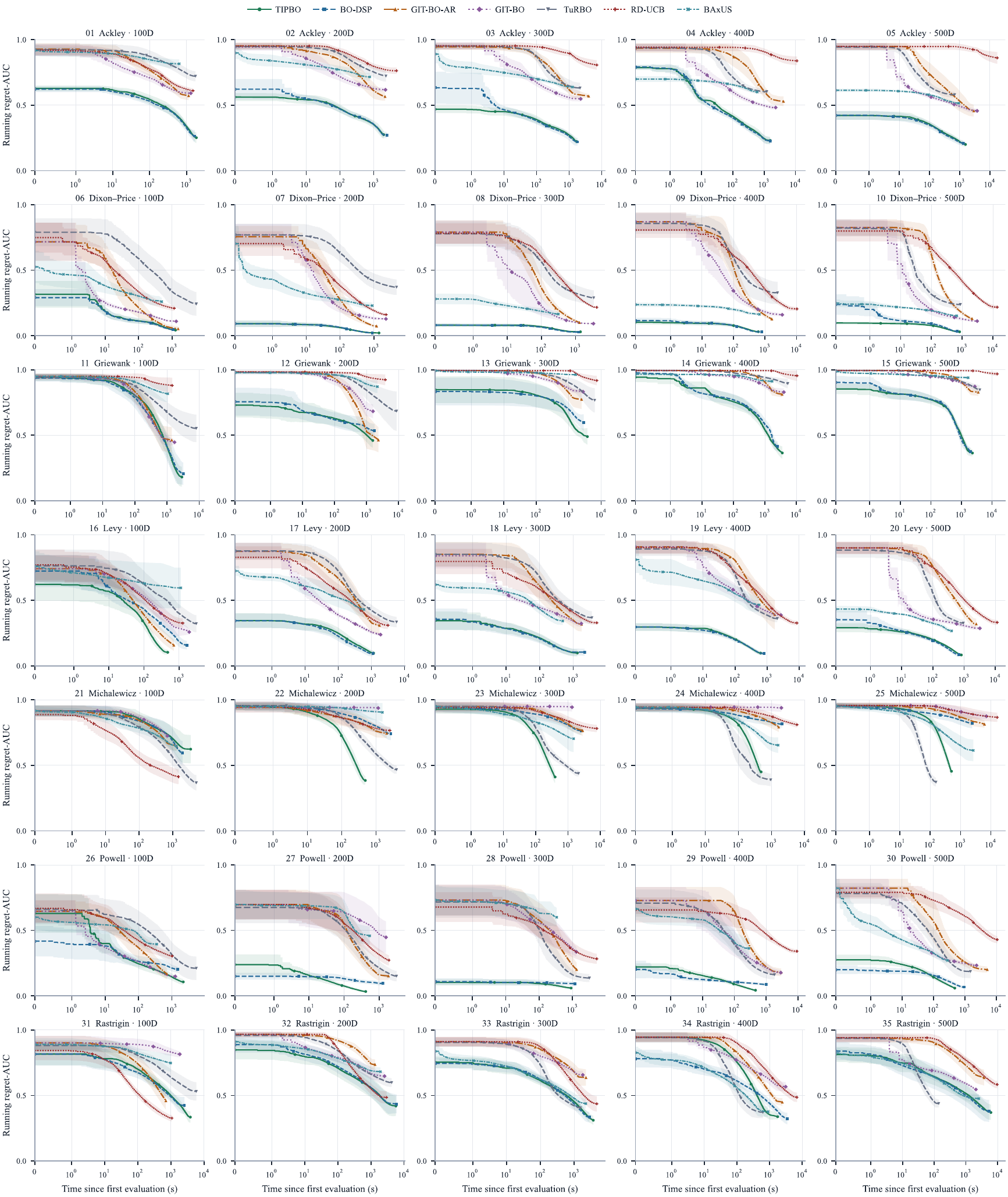}
\caption{Running regret-AUC over wall-clock time, tasks 1--35. Lines are ten-seed means; shading gives pointwise 95\% Student-$t$ confidence intervals. Time is rebased to the first formal record; curves update when evaluations finish and retain the terminal AUC after 500 evaluations. The axis is linear from 0 to 1 second and logarithmic thereafter. Lower and further left are better.}
\label{fig:appendix-wallclock-regret-auc-01-35}
\end{figure*}

\begin{figure*}[p]
\centering
\includegraphics[width=\textwidth,height=.92\textheight,keepaspectratio]{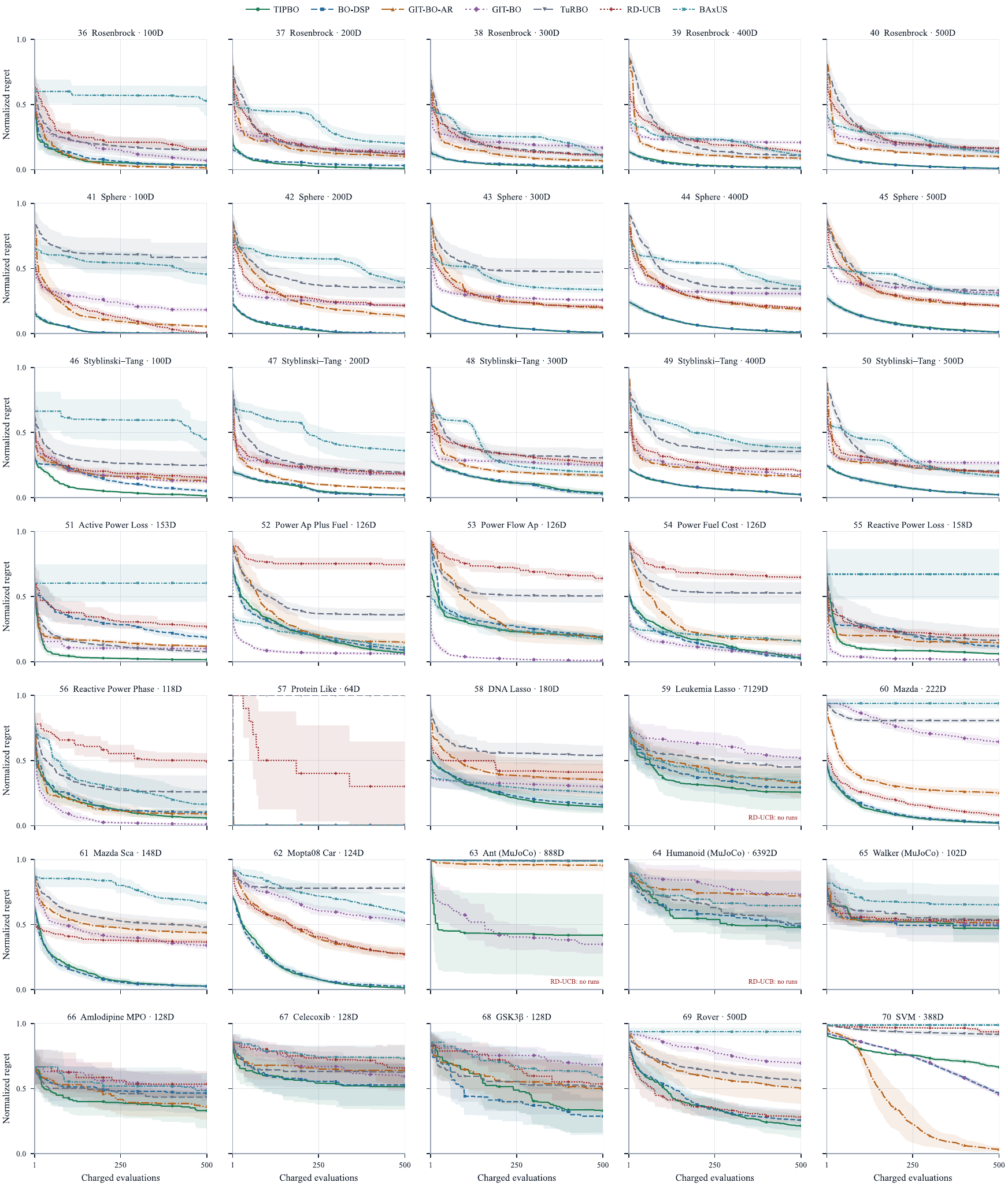}
\caption{Normalized regret over charged evaluations, tasks 36--70. Lines are ten-seed means; shading gives pointwise 95\% Student-$t$ confidence intervals. Lower is better.}
\label{fig:appendix-trajectories-36-70}
\end{figure*}

\begin{figure*}[p]
\centering
\includegraphics[width=\textwidth,height=.92\textheight,keepaspectratio]{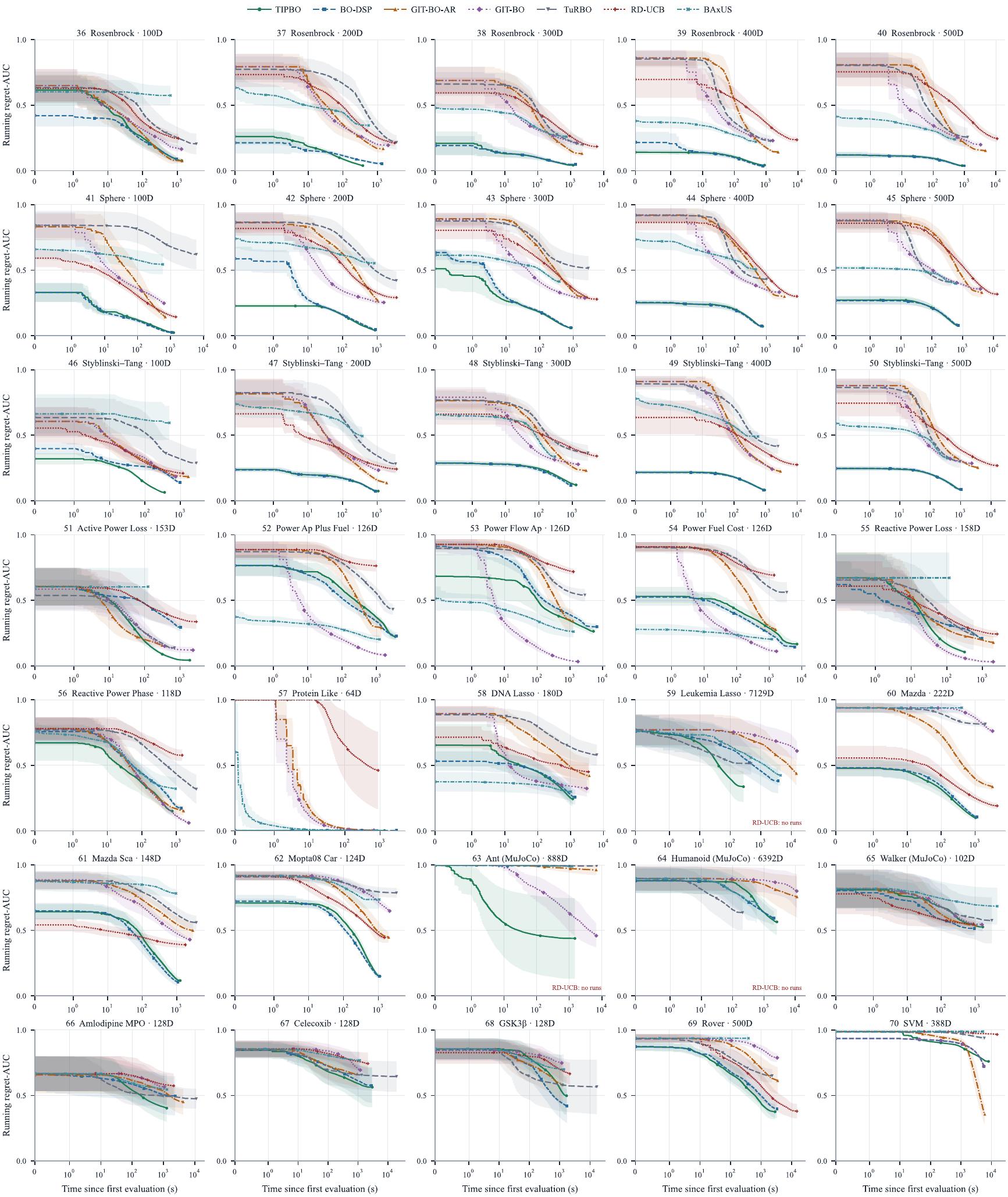}
\caption{Running regret-AUC over wall-clock time, tasks 36--70. Lines are ten-seed means; shading gives pointwise 95\% Student-$t$ confidence intervals. Lower and further left are better.}
\label{fig:appendix-wallclock-regret-auc-36-70}
\end{figure*}

\figurename~\ref{fig:appendix-wallclock-regret-auc-01-35} and \figurename~\ref{fig:appendix-wallclock-regret-auc-36-70} provide the corresponding wall-clock views. Relative time compares trajectory evolution after optimization begins, whereas \tablename~\ref{tab:wallclock-summary} retains complete 500-evaluation runtime. Lower and further left are better; \emph{RD-UCB} is absent from Leukemia, Ant, and Humanoid without imputation.

\begin{center}
\includegraphics[width=\textwidth,height=.78\textheight,keepaspectratio]{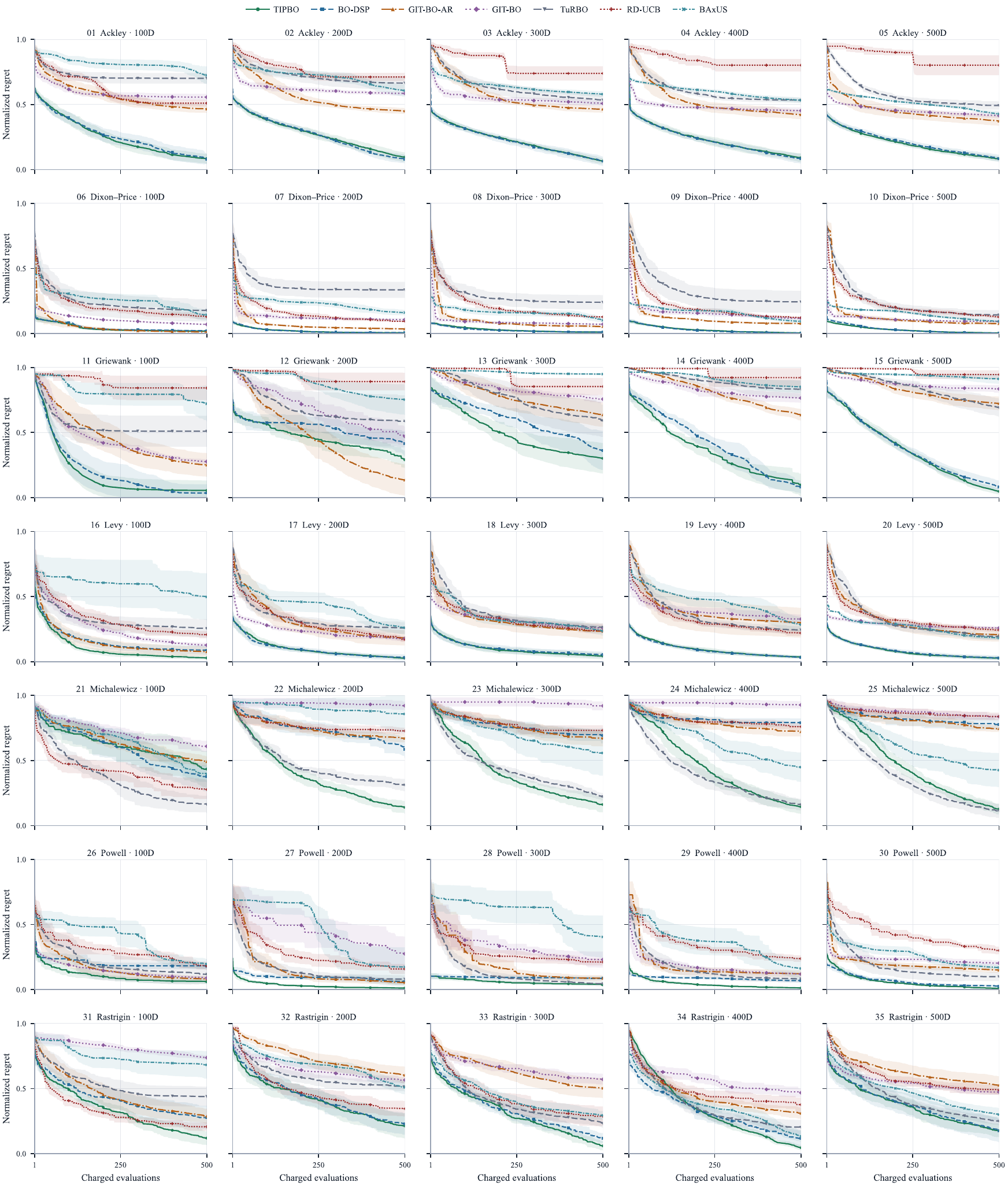}
\captionof{figure}{Normalized regret over charged evaluations, tasks 1--35. Lines are ten-seed means over 500 evaluations; shading gives clipped pointwise 95\% Student-$t$ confidence intervals $\bar r_t\!\pm\!t_{0.975,9}s_t/\sqrt{10}$. The intervals are not simultaneous and overlap is not a significance test. Lower is better.}
\label{fig:appendix-trajectories-01-35}
\end{center}

\FloatBarrier

\twocolumn
\pdfdest name{appendix-controls} xyz
\pdfoutline goto name{appendix-controls} count -6 {Additional Controlled Experiments}

\section{Additional Controlled Experiments}
\label{sec:add-controls}

The following experiments vary one feature of the benchmark, the initial design, or the optimizer on selected tasks. Each subsection specifies its comparison set and metric.

\pdfdest name{ctrl-supp-geometry-controls} xyz
\pdfoutline goto name{ctrl-supp-geometry-controls} {Separating Optimum Location, Weighting, and Rotation}
\subsection{Separating Optimum Location, Weighting, and Rotation}
\label{sec:supp-geometry-controls}

Powell and Rastrigin both attain their minimum at the origin. For either function \(f\), the shift-only task \(f(x-a)\) moves its optimum to \(a\) while preserving the coordinate scales. The weight-only task \(f(w\odot x)\) changes those scales while preserving the optimum. We used the shifts and weights from Section~B.1. In a second comparison, we rotated each unweighted function and then applied the same rotation with an off-origin optimum. This compares two tasks with the same orientation and different optimum locations.

For the shift and weight controls, we measure raw regret relative to the known minimum of zero. Within each task and condition, we average each method's raw regret-AUC over three seeds and divide by the corresponding mean for \emph{BO-DSP}. The first four rows of \tablename~\ref{tab:supp-geometry-ratios} average these ratios with equal weight across matched tasks. The final two rows give the six-task mean regret-AUC ratios from the separate rotation comparison. A value greater than one favors \emph{BO-DSP}. Computing the ratio within a task and condition avoids pooling raw regret values across objective scales. Each run used 100 initial points and a further 500 adaptive evaluations.

\begin{table}[htbp]
\centering
\small
\setlength{\tabcolsep}{4pt}
\begin{tabular}{@{}lrrr@{}}
\toprule
Condition & \emph{GIT-BO} & \emph{BAxUS} & \emph{TIPBO} \\
\midrule
Standard             & 0.278 & 0.427 & -- \\
Weight only          & 0.176 & 0.132 & -- \\
Shift only           & 2.722 & 2.970 & -- \\
Shift and weight     & 1.591 & 2.290 & -- \\
\midrule
Rotation only        & 0.462 & 0.738 & 0.893 \\
Rotation and shift   & 1.972 & 3.001 & 0.829 \\
\bottomrule
\end{tabular}
\caption{Mean regret-AUC ratios relative to \emph{BO-DSP}. The first four rows cover the five matched tasks with complete three-seed comparisons across all four conditions (Powell at 100, 300, and 500 dimensions and Rastrigin at 100 and 300). The unweighted rotation comparison includes Rastrigin at 500 dimensions as a sixth task. Dashes denote methods outside the corresponding experiment.}
\label{tab:supp-geometry-ratios}
\end{table}

Both subspace methods had mean ratios below one when weighting alone preserved the origin optimum (\tablename~\ref{tab:supp-geometry-ratios}). Shifting alone reversed their relative standing. On the three-task subset first completed across both single-factor controls (Powell at \(D=100,500\) and Rastrigin at \(D=100\)), the shift-only ratios for \emph{GIT-BO} and \emph{BAxUS} were 3.009 and 3.478, and the weight-only ratios were 0.089 and 0.170; expanding to the five-task set in \tablename~\ref{tab:supp-geometry-ratios} gives the same reversal. Moving the optimum under a fixed, unweighted rotation likewise reversed the mean ordering of the two subspace methods relative to \emph{BO-DSP}, whereas \emph{TIPBO}'s mean ratio remained below one in both rotated conditions. These comparisons show that off-origin optimum placement suffices to reverse the subspace methods' advantage on the tested functions, even though axis-aligned weighting can separately interact with coordinate-specific lengthscales (used by \emph{BO-DSP}, \emph{TIPBO}, \emph{TuRBO}, \emph{RD-UCB}, and \emph{BAxUS}).

\pdfdest name{ctrl-supp-init-controls} xyz
\pdfoutline goto name{ctrl-supp-init-controls} {Initialization Size and Sampling Space}
\subsection{Initialization Size and Sampling Space}
\label{sec:supp-init-controls}

\paragraph{Number of initial observations.}
We repeated the comparison of all seven methods with 20 and 50 shared ambient-space initial observations. The five tasks were shifted-weighted Ackley, Rosenbrock, and Levy at \(D=500\), Reactive Power Phase at \(D=118\), and Mazda SCA at \(D=148\). Each method received 500 subsequent adaptive evaluations per seed, with three seeds per task. Thus the two experiments used 520 and 550 objective evaluations per run. As in the main comparison, the incumbent includes the best initial observation, and regret-AUC covers the adaptive phase. With 20 initial observations, \emph{TIPBO} had the best mean rank (1.6) and ranked in the top two on all five tasks. With 50, it again had the best mean rank (1.8) and ranked in the top two on four tasks.

\paragraph{Sampling space for \emph{BAxUS}.}
The original \emph{BAxUS} protocol initializes with ten points drawn in its embedding. For the deterministic tasks considered here, the shared initialization supplies 100 evaluated points in ambient space. For a matrix \(X\) of ambient inputs rescaled to \([-1,1]^D\) (one evaluation per row) and the embedding \(S\in\mathbb{R}^{d\times D}\), our adapter forms latent GP inputs using the pseudoinverse, \(Z=XS^{+}\), and associates them with the observed objective values. An off-subspace input can lose information in this projection. At an expansion, the adapter maps the represented locations \(ZS\) into the new embedding and retains the objective values. Native-subspace initialization draws latent points first and evaluates their ambient images. We compared these two sampling schemes using the same \emph{BAxUS} adapter, 100 initial points, and 500 adaptive evaluations.

\begin{table}[htbp]
\centering
\small
\setlength{\tabcolsep}{4pt}
\begin{tabular}{@{}lrrrr@{}}
\toprule
 & & \multicolumn{2}{c}{Mean raw regret-AUC} & \\
\cmidrule(lr){3-4}
Function & \(D\) & Ambient & Native & Change \\
\midrule
Powell    & 100 &  1501.14 &  1594.10 & \(+6.19\%\) \\
          & 300 & 16167.64 & 15624.70 & \(-3.36\%\) \\
          & 500 & 14650.92 & 13556.85 & \(-7.47\%\) \\
Rastrigin & 100 &   356.36 &   332.53 & \(-6.69\%\) \\
          & 300 &  1044.49 &   986.35 & \(-5.57\%\) \\
          & 500 &  1851.77 &  1771.47 & \(-4.34\%\) \\
\bottomrule
\end{tabular}
\caption{\emph{BAxUS} initialization on shifted-weighted tasks. Each AUC averages three seeds. Change is the percentage change from ambient to native initialization. Negative values favor native initialization.}
\label{tab:supp-baxus-initialization}
\end{table}

Native initialization lowered mean raw regret-AUC on five of six shifted-weighted tasks (\tablename~\ref{tab:supp-baxus-initialization}). The effect on final regret could be larger than the effect on AUC. On shifted-weighted Powell at \(D=300\), the ambient arm retained its initial mean best loss of 16,167.64 throughout the run. The native arm improved from a mean initial best loss of 26,565.00 to 9,836.99 after the adaptive phase. On standard Powell at the same dimension, the origin belongs to the initial subspace and the mean incumbent regret with native initialization stayed at 4.19 over the 500 adaptive evaluations. Across the six shifted-weighted tasks, the ambient arm improved on its initial best in 14 of 18 runs.

\pdfoutline goto name{ctrl-prequery-coverage} {Pre-query Predictive Coverage}
\subsection[Pre-query Predictive Coverage]{\raisebox{.8\baselineskip}[0pt][0pt]{\pdfdest name{ctrl-prequery-coverage} xyz}Pre-query Predictive Coverage}
\label{sec:prequery-coverage}

On a round where \emph{TIPBO} uses the TabPFN mean, its predictive variance is conditional on the fitted mean signal and GP hyperparameters. To assess the resulting intervals at the points \emph{TIPBO} actually queries, we ran three seeds each on shifted-weighted Powell ($D=300$) and Rover ($D=500$), with 100 initial observations and 500 adaptive evaluations. At each selected point, we also fitted a reference GP with the \emph{BO-DSP} kernel and prior to the same observation history. Both models predicted the latent objective before the objective value was revealed.

For each seed, we computed the fraction of mean-pulse outcomes within $\mu_t(x)\pm 1.96\sigma_t(x)$ and then averaged the three fractions. On Powell, the nominal 95\% intervals covered 98.3\% of outcomes for \emph{TIPBO} and 97.6\% for the reference GP. On Rover, coverage fell to 82.1\% and 75.9\%, respectively. Both models therefore undercovered on Rover at these adaptively selected points. The comparison measures coverage along \emph{TIPBO}'s search trajectory.

\pdfdest name{ctrl-variance-augmentation} xyz
\pdfoutline goto name{ctrl-variance-augmentation} {Adding TabPFN Variance to the Acquisition}
\subsection{Adding TabPFN Variance to the Acquisition}
\label{sec:variance-augmentation}

To test whether uncertainty from TabPFN changes search performance, we varied the variance used by LogEI on mean-pulse rounds. Write $v_0(x)=\sigma_{r,t}^2(x)$ for the residual-GP variance and $v_{\mathrm{TF}}(x)$ for the TabPFN predictive variance on the original objective scale. We compared \emph{TIPBO}'s $v_0$ with two alternatives,
\[
\begin{aligned}
v_1(x) &= v_0(x)+\beta^2 v_{\mathrm{TF}}(x), \\
v_2(x) &= c_t v_0(x), \qquad
c_t = \overline{v_1}/\overline{v_0},
\end{aligned}
\]
where each bar denotes an average over the current probe cloud. The scaled-GP rule gives the same mean candidate variance as the additive rule while preserving the relative GP variances across candidates. Each rule uses the same composite-mean formula. We use the formal study's frozen taskwise bounds for normalized regret-AUC.

We used three matched seeds on shifted-weighted Powell and Rastrigin (both $D=300$), Rover ($D=500$), reactive power phase ($D=118$), and Mazda SCA ($D=148$). We held the task configurations fixed. When the alternatives scored the same candidates on the original \emph{TIPBO} histories, $v_1$ changed 28\% of pulse selections and $v_2$ changed 31\%. For the optimization comparison, each rule followed its own trajectory after the shared initialization. Averaged across tasks, the relative changes in normalized regret-AUC against $v_0$ were $+0.8\%$ for $v_1$ and $+1.1\%$ for $v_2$ (lower is better). Both modifications affected which points were queried, with mixed effects on optimization performance across the five tasks.

\pdfdest name{ctrl-tabicl-replacement} xyz
\pdfoutline goto name{ctrl-tabicl-replacement} {Replacing the Tabular Predictor}
\subsection{Replacing the Tabular Predictor}
\label{sec:tabicl-replacement}

We replaced TabPFN V3 with TabICLv2 (Qu et al., 2026, \url{https://arxiv.org/abs/2602.11139}) as the source of both the prior mean and the gradients used for the ARD prior. Each backend used the task configuration selected for \emph{TIPBO}, the same residual-GP acquisition rule, and the same initial observations within a seed. On Leukemia ($D=7{,}129$), both predictors used the same 15 feature groups and averaged the group predictions.

Over three seeds per task, the relative change in mean normalized regret-AUC from replacing TabPFN was $-6.2\%$ on reactive power phase ($D=118$), $+4.9\%$ on Rover ($D=500$), and $-4.4\%$ on Leukemia. The direction of the change depends on the task under these fixed configurations.

\pdfdest name{ctrl-stage-profile} xyz
\pdfoutline goto name{ctrl-stage-profile} {Where the Optimizers Spend Time}
\subsection{Where the Optimizers Spend Time}
\label{sec:stage-profile}

We profiled \emph{TIPBO}, \emph{BO-DSP}, and \emph{GIT-BO} on shifted-weighted Powell (300D) and Rover (500D). For each task and each of three seeds, the methods received the same 100 initial observations and made 500 further evaluations with their frozen task-specific settings. Timing began at entry to the optimization loop and ended with the last objective evaluation. The selected \emph{TIPBO} schedules were \(K=5\) on Powell and \(K=10\) with the refresh audit on Rover.

Both \emph{BO-DSP} and \emph{TIPBO} fit full-dimensional GPs. On a pulse, \emph{TIPBO} scores LogEI on the 5,000 probes already used for the TabPFN signals. Between pulses it resumes continuous acquisition optimization. Averaged over the three seeds, \emph{BO-DSP} spent 142.9~s more than \emph{TIPBO} on acquisition search on Powell and 139.02~s more on Rover. \emph{GIT-BO} computes TabPFN predictions and input gradients at every iteration to update its search subspace. Across TabPFN, input-gradient, and subspace computations, \emph{GIT-BO} spent 675.14~s more than \emph{TIPBO} on Powell and 480.5~s more on Rover.

These are three-seed mean differences in cumulative stage times over 500 queries. Each stage accounts for only part of the total runtime. The 70-task comparison in \tablename~\ref{tab:wallclock-summary} uses end-to-end timings on the GH200 platform. \emph{TIPBO} had a lower ten-seed mean runtime than \emph{BO-DSP} on 28 of 70 tasks and than \emph{GIT-BO} on 46 of 70. The size and direction of a taskwise runtime difference therefore depend on the task even when the geometric mean favors \emph{TIPBO}.

\FloatBarrier

\end{document}

%% file: appendix_tables/table_complete_taskwise_results.tex


\begingroup
\footnotesize
\setlength{\tabcolsep}{1.5pt}
\setlength{\LTcapwidth}{\linewidth}
\renewcommand{\arraystretch}{0.92}
\setlength{\arrayrulewidth}{0.15pt}
\begin{longtable}{@{}M{3.85cm}*{7}{N{1.72cm}}@{}}
\caption{Complete taskwise results on all 70 benchmark tasks.}\label{tab:taskwise-all-results}\\
\toprule
\textbf{Task (D)} & \shortstack{\textbf{TIPBO}\\\textit{AUC}\\\textit{FNR}\\\textit{Time (s)}} & \shortstack{\textbf{BO-DSP}\\\textit{AUC}\\\textit{FNR}\\\textit{Time (s)}} & \shortstack{\textbf{GIT-BO-AR}\\\textit{AUC}\\\textit{FNR}\\\textit{Time (s)}} & \shortstack{\textbf{GIT-BO}\\\textit{AUC}\\\textit{FNR}\\\textit{Time (s)}} & \shortstack{\textbf{TuRBO}\\\textit{AUC}\\\textit{FNR}\\\textit{Time (s)}} & \shortstack{\textbf{RD-UCB}\\\textit{AUC}\\\textit{FNR}\\\textit{Time (s)}} & \shortstack{\textbf{BAxUS}\\\textit{AUC}\\\textit{FNR}\\\textit{Time (s)}} \\
\midrule
\endfirsthead
\caption[]{Complete taskwise results on all 70 benchmark tasks. (continued)}\\
\toprule
\textbf{Task (D)} & \shortstack{\textbf{TIPBO}\\\textit{AUC}\\\textit{FNR}\\\textit{Time (s)}} & \shortstack{\textbf{BO-DSP}\\\textit{AUC}\\\textit{FNR}\\\textit{Time (s)}} & \shortstack{\textbf{GIT-BO-AR}\\\textit{AUC}\\\textit{FNR}\\\textit{Time (s)}} & \shortstack{\textbf{GIT-BO}\\\textit{AUC}\\\textit{FNR}\\\textit{Time (s)}} & \shortstack{\textbf{TuRBO}\\\textit{AUC}\\\textit{FNR}\\\textit{Time (s)}} & \shortstack{\textbf{RD-UCB}\\\textit{AUC}\\\textit{FNR}\\\textit{Time (s)}} & \shortstack{\textbf{BAxUS}\\\textit{AUC}\\\textit{FNR}\\\textit{Time (s)}} \\
\midrule
\endhead
\midrule
\multicolumn{8}{r}{\footnotesize Continued on next page} \\
\endfoot
\bottomrule
\endlastfoot
1 Ackley (100) & \raisebox{-0.8pt}[\height][\depth]{\shortstack{\textbf{0.252}\\[1.2pt]0.0845\\[1.2pt]1,527}} & \raisebox{-0.8pt}[\height][\depth]{\shortstack{0.264\\[1.2pt]\textbf{0.0814}\\[1.2pt]1,333}} & \raisebox{-0.8pt}[\height][\depth]{\shortstack{0.572\\[1.2pt]0.466\\[1.2pt]799}} & \raisebox{-0.8pt}[\height][\depth]{\shortstack{0.591\\[1.2pt]0.557\\[1.2pt]872}} & \raisebox{-0.8pt}[\height][\depth]{\shortstack{0.721\\[1.2pt]0.701\\[1.2pt]1,513}} & \raisebox{-0.8pt}[\height][\depth]{\shortstack{0.610\\[1.2pt]0.510\\[1.2pt]1,417}} & \raisebox{-0.8pt}[\height][\depth]{\shortstack{0.816\\[1.2pt]0.724\\[1.2pt]363}} \\
\hline
2 Ackley (200) & \raisebox{-0.8pt}[\height][\depth]{\shortstack{0.275\\[1.2pt]0.0958\\[1.2pt]1,771}} & \raisebox{-0.8pt}[\height][\depth]{\shortstack{\textbf{0.269}\\[1.2pt]\textbf{0.0813}\\[1.2pt]1,827}} & \raisebox{-0.8pt}[\height][\depth]{\shortstack{0.566\\[1.2pt]0.450\\[1.2pt]1,532}} & \raisebox{-0.8pt}[\height][\depth]{\shortstack{0.617\\[1.2pt]0.585\\[1.2pt]1,356}} & \raisebox{-0.8pt}[\height][\depth]{\shortstack{0.722\\[1.2pt]0.665\\[1.2pt]1,568}} & \raisebox{-0.8pt}[\height][\depth]{\shortstack{0.763\\[1.2pt]0.711\\[1.2pt]3,405}} & \raisebox{-0.8pt}[\height][\depth]{\shortstack{0.715\\[1.2pt]0.607\\[1.2pt]466}} \\
\hline
3 Ackley (300) & \raisebox{-0.8pt}[\height][\depth]{\shortstack{0.222\\[1.2pt]0.0655\\[1.2pt]1,544}} & \raisebox{-0.8pt}[\height][\depth]{\shortstack{\textbf{0.219}\\[1.2pt]\textbf{0.0638}\\[1.2pt]1,465}} & \raisebox{-0.8pt}[\height][\depth]{\shortstack{0.569\\[1.2pt]0.464\\[1.2pt]1,659}} & \raisebox{-0.8pt}[\height][\depth]{\shortstack{0.548\\[1.2pt]0.508\\[1.2pt]1,357}} & \raisebox{-0.8pt}[\height][\depth]{\shortstack{0.631\\[1.2pt]0.534\\[1.2pt]1,315}} & \raisebox{-0.8pt}[\height][\depth]{\shortstack{0.807\\[1.2pt]0.739\\[1.2pt]6,602}} & \raisebox{-0.8pt}[\height][\depth]{\shortstack{0.638\\[1.2pt]0.580\\[1.2pt]887}} \\
\hline
4 Ackley (400) & \raisebox{-0.8pt}[\height][\depth]{\shortstack{0.231\\[1.2pt]0.0916\\[1.2pt]1,180}} & \raisebox{-0.8pt}[\height][\depth]{\shortstack{\textbf{0.227}\\[1.2pt]\textbf{0.0841}\\[1.2pt]1,116}} & \raisebox{-0.8pt}[\height][\depth]{\shortstack{0.529\\[1.2pt]0.422\\[1.2pt]2,068}} & \raisebox{-0.8pt}[\height][\depth]{\shortstack{0.482\\[1.2pt]0.453\\[1.2pt]1,754}} & \raisebox{-0.8pt}[\height][\depth]{\shortstack{0.603\\[1.2pt]0.533\\[1.2pt]841}} & \raisebox{-0.8pt}[\height][\depth]{\shortstack{0.838\\[1.2pt]0.802\\[1.2pt]9,017}} & \raisebox{-0.8pt}[\height][\depth]{\shortstack{0.600\\[1.2pt]0.533\\[1.2pt]449}} \\
\hline
5 Ackley (500) & \raisebox{-0.8pt}[\height][\depth]{\shortstack{\textbf{0.200}\\[1.2pt]\textbf{0.0832}\\[1.2pt]1,343}} & \raisebox{-0.8pt}[\height][\depth]{\shortstack{0.210\\[1.2pt]0.0849\\[1.2pt]1,035}} & \raisebox{-0.8pt}[\height][\depth]{\shortstack{0.457\\[1.2pt]0.373\\[1.2pt]2,276}} & \raisebox{-0.8pt}[\height][\depth]{\shortstack{0.457\\[1.2pt]0.414\\[1.2pt]2,767}} & \raisebox{-0.8pt}[\height][\depth]{\shortstack{0.580\\[1.2pt]0.492\\[1.2pt]502}} & \raisebox{-0.8pt}[\height][\depth]{\shortstack{0.861\\[1.2pt]0.802\\[1.2pt]16,515}} & \raisebox{-0.8pt}[\height][\depth]{\shortstack{0.515\\[1.2pt]0.428\\[1.2pt]570}} \\
\hline
6 Dixon-Price (100) & \raisebox{-0.8pt}[\height][\depth]{\shortstack{\textbf{0.0425}\\[1.2pt]0.0186\\[1.2pt]1,175}} & \raisebox{-0.8pt}[\height][\depth]{\shortstack{0.0464\\[1.2pt]0.0216\\[1.2pt]960}} & \raisebox{-0.8pt}[\height][\depth]{\shortstack{0.0527\\[1.2pt]\textbf{0.0123}\\[1.2pt]1,062}} & \raisebox{-0.8pt}[\height][\depth]{\shortstack{0.110\\[1.2pt]0.0704\\[1.2pt]829}} & \raisebox{-0.8pt}[\height][\depth]{\shortstack{0.242\\[1.2pt]0.178\\[1.2pt]4,314}} & \raisebox{-0.8pt}[\height][\depth]{\shortstack{0.210\\[1.2pt]0.130\\[1.2pt]1,077}} & \raisebox{-0.8pt}[\height][\depth]{\shortstack{0.260\\[1.2pt]0.144\\[1.2pt]265}} \\
\hline
7 Dixon-Price (200) & \raisebox{-0.8pt}[\height][\depth]{\shortstack{\textbf{0.02090}\\[1.2pt]\textbf{0.00567}\\[1.2pt]903}} & \raisebox{-0.8pt}[\height][\depth]{\shortstack{0.02092\\[1.2pt]0.00676\\[1.2pt]761}} & \raisebox{-0.8pt}[\height][\depth]{\shortstack{0.07372\\[1.2pt]0.0359\\[1.2pt]1,023}} & \raisebox{-0.8pt}[\height][\depth]{\shortstack{0.1280\\[1.2pt]0.107\\[1.2pt]1,288}} & \raisebox{-0.8pt}[\height][\depth]{\shortstack{0.3703\\[1.2pt]0.336\\[1.2pt]3,933}} & \raisebox{-0.8pt}[\height][\depth]{\shortstack{0.1606\\[1.2pt]0.0941\\[1.2pt]1,964}} & \raisebox{-0.8pt}[\height][\depth]{\shortstack{0.2298\\[1.2pt]0.161\\[1.2pt]508}} \\
\hline
8 Dixon-Price (300) & \raisebox{-0.8pt}[\height][\depth]{\shortstack{0.0297\\[1.2pt]\textbf{0.0112}\\[1.2pt]895}} & \raisebox{-0.8pt}[\height][\depth]{\shortstack{\textbf{0.0273}\\[1.2pt]0.0118\\[1.2pt]883}} & \raisebox{-0.8pt}[\height][\depth]{\shortstack{0.101\\[1.2pt]0.0546\\[1.2pt]1,274}} & \raisebox{-0.8pt}[\height][\depth]{\shortstack{0.0919\\[1.2pt]0.0718\\[1.2pt]1,917}} & \raisebox{-0.8pt}[\height][\depth]{\shortstack{0.289\\[1.2pt]0.240\\[1.2pt]3,025}} & \raisebox{-0.8pt}[\height][\depth]{\shortstack{0.217\\[1.2pt]0.128\\[1.2pt]3,543}} & \raisebox{-0.8pt}[\height][\depth]{\shortstack{0.165\\[1.2pt]0.102\\[1.2pt]263}} \\
\hline
9 Dixon-Price (400) & \raisebox{-0.8pt}[\height][\depth]{\shortstack{0.0304\\[1.2pt]0.00542\\[1.2pt]559}} & \raisebox{-0.8pt}[\height][\depth]{\shortstack{\textbf{0.0284}\\[1.2pt]\textbf{0.00486}\\[1.2pt]565}} & \raisebox{-0.8pt}[\height][\depth]{\shortstack{0.128\\[1.2pt]0.0776\\[1.2pt]1,621}} & \raisebox{-0.8pt}[\height][\depth]{\shortstack{0.160\\[1.2pt]0.117\\[1.2pt]2,008}} & \raisebox{-0.8pt}[\height][\depth]{\shortstack{0.327\\[1.2pt]0.244\\[1.2pt]1,626}} & \raisebox{-0.8pt}[\height][\depth]{\shortstack{0.205\\[1.2pt]0.123\\[1.2pt]7,032}} & \raisebox{-0.8pt}[\height][\depth]{\shortstack{0.163\\[1.2pt]0.0939\\[1.2pt]386}} \\
\hline
10 Dixon-Price (500) & \raisebox{-0.8pt}[\height][\depth]{\shortstack{\textbf{0.0297}\\[1.2pt]0.00495\\[1.2pt]669}} & \raisebox{-0.8pt}[\height][\depth]{\shortstack{0.0321\\[1.2pt]\textbf{0.00342}\\[1.2pt]579}} & \raisebox{-0.8pt}[\height][\depth]{\shortstack{0.130\\[1.2pt]0.0769\\[1.2pt]1,972}} & \raisebox{-0.8pt}[\height][\depth]{\shortstack{0.112\\[1.2pt]0.0932\\[1.2pt]2,230}} & \raisebox{-0.8pt}[\height][\depth]{\shortstack{0.238\\[1.2pt]0.144\\[1.2pt]599}} & \raisebox{-0.8pt}[\height][\depth]{\shortstack{0.218\\[1.2pt]0.126\\[1.2pt]9,945}} & \raisebox{-0.8pt}[\height][\depth]{\shortstack{0.152\\[1.2pt]0.0941\\[1.2pt]435}} \\
\hline
11 Griewank (100) & \raisebox{-0.8pt}[\height][\depth]{\shortstack{\textbf{0.181}\\[1.2pt]0.0548\\[1.2pt]2,275}} & \raisebox{-0.8pt}[\height][\depth]{\shortstack{0.205\\[1.2pt]\textbf{0.0351}\\[1.2pt]2,185}} & \raisebox{-0.8pt}[\height][\depth]{\shortstack{0.464\\[1.2pt]0.251\\[1.2pt]781}} & \raisebox{-0.8pt}[\height][\depth]{\shortstack{0.446\\[1.2pt]0.276\\[1.2pt]924}} & \raisebox{-0.8pt}[\height][\depth]{\shortstack{0.552\\[1.2pt]0.510\\[1.2pt]6,800}} & \raisebox{-0.8pt}[\height][\depth]{\shortstack{0.880\\[1.2pt]0.842\\[1.2pt]1,424}} & \raisebox{-0.8pt}[\height][\depth]{\shortstack{0.817\\[1.2pt]0.720\\[1.2pt]777}} \\
\hline
12 Griewank (200) & \raisebox{-0.8pt}[\height][\depth]{\shortstack{\textbf{0.460}\\[1.2pt]0.290\\[1.2pt]1,443}} & \raisebox{-0.8pt}[\height][\depth]{\shortstack{0.534\\[1.2pt]0.416\\[1.2pt]1,222}} & \raisebox{-0.8pt}[\height][\depth]{\shortstack{0.464\\[1.2pt]\textbf{0.135}\\[1.2pt]1,406}} & \raisebox{-0.8pt}[\height][\depth]{\shortstack{0.683\\[1.2pt]0.470\\[1.2pt]1,038}} & \raisebox{-0.8pt}[\height][\depth]{\shortstack{0.684\\[1.2pt]0.586\\[1.2pt]6,779}} & \raisebox{-0.8pt}[\height][\depth]{\shortstack{0.924\\[1.2pt]0.891\\[1.2pt]3,704}} & \raisebox{-0.8pt}[\height][\depth]{\shortstack{0.871\\[1.2pt]0.753\\[1.2pt]993}} \\
\hline
13 Griewank (300) & \raisebox{-0.8pt}[\height][\depth]{\shortstack{\textbf{0.490}\\[1.2pt]\textbf{0.301}\\[1.2pt]2,006}} & \raisebox{-0.8pt}[\height][\depth]{\shortstack{0.595\\[1.2pt]0.362\\[1.2pt]1,842}} & \raisebox{-0.8pt}[\height][\depth]{\shortstack{0.774\\[1.2pt]0.636\\[1.2pt]1,543}} & \raisebox{-0.8pt}[\height][\depth]{\shortstack{0.833\\[1.2pt]0.756\\[1.2pt]1,607}} & \raisebox{-0.8pt}[\height][\depth]{\shortstack{0.767\\[1.2pt]0.591\\[1.2pt]4,759}} & \raisebox{-0.8pt}[\height][\depth]{\shortstack{0.918\\[1.2pt]0.853\\[1.2pt]7,000}} & \raisebox{-0.8pt}[\height][\depth]{\shortstack{0.962\\[1.2pt]0.949\\[1.2pt]1,062}} \\
\hline
14 Griewank (400) & \raisebox{-0.8pt}[\height][\depth]{\shortstack{\textbf{0.365}\\[1.2pt]0.0981\\[1.2pt]2,357}} & \raisebox{-0.8pt}[\height][\depth]{\shortstack{0.414\\[1.2pt]\textbf{0.0799}\\[1.2pt]2,080}} & \raisebox{-0.8pt}[\height][\depth]{\shortstack{0.813\\[1.2pt]0.634\\[1.2pt]2,016}} & \raisebox{-0.8pt}[\height][\depth]{\shortstack{0.829\\[1.2pt]0.765\\[1.2pt]2,109}} & \raisebox{-0.8pt}[\height][\depth]{\shortstack{0.895\\[1.2pt]0.831\\[1.2pt]3,879}} & \raisebox{-0.8pt}[\height][\depth]{\shortstack{0.954\\[1.2pt]0.921\\[1.2pt]9,648}} & \raisebox{-0.8pt}[\height][\depth]{\shortstack{0.912\\[1.2pt]0.851\\[1.2pt]659}} \\
\hline
15 Griewank (500) & \raisebox{-0.8pt}[\height][\depth]{\shortstack{\textbf{0.364}\\[1.2pt]\textbf{0.0474}\\[1.2pt]1,617}} & \raisebox{-0.8pt}[\height][\depth]{\shortstack{0.377\\[1.2pt]0.0836\\[1.2pt]1,359}} & \raisebox{-0.8pt}[\height][\depth]{\shortstack{0.829\\[1.2pt]0.723\\[1.2pt]2,179}} & \raisebox{-0.8pt}[\height][\depth]{\shortstack{0.872\\[1.2pt]0.835\\[1.2pt]2,149}} & \raisebox{-0.8pt}[\height][\depth]{\shortstack{0.846\\[1.2pt]0.691\\[1.2pt]3,048}} & \raisebox{-0.8pt}[\height][\depth]{\shortstack{0.968\\[1.2pt]0.945\\[1.2pt]13,776}} & \raisebox{-0.8pt}[\height][\depth]{\shortstack{0.939\\[1.2pt]0.912\\[1.2pt]665}} \\
\hline
16 Levy (100) & \raisebox{-0.8pt}[\height][\depth]{\shortstack{\textbf{0.103}\\[1.2pt]\textbf{0.0280}\\[1.2pt]406}} & \raisebox{-0.8pt}[\height][\depth]{\shortstack{0.157\\[1.2pt]0.0875\\[1.2pt]1,277}} & \raisebox{-0.8pt}[\height][\depth]{\shortstack{0.158\\[1.2pt]0.0772\\[1.2pt]712}} & \raisebox{-0.8pt}[\height][\depth]{\shortstack{0.258\\[1.2pt]0.126\\[1.2pt]966}} & \raisebox{-0.8pt}[\height][\depth]{\shortstack{0.322\\[1.2pt]0.255\\[1.2pt]2,727}} & \raisebox{-0.8pt}[\height][\depth]{\shortstack{0.326\\[1.2pt]0.207\\[1.2pt]1,029}} & \raisebox{-0.8pt}[\height][\depth]{\shortstack{0.595\\[1.2pt]0.497\\[1.2pt]534}} \\
\hline
17 Levy (200) & \raisebox{-0.8pt}[\height][\depth]{\shortstack{0.0972\\[1.2pt]\textbf{0.0257}\\[1.2pt]1,006}} & \raisebox{-0.8pt}[\height][\depth]{\shortstack{\textbf{0.0938}\\[1.2pt]0.0321\\[1.2pt]881}} & \raisebox{-0.8pt}[\height][\depth]{\shortstack{0.308\\[1.2pt]0.183\\[1.2pt]1,236}} & \raisebox{-0.8pt}[\height][\depth]{\shortstack{0.238\\[1.2pt]0.178\\[1.2pt]1,377}} & \raisebox{-0.8pt}[\height][\depth]{\shortstack{0.333\\[1.2pt]0.258\\[1.2pt]4,145}} & \raisebox{-0.8pt}[\height][\depth]{\shortstack{0.309\\[1.2pt]0.169\\[1.2pt]2,550}} & \raisebox{-0.8pt}[\height][\depth]{\shortstack{0.430\\[1.2pt]0.261\\[1.2pt]420}} \\
\hline
18 Levy (300) & \raisebox{-0.8pt}[\height][\depth]{\shortstack{\textbf{0.0982}\\[1.2pt]\textbf{0.0425}\\[1.2pt]954}} & \raisebox{-0.8pt}[\height][\depth]{\shortstack{0.104\\[1.2pt]0.0527\\[1.2pt]906}} & \raisebox{-0.8pt}[\height][\depth]{\shortstack{0.317\\[1.2pt]0.233\\[1.2pt]1,384}} & \raisebox{-0.8pt}[\height][\depth]{\shortstack{0.322\\[1.2pt]0.259\\[1.2pt]1,369}} & \raisebox{-0.8pt}[\height][\depth]{\shortstack{0.367\\[1.2pt]0.264\\[1.2pt]2,598}} & \raisebox{-0.8pt}[\height][\depth]{\shortstack{0.328\\[1.2pt]0.236\\[1.2pt]3,778}} & \raisebox{-0.8pt}[\height][\depth]{\shortstack{0.342\\[1.2pt]0.235\\[1.2pt]360}} \\
\hline
19 Levy (400) & \raisebox{-0.8pt}[\height][\depth]{\shortstack{0.0968\\[1.2pt]0.0355\\[1.2pt]580}} & \raisebox{-0.8pt}[\height][\depth]{\shortstack{\textbf{0.0938}\\[1.2pt]\textbf{0.0329}\\[1.2pt]616}} & \raisebox{-0.8pt}[\height][\depth]{\shortstack{0.391\\[1.2pt]0.299\\[1.2pt]1,688}} & \raisebox{-0.8pt}[\height][\depth]{\shortstack{0.388\\[1.2pt]0.327\\[1.2pt]1,783}} & \raisebox{-0.8pt}[\height][\depth]{\shortstack{0.360\\[1.2pt]0.244\\[1.2pt]1,721}} & \raisebox{-0.8pt}[\height][\depth]{\shortstack{0.327\\[1.2pt]0.219\\[1.2pt]6,667}} & \raisebox{-0.8pt}[\height][\depth]{\shortstack{0.465\\[1.2pt]0.284\\[1.2pt]325}} \\
\hline
20 Levy (500) & \raisebox{-0.8pt}[\height][\depth]{\shortstack{\textbf{0.0827}\\[1.2pt]\textbf{0.0265}\\[1.2pt]755}} & \raisebox{-0.8pt}[\height][\depth]{\shortstack{0.0854\\[1.2pt]0.0293\\[1.2pt]584}} & \raisebox{-0.8pt}[\height][\depth]{\shortstack{0.320\\[1.2pt]0.207\\[1.2pt]2,046}} & \raisebox{-0.8pt}[\height][\depth]{\shortstack{0.286\\[1.2pt]0.258\\[1.2pt]2,145}} & \raisebox{-0.8pt}[\height][\depth]{\shortstack{0.326\\[1.2pt]0.192\\[1.2pt]796}} & \raisebox{-0.8pt}[\height][\depth]{\shortstack{0.331\\[1.2pt]0.242\\[1.2pt]8,931}} & \raisebox{-0.8pt}[\height][\depth]{\shortstack{0.266\\[1.2pt]0.181\\[1.2pt]323}} \\
\hline
21 Michalewicz (100) & \raisebox{-0.8pt}[\height][\depth]{\shortstack{0.624\\[1.2pt]0.434\\[1.2pt]2,130}} & \raisebox{-0.8pt}[\height][\depth]{\shortstack{0.595\\[1.2pt]0.377\\[1.2pt]1,624}} & \raisebox{-0.8pt}[\height][\depth]{\shortstack{0.648\\[1.2pt]0.492\\[1.2pt]824}} & \raisebox{-0.8pt}[\height][\depth]{\shortstack{0.725\\[1.2pt]0.609\\[1.2pt]690}} & \raisebox{-0.8pt}[\height][\depth]{\shortstack{\textbf{0.367}\\[1.2pt]\textbf{0.162}\\[1.2pt]4,036}} & \raisebox{-0.8pt}[\height][\depth]{\shortstack{0.414\\[1.2pt]0.277\\[1.2pt]1,330}} & \raisebox{-0.8pt}[\height][\depth]{\shortstack{0.646\\[1.2pt]0.393\\[1.2pt]1,012}} \\
\hline
22 Michalewicz (200) & \raisebox{-0.8pt}[\height][\depth]{\shortstack{\textbf{0.385}\\[1.2pt]\textbf{0.140}\\[1.2pt]431}} & \raisebox{-0.8pt}[\height][\depth]{\shortstack{0.741\\[1.2pt]0.584\\[1.2pt]2,196}} & \raisebox{-0.8pt}[\height][\depth]{\shortstack{0.745\\[1.2pt]0.671\\[1.2pt]1,271}} & \raisebox{-0.8pt}[\height][\depth]{\shortstack{0.937\\[1.2pt]0.921\\[1.2pt]1,030}} & \raisebox{-0.8pt}[\height][\depth]{\shortstack{0.467\\[1.2pt]0.312\\[1.2pt]3,344}} & \raisebox{-0.8pt}[\height][\depth]{\shortstack{0.767\\[1.2pt]0.728\\[1.2pt]1,991}} & \raisebox{-0.8pt}[\height][\depth]{\shortstack{0.904\\[1.2pt]0.858\\[1.2pt]541}} \\
\hline
23 Michalewicz (300) & \raisebox{-0.8pt}[\height][\depth]{\shortstack{\textbf{0.411}\\[1.2pt]\textbf{0.162}\\[1.2pt]401}} & \raisebox{-0.8pt}[\height][\depth]{\shortstack{0.765\\[1.2pt]0.692\\[1.2pt]2,092}} & \raisebox{-0.8pt}[\height][\depth]{\shortstack{0.765\\[1.2pt]0.672\\[1.2pt]1,842}} & \raisebox{-0.8pt}[\height][\depth]{\shortstack{0.944\\[1.2pt]0.920\\[1.2pt]1,319}} & \raisebox{-0.8pt}[\height][\depth]{\shortstack{0.438\\[1.2pt]0.222\\[1.2pt]1,739}} & \raisebox{-0.8pt}[\height][\depth]{\shortstack{0.781\\[1.2pt]0.732\\[1.2pt]7,251}} & \raisebox{-0.8pt}[\height][\depth]{\shortstack{0.703\\[1.2pt]0.558\\[1.2pt]977}} \\
\hline
24 Michalewicz (400) & \raisebox{-0.8pt}[\height][\depth]{\shortstack{0.450\\[1.2pt]\textbf{0.145}\\[1.2pt]468}} & \raisebox{-0.8pt}[\height][\depth]{\shortstack{0.815\\[1.2pt]0.791\\[1.2pt]1,724}} & \raisebox{-0.8pt}[\height][\depth]{\shortstack{0.792\\[1.2pt]0.722\\[1.2pt]1,656}} & \raisebox{-0.8pt}[\height][\depth]{\shortstack{0.939\\[1.2pt]0.927\\[1.2pt]1,685}} & \raisebox{-0.8pt}[\height][\depth]{\shortstack{\textbf{0.389}\\[1.2pt]0.161\\[1.2pt]428}} & \raisebox{-0.8pt}[\height][\depth]{\shortstack{0.810\\[1.2pt]0.760\\[1.2pt]5,571}} & \raisebox{-0.8pt}[\height][\depth]{\shortstack{0.654\\[1.2pt]0.449\\[1.2pt]894}} \\
\hline
25 Michalewicz (500) & \raisebox{-0.8pt}[\height][\depth]{\shortstack{0.455\\[1.2pt]0.128\\[1.2pt]502}} & \raisebox{-0.8pt}[\height][\depth]{\shortstack{0.823\\[1.2pt]0.777\\[1.2pt]1,894}} & \raisebox{-0.8pt}[\height][\depth]{\shortstack{0.814\\[1.2pt]0.745\\[1.2pt]3,482}} & \raisebox{-0.8pt}[\height][\depth]{\shortstack{0.875\\[1.2pt]0.836\\[1.2pt]4,412}} & \raisebox{-0.8pt}[\height][\depth]{\shortstack{\textbf{0.371}\\[1.2pt]\textbf{0.114}\\[1.2pt]134}} & \raisebox{-0.8pt}[\height][\depth]{\shortstack{0.866\\[1.2pt]0.838\\[1.2pt]15,096}} & \raisebox{-0.8pt}[\height][\depth]{\shortstack{0.614\\[1.2pt]0.427\\[1.2pt]1,384}} \\
\hline
26 Powell (100) & \raisebox{-0.8pt}[\height][\depth]{\shortstack{\textbf{0.107}\\[1.2pt]\textbf{0.0607}\\[1.2pt]1,994}} & \raisebox{-0.8pt}[\height][\depth]{\shortstack{0.202\\[1.2pt]0.182\\[1.2pt]1,387}} & \raisebox{-0.8pt}[\height][\depth]{\shortstack{0.168\\[1.2pt]0.0827\\[1.2pt]710}} & \raisebox{-0.8pt}[\height][\depth]{\shortstack{0.149\\[1.2pt]0.0890\\[1.2pt]826}} & \raisebox{-0.8pt}[\height][\depth]{\shortstack{0.211\\[1.2pt]0.118\\[1.2pt]3,384}} & \raisebox{-0.8pt}[\height][\depth]{\shortstack{0.304\\[1.2pt]0.182\\[1.2pt]904}} & \raisebox{-0.8pt}[\height][\depth]{\shortstack{0.395\\[1.2pt]0.196\\[1.2pt]186}} \\
\hline
27 Powell (200) & \raisebox{-0.8pt}[\height][\depth]{\shortstack{\textbf{0.0334}\\[1.2pt]\textbf{0.0122}\\[1.2pt]395}} & \raisebox{-0.8pt}[\height][\depth]{\shortstack{0.0945\\[1.2pt]0.0631\\[1.2pt]1,042}} & \raisebox{-0.8pt}[\height][\depth]{\shortstack{0.152\\[1.2pt]0.0550\\[1.2pt]1,037}} & \raisebox{-0.8pt}[\height][\depth]{\shortstack{0.447\\[1.2pt]0.275\\[1.2pt]1,107}} & \raisebox{-0.8pt}[\height][\depth]{\shortstack{0.151\\[1.2pt]0.0802\\[1.2pt]2,666}} & \raisebox{-0.8pt}[\height][\depth]{\shortstack{0.272\\[1.2pt]0.159\\[1.2pt]1,760}} & \raisebox{-0.8pt}[\height][\depth]{\shortstack{0.458\\[1.2pt]0.175\\[1.2pt]259}} \\
\hline
28 Powell (300) & \raisebox{-0.8pt}[\height][\depth]{\shortstack{\textbf{0.0600}\\[1.2pt]\textbf{0.0363}\\[1.2pt]852}} & \raisebox{-0.8pt}[\height][\depth]{\shortstack{0.0936\\[1.2pt]0.0864\\[1.2pt]1,049}} & \raisebox{-0.8pt}[\height][\depth]{\shortstack{0.202\\[1.2pt]0.0875\\[1.2pt]1,293}} & \raisebox{-0.8pt}[\height][\depth]{\shortstack{0.336\\[1.2pt]0.231\\[1.2pt]1,269}} & \raisebox{-0.8pt}[\height][\depth]{\shortstack{0.136\\[1.2pt]0.0450\\[1.2pt]1,720}} & \raisebox{-0.8pt}[\height][\depth]{\shortstack{0.283\\[1.2pt]0.212\\[1.2pt]4,820}} & \raisebox{-0.8pt}[\height][\depth]{\shortstack{0.600\\[1.2pt]0.404\\[1.2pt]187}} \\
\hline
29 Powell (400) & \raisebox{-0.8pt}[\height][\depth]{\shortstack{\textbf{0.0429}\\[1.2pt]\textbf{0.0122}\\[1.2pt]462}} & \raisebox{-0.8pt}[\height][\depth]{\shortstack{0.0865\\[1.2pt]0.0696\\[1.2pt]878}} & \raisebox{-0.8pt}[\height][\depth]{\shortstack{0.180\\[1.2pt]0.123\\[1.2pt]2,001}} & \raisebox{-0.8pt}[\height][\depth]{\shortstack{0.177\\[1.2pt]0.119\\[1.2pt]1,870}} & \raisebox{-0.8pt}[\height][\depth]{\shortstack{0.162\\[1.2pt]0.0824\\[1.2pt]1,341}} & \raisebox{-0.8pt}[\height][\depth]{\shortstack{0.340\\[1.2pt]0.238\\[1.2pt]7,174}} & \raisebox{-0.8pt}[\height][\depth]{\shortstack{0.363\\[1.2pt]0.162\\[1.2pt]175}} \\
\hline
30 Powell (500) & \raisebox{-0.8pt}[\height][\depth]{\shortstack{\textbf{0.0591}\\[1.2pt]\textbf{0.0105}\\[1.2pt]490}} & \raisebox{-0.8pt}[\height][\depth]{\shortstack{0.0674\\[1.2pt]0.0263\\[1.2pt]802}} & \raisebox{-0.8pt}[\height][\depth]{\shortstack{0.201\\[1.2pt]0.150\\[1.2pt]2,883}} & \raisebox{-0.8pt}[\height][\depth]{\shortstack{0.233\\[1.2pt]0.204\\[1.2pt]1,978}} & \raisebox{-0.8pt}[\height][\depth]{\shortstack{0.186\\[1.2pt]0.0996\\[1.2pt]976}} & \raisebox{-0.8pt}[\height][\depth]{\shortstack{0.429\\[1.2pt]0.301\\[1.2pt]9,194}} & \raisebox{-0.8pt}[\height][\depth]{\shortstack{0.271\\[1.2pt]0.170\\[1.2pt]224}} \\
\hline
31 Rastrigin (100) & \raisebox{-0.8pt}[\height][\depth]{\shortstack{0.335\\[1.2pt]\textbf{0.119}\\[1.2pt]3,201}} & \raisebox{-0.8pt}[\height][\depth]{\shortstack{0.423\\[1.2pt]0.277\\[1.2pt]1,735}} & \raisebox{-0.8pt}[\height][\depth]{\shortstack{0.460\\[1.2pt]0.287\\[1.2pt]703}} & \raisebox{-0.8pt}[\height][\depth]{\shortstack{0.815\\[1.2pt]0.737\\[1.2pt]1,158}} & \raisebox{-0.8pt}[\height][\depth]{\shortstack{0.530\\[1.2pt]0.439\\[1.2pt]4,545}} & \raisebox{-0.8pt}[\height][\depth]{\shortstack{\textbf{0.327}\\[1.2pt]0.207\\[1.2pt]960}} & \raisebox{-0.8pt}[\height][\depth]{\shortstack{0.748\\[1.2pt]0.682\\[1.2pt]747}} \\
\hline
32 Rastrigin (200) & \raisebox{-0.8pt}[\height][\depth]{\shortstack{\textbf{0.419}\\[1.2pt]\textbf{0.212}\\[1.2pt]3,487}} & \raisebox{-0.8pt}[\height][\depth]{\shortstack{0.434\\[1.2pt]0.227\\[1.2pt]2,999}} & \raisebox{-0.8pt}[\height][\depth]{\shortstack{0.737\\[1.2pt]0.604\\[1.2pt]1,043}} & \raisebox{-0.8pt}[\height][\depth]{\shortstack{0.647\\[1.2pt]0.565\\[1.2pt]1,325}} & \raisebox{-0.8pt}[\height][\depth]{\shortstack{0.598\\[1.2pt]0.515\\[1.2pt]3,345}} & \raisebox{-0.8pt}[\height][\depth]{\shortstack{0.485\\[1.2pt]0.345\\[1.2pt]2,053}} & \raisebox{-0.8pt}[\height][\depth]{\shortstack{0.681\\[1.2pt]0.509\\[1.2pt]980}} \\
\hline
33 Rastrigin (300) & \raisebox{-0.8pt}[\height][\depth]{\shortstack{\textbf{0.310}\\[1.2pt]\textbf{0.0596}\\[1.2pt]2,999}} & \raisebox{-0.8pt}[\height][\depth]{\shortstack{0.334\\[1.2pt]0.119\\[1.2pt]2,243}} & \raisebox{-0.8pt}[\height][\depth]{\shortstack{0.637\\[1.2pt]0.504\\[1.2pt]1,423}} & \raisebox{-0.8pt}[\height][\depth]{\shortstack{0.657\\[1.2pt]0.571\\[1.2pt]1,323}} & \raisebox{-0.8pt}[\height][\depth]{\shortstack{0.404\\[1.2pt]0.231\\[1.2pt]1,273}} & \raisebox{-0.8pt}[\height][\depth]{\shortstack{0.436\\[1.2pt]0.287\\[1.2pt]3,965}} & \raisebox{-0.8pt}[\height][\depth]{\shortstack{0.438\\[1.2pt]0.294\\[1.2pt]1,630}} \\
\hline
34 Rastrigin (400) & \raisebox{-0.8pt}[\height][\depth]{\shortstack{0.338\\[1.2pt]\textbf{0.0455}\\[1.2pt]879}} & \raisebox{-0.8pt}[\height][\depth]{\shortstack{\textbf{0.323}\\[1.2pt]0.116\\[1.2pt]2,761}} & \raisebox{-0.8pt}[\height][\depth]{\shortstack{0.448\\[1.2pt]0.310\\[1.2pt]1,726}} & \raisebox{-0.8pt}[\height][\depth]{\shortstack{0.566\\[1.2pt]0.468\\[1.2pt]1,866}} & \raisebox{-0.8pt}[\height][\depth]{\shortstack{0.371\\[1.2pt]0.202\\[1.2pt]419}} & \raisebox{-0.8pt}[\height][\depth]{\shortstack{0.486\\[1.2pt]0.376\\[1.2pt]5,864}} & \raisebox{-0.8pt}[\height][\depth]{\shortstack{0.376\\[1.2pt]0.132\\[1.2pt]497}} \\
\hline
35 Rastrigin (500) & \raisebox{-0.8pt}[\height][\depth]{\shortstack{\textbf{0.370}\\[1.2pt]0.178\\[1.2pt]4,734}} & \raisebox{-0.8pt}[\height][\depth]{\shortstack{0.381\\[1.2pt]\textbf{0.175}\\[1.2pt]3,602}} & \raisebox{-0.8pt}[\height][\depth]{\shortstack{0.636\\[1.2pt]0.525\\[1.2pt]2,712}} & \raisebox{-0.8pt}[\height][\depth]{\shortstack{0.546\\[1.2pt]0.473\\[1.2pt]2,002}} & \raisebox{-0.8pt}[\height][\depth]{\shortstack{0.438\\[1.2pt]0.248\\[1.2pt]118}} & \raisebox{-0.8pt}[\height][\depth]{\shortstack{0.583\\[1.2pt]0.488\\[1.2pt]8,422}} & \raisebox{-0.8pt}[\height][\depth]{\shortstack{0.476\\[1.2pt]0.300\\[1.2pt]1,042}} \\
\hline
36 Rosenbrock (100) & \raisebox{-0.8pt}[\height][\depth]{\shortstack{0.0766\\[1.2pt]0.0355\\[1.2pt]1,197}} & \raisebox{-0.8pt}[\height][\depth]{\shortstack{0.0866\\[1.2pt]0.0311\\[1.2pt]869}} & \raisebox{-0.8pt}[\height][\depth]{\shortstack{\textbf{0.0737}\\[1.2pt]\textbf{0.0131}\\[1.2pt]770}} & \raisebox{-0.8pt}[\height][\depth]{\shortstack{0.164\\[1.2pt]0.0678\\[1.2pt]807}} & \raisebox{-0.8pt}[\height][\depth]{\shortstack{0.205\\[1.2pt]0.148\\[1.2pt]2,470}} & \raisebox{-0.8pt}[\height][\depth]{\shortstack{0.247\\[1.2pt]0.157\\[1.2pt]859}} & \raisebox{-0.8pt}[\height][\depth]{\shortstack{0.574\\[1.2pt]0.528\\[1.2pt]423}} \\
\hline
37 Rosenbrock (200) & \raisebox{-0.8pt}[\height][\depth]{\shortstack{\textbf{0.0385}\\[1.2pt]\textbf{0.00930}\\[1.2pt]383}} & \raisebox{-0.8pt}[\height][\depth]{\shortstack{0.0542\\[1.2pt]0.0317\\[1.2pt]965}} & \raisebox{-0.8pt}[\height][\depth]{\shortstack{0.168\\[1.2pt]0.103\\[1.2pt]1,003}} & \raisebox{-0.8pt}[\height][\depth]{\shortstack{0.194\\[1.2pt]0.139\\[1.2pt]1,114}} & \raisebox{-0.8pt}[\height][\depth]{\shortstack{0.216\\[1.2pt]0.118\\[1.2pt]2,729}} & \raisebox{-0.8pt}[\height][\depth]{\shortstack{0.212\\[1.2pt]0.118\\[1.2pt]2,745}} & \raisebox{-0.8pt}[\height][\depth]{\shortstack{0.345\\[1.2pt]0.201\\[1.2pt]281}} \\
\hline
38 Rosenbrock (300) & \raisebox{-0.8pt}[\height][\depth]{\shortstack{\textbf{0.0415}\\[1.2pt]\textbf{0.0153}\\[1.2pt]913}} & \raisebox{-0.8pt}[\height][\depth]{\shortstack{0.0469\\[1.2pt]0.0251\\[1.2pt]928}} & \raisebox{-0.8pt}[\height][\depth]{\shortstack{0.131\\[1.2pt]0.0679\\[1.2pt]1,408}} & \raisebox{-0.8pt}[\height][\depth]{\shortstack{0.211\\[1.2pt]0.168\\[1.2pt]1,307}} & \raisebox{-0.8pt}[\height][\depth]{\shortstack{0.197\\[1.2pt]0.113\\[1.2pt]1,633}} & \raisebox{-0.8pt}[\height][\depth]{\shortstack{0.184\\[1.2pt]0.112\\[1.2pt]4,784}} & \raisebox{-0.8pt}[\height][\depth]{\shortstack{0.259\\[1.2pt]0.0996\\[1.2pt]340}} \\
\hline
39 Rosenbrock (400) & \raisebox{-0.8pt}[\height][\depth]{\shortstack{0.0419\\[1.2pt]0.0154\\[1.2pt]783}} & \raisebox{-0.8pt}[\height][\depth]{\shortstack{\textbf{0.0364}\\[1.2pt]\textbf{0.0115}\\[1.2pt]700}} & \raisebox{-0.8pt}[\height][\depth]{\shortstack{0.142\\[1.2pt]0.0880\\[1.2pt]1,689}} & \raisebox{-0.8pt}[\height][\depth]{\shortstack{0.229\\[1.2pt]0.209\\[1.2pt]1,595}} & \raisebox{-0.8pt}[\height][\depth]{\shortstack{0.225\\[1.2pt]0.106\\[1.2pt]1,019}} & \raisebox{-0.8pt}[\height][\depth]{\shortstack{0.235\\[1.2pt]0.140\\[1.2pt]6,714}} & \raisebox{-0.8pt}[\height][\depth]{\shortstack{0.221\\[1.2pt]0.111\\[1.2pt]327}} \\
\hline
40 Rosenbrock (500) & \raisebox{-0.8pt}[\height][\depth]{\shortstack{0.0384\\[1.2pt]0.00940\\[1.2pt]747}} & \raisebox{-0.8pt}[\height][\depth]{\shortstack{\textbf{0.0371}\\[1.2pt]\textbf{0.00869}\\[1.2pt]737}} & \raisebox{-0.8pt}[\height][\depth]{\shortstack{0.153\\[1.2pt]0.101\\[1.2pt]2,464}} & \raisebox{-0.8pt}[\height][\depth]{\shortstack{0.198\\[1.2pt]0.142\\[1.2pt]2,164}} & \raisebox{-0.8pt}[\height][\depth]{\shortstack{0.256\\[1.2pt]0.161\\[1.2pt]853}} & \raisebox{-0.8pt}[\height][\depth]{\shortstack{0.245\\[1.2pt]0.164\\[1.2pt]10,141}} & \raisebox{-0.8pt}[\height][\depth]{\shortstack{0.239\\[1.2pt]0.130\\[1.2pt]344}} \\
\hline
41 Sphere (100) & \raisebox{-0.8pt}[\height][\depth]{\shortstack{\textbf{0.0234}\\[1.2pt]\textbf{0.00195}\\[1.2pt]1,153}} & \raisebox{-0.8pt}[\height][\depth]{\shortstack{0.0249\\[1.2pt]0.00330\\[1.2pt]905}} & \raisebox{-0.8pt}[\height][\depth]{\shortstack{0.143\\[1.2pt]0.0564\\[1.2pt]695}} & \raisebox{-0.8pt}[\height][\depth]{\shortstack{0.248\\[1.2pt]0.183\\[1.2pt]640}} & \raisebox{-0.8pt}[\height][\depth]{\shortstack{0.621\\[1.2pt]0.585\\[1.2pt]4,885}} & \raisebox{-0.8pt}[\height][\depth]{\shortstack{0.144\\[1.2pt]0.00575\\[1.2pt]1,283}} & \raisebox{-0.8pt}[\height][\depth]{\shortstack{0.545\\[1.2pt]0.456\\[1.2pt]352}} \\
\hline
42 Sphere (200) & \raisebox{-0.8pt}[\height][\depth]{\shortstack{\textbf{0.0422}\\[1.2pt]\textbf{0.00165}\\[1.2pt]813}} & \raisebox{-0.8pt}[\height][\depth]{\shortstack{0.0479\\[1.2pt]0.00350\\[1.2pt]824}} & \raisebox{-0.8pt}[\height][\depth]{\shortstack{0.271\\[1.2pt]0.136\\[1.2pt]1,002}} & \raisebox{-0.8pt}[\height][\depth]{\shortstack{0.254\\[1.2pt]0.216\\[1.2pt]1,039}} & \raisebox{-0.8pt}[\height][\depth]{\shortstack{0.421\\[1.2pt]0.353\\[1.2pt]3,021}} & \raisebox{-0.8pt}[\height][\depth]{\shortstack{0.291\\[1.2pt]0.216\\[1.2pt]2,453}} & \raisebox{-0.8pt}[\height][\depth]{\shortstack{0.553\\[1.2pt]0.393\\[1.2pt]408}} \\
\hline
43 Sphere (300) & \raisebox{-0.8pt}[\height][\depth]{\shortstack{\textbf{0.0609}\\[1.2pt]\textbf{0.00736}\\[1.2pt]753}} & \raisebox{-0.8pt}[\height][\depth]{\shortstack{0.0614\\[1.2pt]0.00885\\[1.2pt]757}} & \raisebox{-0.8pt}[\height][\depth]{\shortstack{0.294\\[1.2pt]0.199\\[1.2pt]1,584}} & \raisebox{-0.8pt}[\height][\depth]{\shortstack{0.288\\[1.2pt]0.259\\[1.2pt]1,405}} & \raisebox{-0.8pt}[\height][\depth]{\shortstack{0.515\\[1.2pt]0.472\\[1.2pt]1,886}} & \raisebox{-0.8pt}[\height][\depth]{\shortstack{0.278\\[1.2pt]0.201\\[1.2pt]3,870}} & \raisebox{-0.8pt}[\height][\depth]{\shortstack{0.414\\[1.2pt]0.337\\[1.2pt]421}} \\
\hline
44 Sphere (400) & \raisebox{-0.8pt}[\height][\depth]{\shortstack{\textbf{0.0712}\\[1.2pt]\textbf{0.00683}\\[1.2pt]669}} & \raisebox{-0.8pt}[\height][\depth]{\shortstack{0.0735\\[1.2pt]0.0116\\[1.2pt]612}} & \raisebox{-0.8pt}[\height][\depth]{\shortstack{0.299\\[1.2pt]0.186\\[1.2pt]1,953}} & \raisebox{-0.8pt}[\height][\depth]{\shortstack{0.333\\[1.2pt]0.306\\[1.2pt]1,770}} & \raisebox{-0.8pt}[\height][\depth]{\shortstack{0.431\\[1.2pt]0.342\\[1.2pt]650}} & \raisebox{-0.8pt}[\height][\depth]{\shortstack{0.300\\[1.2pt]0.196\\[1.2pt]7,354}} & \raisebox{-0.8pt}[\height][\depth]{\shortstack{0.507\\[1.2pt]0.361\\[1.2pt]397}} \\
\hline
45 Sphere (500) & \raisebox{-0.8pt}[\height][\depth]{\shortstack{0.0829\\[1.2pt]0.0122\\[1.2pt]581}} & \raisebox{-0.8pt}[\height][\depth]{\shortstack{\textbf{0.0784}\\[1.2pt]\textbf{0.0112}\\[1.2pt]617}} & \raisebox{-0.8pt}[\height][\depth]{\shortstack{0.330\\[1.2pt]0.214\\[1.2pt]2,391}} & \raisebox{-0.8pt}[\height][\depth]{\shortstack{0.357\\[1.2pt]0.312\\[1.2pt]2,192}} & \raisebox{-0.8pt}[\height][\depth]{\shortstack{0.409\\[1.2pt]0.331\\[1.2pt]327}} & \raisebox{-0.8pt}[\height][\depth]{\shortstack{0.317\\[1.2pt]0.214\\[1.2pt]9,941}} & \raisebox{-0.8pt}[\height][\depth]{\shortstack{0.398\\[1.2pt]0.294\\[1.2pt]490}} \\
\hline
46 Styblinski-Tang (100) & \raisebox{-0.8pt}[\height][\depth]{\shortstack{\textbf{0.0638}\\[1.2pt]\textbf{0.0136}\\[1.2pt]331}} & \raisebox{-0.8pt}[\height][\depth]{\shortstack{0.140\\[1.2pt]0.0504\\[1.2pt]869}} & \raisebox{-0.8pt}[\height][\depth]{\shortstack{0.184\\[1.2pt]0.131\\[1.2pt]827}} & \raisebox{-0.8pt}[\height][\depth]{\shortstack{0.183\\[1.2pt]0.124\\[1.2pt]651}} & \raisebox{-0.8pt}[\height][\depth]{\shortstack{0.288\\[1.2pt]0.247\\[1.2pt]2,089}} & \raisebox{-0.8pt}[\height][\depth]{\shortstack{0.209\\[1.2pt]0.150\\[1.2pt]1,034}} & \raisebox{-0.8pt}[\height][\depth]{\shortstack{0.595\\[1.2pt]0.448\\[1.2pt]424}} \\
\hline
47 Styblinski-Tang (200) & \raisebox{-0.8pt}[\height][\depth]{\shortstack{\textbf{0.0737}\\[1.2pt]0.0206\\[1.2pt]935}} & \raisebox{-0.8pt}[\height][\depth]{\shortstack{0.0742\\[1.2pt]\textbf{0.0192}\\[1.2pt]826}} & \raisebox{-0.8pt}[\height][\depth]{\shortstack{0.137\\[1.2pt]0.0695\\[1.2pt]1,384}} & \raisebox{-0.8pt}[\height][\depth]{\shortstack{0.233\\[1.2pt]0.180\\[1.2pt]954}} & \raisebox{-0.8pt}[\height][\depth]{\shortstack{0.281\\[1.2pt]0.195\\[1.2pt]2,486}} & \raisebox{-0.8pt}[\height][\depth]{\shortstack{0.242\\[1.2pt]0.185\\[1.2pt]2,992}} & \raisebox{-0.8pt}[\height][\depth]{\shortstack{0.494\\[1.2pt]0.361\\[1.2pt]336}} \\
\hline
48 Styblinski-Tang (300) & \raisebox{-0.8pt}[\height][\depth]{\shortstack{0.121\\[1.2pt]0.0351\\[1.2pt]1,063}} & \raisebox{-0.8pt}[\height][\depth]{\shortstack{\textbf{0.118}\\[1.2pt]\textbf{0.0288}\\[1.2pt]824}} & \raisebox{-0.8pt}[\height][\depth]{\shortstack{0.231\\[1.2pt]0.170\\[1.2pt]1,522}} & \raisebox{-0.8pt}[\height][\depth]{\shortstack{0.278\\[1.2pt]0.248\\[1.2pt]1,292}} & \raisebox{-0.8pt}[\height][\depth]{\shortstack{0.365\\[1.2pt]0.304\\[1.2pt]2,075}} & \raisebox{-0.8pt}[\height][\depth]{\shortstack{0.341\\[1.2pt]0.267\\[1.2pt]4,804}} & \raisebox{-0.8pt}[\height][\depth]{\shortstack{0.337\\[1.2pt]0.195\\[1.2pt]267}} \\
\hline
49 Styblinski-Tang (400) & \raisebox{-0.8pt}[\height][\depth]{\shortstack{\textbf{0.0813}\\[1.2pt]\textbf{0.0231}\\[1.2pt]878}} & \raisebox{-0.8pt}[\height][\depth]{\shortstack{0.0835\\[1.2pt]0.0240\\[1.2pt]822}} & \raisebox{-0.8pt}[\height][\depth]{\shortstack{0.225\\[1.2pt]0.163\\[1.2pt]2,125}} & \raisebox{-0.8pt}[\height][\depth]{\shortstack{0.242\\[1.2pt]0.177\\[1.2pt]1,601}} & \raisebox{-0.8pt}[\height][\depth]{\shortstack{0.416\\[1.2pt]0.355\\[1.2pt]1,892}} & \raisebox{-0.8pt}[\height][\depth]{\shortstack{0.275\\[1.2pt]0.204\\[1.2pt]8,521}} & \raisebox{-0.8pt}[\height][\depth]{\shortstack{0.491\\[1.2pt]0.382\\[1.2pt]313}} \\
\hline
50 Styblinski-Tang (500) & \raisebox{-0.8pt}[\height][\depth]{\shortstack{\textbf{0.0870}\\[1.2pt]0.0229\\[1.2pt]870}} & \raisebox{-0.8pt}[\height][\depth]{\shortstack{0.0873\\[1.2pt]\textbf{0.0218}\\[1.2pt]798}} & \raisebox{-0.8pt}[\height][\depth]{\shortstack{0.253\\[1.2pt]0.195\\[1.2pt]2,763}} & \raisebox{-0.8pt}[\height][\depth]{\shortstack{0.286\\[1.2pt]0.265\\[1.2pt]1,982}} & \raisebox{-0.8pt}[\height][\depth]{\shortstack{0.299\\[1.2pt]0.205\\[1.2pt]740}} & \raisebox{-0.8pt}[\height][\depth]{\shortstack{0.268\\[1.2pt]0.192\\[1.2pt]13,003}} & \raisebox{-0.8pt}[\height][\depth]{\shortstack{0.325\\[1.2pt]0.166\\[1.2pt]292}} \\
\hline
51 Active Power Loss (153) & \raisebox{-0.8pt}[\height][\depth]{\shortstack{\textbf{0.0426}\\[1.2pt]\textbf{0.0148}\\[1.2pt]1,090}} & \raisebox{-0.8pt}[\height][\depth]{\shortstack{0.294\\[1.2pt]0.185\\[1.2pt]877}} & \raisebox{-0.8pt}[\height][\depth]{\shortstack{0.157\\[1.2pt]0.118\\[1.2pt]320}} & \raisebox{-0.8pt}[\height][\depth]{\shortstack{0.120\\[1.2pt]0.100\\[1.2pt]1,258}} & \raisebox{-0.8pt}[\height][\depth]{\shortstack{0.137\\[1.2pt]0.0754\\[1.2pt]512}} & \raisebox{-0.8pt}[\height][\depth]{\shortstack{0.337\\[1.2pt]0.267\\[1.2pt]2,145}} & \raisebox{-0.8pt}[\height][\depth]{\shortstack{0.604\\[1.2pt]0.604\\[1.2pt]157}} \\
\hline
52 Power AP plus fuel (126) & \raisebox{-0.8pt}[\height][\depth]{\shortstack{0.223\\[1.2pt]0.0685\\[1.2pt]2,609}} & \raisebox{-0.8pt}[\height][\depth]{\shortstack{0.226\\[1.2pt]0.0893\\[1.2pt]2,340}} & \raisebox{-0.8pt}[\height][\depth]{\shortstack{0.291\\[1.2pt]0.150\\[1.2pt]866}} & \raisebox{-0.8pt}[\height][\depth]{\shortstack{\textbf{0.0816}\\[1.2pt]\textbf{0.0591}\\[1.2pt]1,428}} & \raisebox{-0.8pt}[\height][\depth]{\shortstack{0.432\\[1.2pt]0.359\\[1.2pt]2,221}} & \raisebox{-0.8pt}[\height][\depth]{\shortstack{0.763\\[1.2pt]0.745\\[1.2pt]930}} & \raisebox{-0.8pt}[\height][\depth]{\shortstack{0.202\\[1.2pt]0.109\\[1.2pt]792}} \\
\hline
53 Power flow AP (126) & \raisebox{-0.8pt}[\height][\depth]{\shortstack{0.263\\[1.2pt]0.178\\[1.2pt]4,457}} & \raisebox{-0.8pt}[\height][\depth]{\shortstack{0.297\\[1.2pt]0.190\\[1.2pt]3,477}} & \raisebox{-0.8pt}[\height][\depth]{\shortstack{0.343\\[1.2pt]0.185\\[1.2pt]872}} & \raisebox{-0.8pt}[\height][\depth]{\shortstack{\textbf{0.0322}\\[1.2pt]\textbf{0.00935}\\[1.2pt]1,329}} & \raisebox{-0.8pt}[\height][\depth]{\shortstack{0.540\\[1.2pt]0.504\\[1.2pt]1,550}} & \raisebox{-0.8pt}[\height][\depth]{\shortstack{0.719\\[1.2pt]0.640\\[1.2pt]1,133}} & \raisebox{-0.8pt}[\height][\depth]{\shortstack{0.261\\[1.2pt]0.169\\[1.2pt]741}} \\
\hline
54 Power Fuel Cost (126) & \raisebox{-0.8pt}[\height][\depth]{\shortstack{0.166\\[1.2pt]0.0296\\[1.2pt]3,513}} & \raisebox{-0.8pt}[\height][\depth]{\shortstack{0.144\\[1.2pt]\textbf{0.0238}\\[1.2pt]2,856}} & \raisebox{-0.8pt}[\height][\depth]{\shortstack{0.276\\[1.2pt]0.163\\[1.2pt]1,035}} & \raisebox{-0.8pt}[\height][\depth]{\shortstack{\textbf{0.111}\\[1.2pt]0.0497\\[1.2pt]1,099}} & \raisebox{-0.8pt}[\height][\depth]{\shortstack{0.561\\[1.2pt]0.527\\[1.2pt]2,017}} & \raisebox{-0.8pt}[\height][\depth]{\shortstack{0.692\\[1.2pt]0.648\\[1.2pt]1,159}} & \raisebox{-0.8pt}[\height][\depth]{\shortstack{0.203\\[1.2pt]0.155\\[1.2pt]650}} \\
\hline
55 Reactive Power Loss (158) & \raisebox{-0.8pt}[\height][\depth]{\shortstack{0.105\\[1.2pt]0.0600\\[1.2pt]324}} & \raisebox{-0.8pt}[\height][\depth]{\shortstack{0.210\\[1.2pt]0.117\\[1.2pt]840}} & \raisebox{-0.8pt}[\height][\depth]{\shortstack{0.178\\[1.2pt]0.146\\[1.2pt]1,637}} & \raisebox{-0.8pt}[\height][\depth]{\shortstack{\textbf{0.0307}\\[1.2pt]\textbf{0.0147}\\[1.2pt]1,207}} & \raisebox{-0.8pt}[\height][\depth]{\shortstack{0.236\\[1.2pt]0.164\\[1.2pt]493}} & \raisebox{-0.8pt}[\height][\depth]{\shortstack{0.243\\[1.2pt]0.200\\[1.2pt]1,932}} & \raisebox{-0.8pt}[\height][\depth]{\shortstack{0.671\\[1.2pt]0.671\\[1.2pt]116}} \\
\hline
56 Reactive Power Phase (118) & \raisebox{-0.8pt}[\height][\depth]{\shortstack{0.150\\[1.2pt]0.0582\\[1.2pt]619}} & \raisebox{-0.8pt}[\height][\depth]{\shortstack{0.174\\[1.2pt]0.101\\[1.2pt]1,142}} & \raisebox{-0.8pt}[\height][\depth]{\shortstack{0.153\\[1.2pt]0.0903\\[1.2pt]1,044}} & \raisebox{-0.8pt}[\height][\depth]{\shortstack{\textbf{0.0608}\\[1.2pt]\textbf{0.0102}\\[1.2pt]2,284}} & \raisebox{-0.8pt}[\height][\depth]{\shortstack{0.318\\[1.2pt]0.259\\[1.2pt]3,454}} & \raisebox{-0.8pt}[\height][\depth]{\shortstack{0.577\\[1.2pt]0.493\\[1.2pt]1,074}} & \raisebox{-0.8pt}[\height][\depth]{\shortstack{0.322\\[1.2pt]0.164\\[1.2pt]436}} \\
\hline
57 Protein-like (64) & \raisebox{-0.8pt}[\height][\depth]{\shortstack{0.00232\\[1.2pt]0.00223\\[1.2pt]599}} & \raisebox{-0.8pt}[\height][\depth]{\shortstack{\textbf{0.00229}\\[1.2pt]0.00219\\[1.2pt]750}} & \raisebox{-0.8pt}[\height][\depth]{\shortstack{0.00493\\[1.2pt]\textbf{0.00188}\\[1.2pt]594}} & \raisebox{-0.8pt}[\height][\depth]{\shortstack{0.00419\\[1.2pt]0.00239\\[1.2pt]604}} & \raisebox{-0.8pt}[\height][\depth]{\shortstack{1.00\\[1.2pt]1.00\\[1.2pt]69}} & \raisebox{-0.8pt}[\height][\depth]{\shortstack{0.462\\[1.2pt]0.301\\[1.2pt]817}} & \raisebox{-0.8pt}[\height][\depth]{\shortstack{0.00315\\[1.2pt]0.00225\\[1.2pt]723}} \\
\hline
58 DNA (180) & \raisebox{-0.8pt}[\height][\depth]{\shortstack{\textbf{0.244}\\[1.2pt]\textbf{0.144}\\[1.2pt]1,041}} & \raisebox{-0.8pt}[\height][\depth]{\shortstack{0.257\\[1.2pt]0.158\\[1.2pt]1,180}} & \raisebox{-0.8pt}[\height][\depth]{\shortstack{0.422\\[1.2pt]0.353\\[1.2pt]2,184}} & \raisebox{-0.8pt}[\height][\depth]{\shortstack{0.323\\[1.2pt]0.300\\[1.2pt]2,945}} & \raisebox{-0.8pt}[\height][\depth]{\shortstack{0.580\\[1.2pt]0.539\\[1.2pt]5,208}} & \raisebox{-0.8pt}[\height][\depth]{\shortstack{0.451\\[1.2pt]0.410\\[1.2pt]3,285}} & \raisebox{-0.8pt}[\height][\depth]{\shortstack{0.300\\[1.2pt]0.253\\[1.2pt]732}} \\
\hline
59 Leukemia (7,129) & \raisebox{-0.8pt}[\height][\depth]{\shortstack{\textbf{0.337}\\[1.2pt]\textbf{0.256}\\[1.2pt]171}} & \raisebox{-0.8pt}[\height][\depth]{\shortstack{0.380\\[1.2pt]0.292\\[1.2pt]2,616}} & \raisebox{-0.8pt}[\height][\depth]{\shortstack{0.437\\[1.2pt]0.331\\[1.2pt]14,582}} & \raisebox{-0.8pt}[\height][\depth]{\shortstack{0.610\\[1.2pt]0.517\\[1.2pt]15,091}} & \raisebox{-0.8pt}[\height][\depth]{\shortstack{0.514\\[1.2pt]0.448\\[1.2pt]159}} & \textemdash & \raisebox{-0.8pt}[\height][\depth]{\shortstack{0.424\\[1.2pt]0.340\\[1.2pt]3,742}} \\
\hline
60 Mazda (222) & \raisebox{-0.8pt}[\height][\depth]{\shortstack{\textbf{0.0998}\\[1.2pt]\textbf{0.0181}\\[1.2pt]967}} & \raisebox{-0.8pt}[\height][\depth]{\shortstack{0.108\\[1.2pt]0.0237\\[1.2pt]1,006}} & \raisebox{-0.8pt}[\height][\depth]{\shortstack{0.336\\[1.2pt]0.252\\[1.2pt]1,928}} & \raisebox{-0.8pt}[\height][\depth]{\shortstack{0.762\\[1.2pt]0.644\\[1.2pt]2,692}} & \raisebox{-0.8pt}[\height][\depth]{\shortstack{0.815\\[1.2pt]0.807\\[1.2pt]1,193}} & \raisebox{-0.8pt}[\height][\depth]{\shortstack{0.191\\[1.2pt]0.0796\\[1.2pt]3,570}} & \raisebox{-0.8pt}[\height][\depth]{\shortstack{0.940\\[1.2pt]0.940\\[1.2pt]298}} \\
\hline
61 Mazda SCA (148) & \raisebox{-0.8pt}[\height][\depth]{\shortstack{0.117\\[1.2pt]\textbf{0.02679}\\[1.2pt]1,070}} & \raisebox{-0.8pt}[\height][\depth]{\shortstack{\textbf{0.107}\\[1.2pt]0.02680\\[1.2pt]974}} & \raisebox{-0.8pt}[\height][\depth]{\shortstack{0.500\\[1.2pt]0.4379\\[1.2pt]2,140}} & \raisebox{-0.8pt}[\height][\depth]{\shortstack{0.429\\[1.2pt]0.3404\\[1.2pt]1,821}} & \raisebox{-0.8pt}[\height][\depth]{\shortstack{0.560\\[1.2pt]0.4793\\[1.2pt]2,485}} & \raisebox{-0.8pt}[\height][\depth]{\shortstack{0.390\\[1.2pt]0.3655\\[1.2pt]1,534}} & \raisebox{-0.8pt}[\height][\depth]{\shortstack{0.782\\[1.2pt]0.6644\\[1.2pt]598}} \\
\hline
62 MOPTA08 car (124) & \raisebox{-0.8pt}[\height][\depth]{\shortstack{\textbf{0.1498}\\[1.2pt]\textbf{0.0122}\\[1.2pt]972}} & \raisebox{-0.8pt}[\height][\depth]{\shortstack{0.1503\\[1.2pt]0.0245\\[1.2pt]961}} & \raisebox{-0.8pt}[\height][\depth]{\shortstack{0.4476\\[1.2pt]0.273\\[1.2pt]1,248}} & \raisebox{-0.8pt}[\height][\depth]{\shortstack{0.6478\\[1.2pt]0.531\\[1.2pt]1,899}} & \raisebox{-0.8pt}[\height][\depth]{\shortstack{0.7867\\[1.2pt]0.780\\[1.2pt]2,103}} & \raisebox{-0.8pt}[\height][\depth]{\shortstack{0.4452\\[1.2pt]0.273\\[1.2pt]1,325}} & \raisebox{-0.8pt}[\height][\depth]{\shortstack{0.7357\\[1.2pt]0.589\\[1.2pt]461}} \\
\hline
63 Ant (888) & \raisebox{-0.8pt}[\height][\depth]{\shortstack{\textbf{0.439}\\[1.2pt]0.418\\[1.2pt]585}} & \raisebox{-0.8pt}[\height][\depth]{\shortstack{0.992\\[1.2pt]0.990\\[1.2pt]934}} & \raisebox{-0.8pt}[\height][\depth]{\shortstack{0.962\\[1.2pt]0.956\\[1.2pt]5,716}} & \raisebox{-0.8pt}[\height][\depth]{\shortstack{0.460\\[1.2pt]\textbf{0.348}\\[1.2pt]5,828}} & \raisebox{-0.8pt}[\height][\depth]{\shortstack{0.992\\[1.2pt]0.991\\[1.2pt]2,998}} & \textemdash & \raisebox{-0.8pt}[\height][\depth]{\shortstack{0.989\\[1.2pt]0.987\\[1.2pt]1,113}} \\
\hline
64 Humanoid (6,392) & \raisebox{-0.8pt}[\height][\depth]{\shortstack{\textbf{0.565}\\[1.2pt]\textbf{0.479}\\[1.2pt]2,421}} & \raisebox{-0.8pt}[\height][\depth]{\shortstack{0.594\\[1.2pt]0.486\\[1.2pt]1,900}} & \raisebox{-0.8pt}[\height][\depth]{\shortstack{0.757\\[1.2pt]0.719\\[1.2pt]10,963}} & \raisebox{-0.8pt}[\height][\depth]{\shortstack{0.800\\[1.2pt]0.728\\[1.2pt]11,076}} & \raisebox{-0.8pt}[\height][\depth]{\shortstack{0.635\\[1.2pt]0.507\\[1.2pt]127}} & \textemdash & \raisebox{-0.8pt}[\height][\depth]{\shortstack{0.699\\[1.2pt]0.645\\[1.2pt]207}} \\
\hline
65 Walker Policy (102) & \raisebox{-0.8pt}[\height][\depth]{\shortstack{0.527\\[1.2pt]\textbf{0.471}\\[1.2pt]1,187}} & \raisebox{-0.8pt}[\height][\depth]{\shortstack{\textbf{0.516}\\[1.2pt]0.492\\[1.2pt]663}} & \raisebox{-0.8pt}[\height][\depth]{\shortstack{0.538\\[1.2pt]0.516\\[1.2pt]802}} & \raisebox{-0.8pt}[\height][\depth]{\shortstack{0.544\\[1.2pt]0.505\\[1.2pt]945}} & \raisebox{-0.8pt}[\height][\depth]{\shortstack{0.576\\[1.2pt]0.535\\[1.2pt]1,635}} & \raisebox{-0.8pt}[\height][\depth]{\shortstack{0.549\\[1.2pt]0.531\\[1.2pt]755}} & \raisebox{-0.8pt}[\height][\depth]{\shortstack{0.685\\[1.2pt]0.652\\[1.2pt]1,120}} \\
\hline
66 Amlodipine MPO (128) & \raisebox{-0.8pt}[\height][\depth]{\shortstack{\textbf{0.403}\\[1.2pt]\textbf{0.331}\\[1.2pt]1,088}} & \raisebox{-0.8pt}[\height][\depth]{\shortstack{0.497\\[1.2pt]0.465\\[1.2pt]1,344}} & \raisebox{-0.8pt}[\height][\depth]{\shortstack{0.452\\[1.2pt]0.362\\[1.2pt]2,835}} & \raisebox{-0.8pt}[\height][\depth]{\shortstack{0.565\\[1.2pt]0.487\\[1.2pt]814}} & \raisebox{-0.8pt}[\height][\depth]{\shortstack{0.474\\[1.2pt]0.433\\[1.2pt]3,228}} & \raisebox{-0.8pt}[\height][\depth]{\shortstack{0.574\\[1.2pt]0.534\\[1.2pt]2,001}} & \raisebox{-0.8pt}[\height][\depth]{\shortstack{0.546\\[1.2pt]0.484\\[1.2pt]641}} \\
\hline
67 Celecoxib Rediscovery (128) & \raisebox{-0.8pt}[\height][\depth]{\shortstack{\textbf{0.563}\\[1.2pt]\textbf{0.515}\\[1.2pt]1,966}} & \raisebox{-0.8pt}[\height][\depth]{\shortstack{0.577\\[1.2pt]0.527\\[1.2pt]1,892}} & \raisebox{-0.8pt}[\height][\depth]{\shortstack{0.664\\[1.2pt]0.640\\[1.2pt]803}} & \raisebox{-0.8pt}[\height][\depth]{\shortstack{0.694\\[1.2pt]0.593\\[1.2pt]920}} & \raisebox{-0.8pt}[\height][\depth]{\shortstack{0.644\\[1.2pt]0.626\\[1.2pt]7,683}} & \raisebox{-0.8pt}[\height][\depth]{\shortstack{0.743\\[1.2pt]0.656\\[1.2pt]2,013}} & \raisebox{-0.8pt}[\height][\depth]{\shortstack{0.768\\[1.2pt]0.732\\[1.2pt]692}} \\
\hline
68 GSK3 beta (128) & \raisebox{-0.8pt}[\height][\depth]{\shortstack{0.498\\[1.2pt]0.330\\[1.2pt]1,375}} & \raisebox{-0.8pt}[\height][\depth]{\shortstack{\textbf{0.420}\\[1.2pt]\textbf{0.287}\\[1.2pt]1,211}} & \raisebox{-0.8pt}[\height][\depth]{\shortstack{0.582\\[1.2pt]0.501\\[1.2pt]977}} & \raisebox{-0.8pt}[\height][\depth]{\shortstack{0.748\\[1.2pt]0.685\\[1.2pt]985}} & \raisebox{-0.8pt}[\height][\depth]{\shortstack{0.565\\[1.2pt]0.487\\[1.2pt]4,211}} & \raisebox{-0.8pt}[\height][\depth]{\shortstack{0.666\\[1.2pt]0.535\\[1.2pt]2,081}} & \raisebox{-0.8pt}[\height][\depth]{\shortstack{0.698\\[1.2pt]0.588\\[1.2pt]719}} \\
\hline
69 Rover 500 (500) & \raisebox{-0.8pt}[\height][\depth]{\shortstack{\textbf{0.375}\\[1.2pt]\textbf{0.214}\\[1.2pt]1,886}} & \raisebox{-0.8pt}[\height][\depth]{\shortstack{0.397\\[1.2pt]0.258\\[1.2pt]2,702}} & \raisebox{-0.8pt}[\height][\depth]{\shortstack{0.613\\[1.2pt]0.504\\[1.2pt]2,547}} & \raisebox{-0.8pt}[\height][\depth]{\shortstack{0.787\\[1.2pt]0.695\\[1.2pt]2,545}} & \raisebox{-0.8pt}[\height][\depth]{\shortstack{0.650\\[1.2pt]0.560\\[1.2pt]1,225}} & \raisebox{-0.8pt}[\height][\depth]{\shortstack{0.379\\[1.2pt]0.281\\[1.2pt]12,685}} & \raisebox{-0.8pt}[\height][\depth]{\shortstack{0.936\\[1.2pt]0.936\\[1.2pt]296}} \\
\hline
70 SVM (388) & \raisebox{-0.8pt}[\height][\depth]{\shortstack{0.760\\[1.2pt]0.664\\[1.2pt]6,413}} & \raisebox{-0.8pt}[\height][\depth]{\shortstack{0.723\\[1.2pt]0.466\\[1.2pt]5,558}} & \raisebox{-0.8pt}[\height][\depth]{\shortstack{\textbf{0.356}\\[1.2pt]\textbf{0.0327}\\[1.2pt]5,853}} & \raisebox{-0.8pt}[\height][\depth]{\shortstack{0.723\\[1.2pt]0.455\\[1.2pt]5,514}} & \raisebox{-0.8pt}[\height][\depth]{\shortstack{0.938\\[1.2pt]0.916\\[1.2pt]5,463}} & \raisebox{-0.8pt}[\height][\depth]{\shortstack{0.965\\[1.2pt]0.936\\[1.2pt]14,884}} & \raisebox{-0.8pt}[\height][\depth]{\shortstack{0.988\\[1.2pt]0.988\\[1.2pt]4,753}} \\
\end{longtable}
\endgroup

%% file: main.bbl
\begin{thebibliography}{34}
\providecommand{\natexlab}[1]{#1}

\bibitem[{Binois and Wycoff(2022)}]{binois2022survey}
Binois, M.; and Wycoff, N. 2022.
\newblock A Survey on High-Dimensional {Gaussian} Process Modeling with
  Application to {Bayesian} Optimization.
\newblock \emph{ACM Transactions on Evolutionary Learning and Optimization},
  2(2): 1--26.

\bibitem[{Doumont et~al.(2025)Doumont, Fan, Maus, Gardner, Moss, and
  Pleiss}]{doumont2025still}
Doumont, C.; Fan, D.; Maus, N.; Gardner, J.~R.; Moss, H.~B.; and Pleiss, G.
  2025.
\newblock We Still Don't Understand High-Dimensional {Bayesian} Optimization.
\newblock arXiv:2512.00170.

\bibitem[{Du et~al.(2026)Du, Yu, Xie, Zheng, Zhan, Du, Hu, Wang, and
  Jiang}]{du2026metabbo}
Du, Y.; Yu, H.; Xie, X.; Zheng, Y.; Zhan, L.; Du, Y.; Hu, C.; Wang, B.; and
  Jiang, J. 2026.
\newblock Meta-Black-Box Optimization with Bi-Space Landscape Analysis and
  Dual-Control Mechanism for {SAEA}.
\newblock In \emph{Proceedings of the AAAI Conference on Artificial
  Intelligence}, volume~40, 36891--36899.

\bibitem[{Eriksson and Jankowiak(2021)}]{eriksson2021high}
Eriksson, D.; and Jankowiak, M. 2021.
\newblock High-Dimensional {Bayesian} Optimization with Sparse Axis-Aligned
  Subspaces.
\newblock In \emph{Proceedings of the Thirty-Seventh Conference on Uncertainty
  in Artificial Intelligence}, volume 161 of \emph{Proceedings of Machine
  Learning Research}, 493--503. PMLR.

\bibitem[{Eriksson et~al.(2019)Eriksson, Pearce, Gardner, Turner, and
  Poloczek}]{eriksson2019scalable}
Eriksson, D.; Pearce, M.; Gardner, J.~R.; Turner, R.; and Poloczek, M. 2019.
\newblock Scalable Global Optimization via Local Bayesian Optimization.
\newblock In \emph{Advances in Neural Information Processing Systems},
  volume~32, 5497--5508.

\bibitem[{Frazier(2018)}]{frazier2018tutorial}
Frazier, P.~I. 2018.
\newblock A Tutorial on Bayesian Optimization.
\newblock arXiv:1807.02811.

\bibitem[{Graf et~al.(2011)Graf, Kriegel, Schubert, P{\"o}lsterl, and
  Cavallaro}]{graf2011relative}
Graf, F.; Kriegel, H.-P.; Schubert, M.; P{\"o}lsterl, S.; and Cavallaro, A.
  2011.
\newblock Relative Location of {CT} Slices on Axial Axis.
\newblock UCI Machine Learning Repository.

\bibitem[{Grinsztajn et~al.(2026)Grinsztajn, Fl{\"o}ge, Key, Birkel
  et~al.}]{grinsztajn2026tabpfn3}
Grinsztajn, L.; Fl{\"o}ge, K.; Key, O.; Birkel, F.; et~al. 2026.
\newblock {TabPFN}-3: Technical Report.
\newblock arXiv:2605.13986.

\bibitem[{Han, Arora, and Scarlett(2021)}]{han2021tree}
Han, E.; Arora, I.; and Scarlett, J. 2021.
\newblock High-Dimensional Bayesian Optimization via Tree-Structured Additive
  Models.
\newblock In \emph{Proceedings of the AAAI Conference on Artificial
  Intelligence}, volume~35, 7630--7638.

\bibitem[{Hansen et~al.(2021)Hansen, Auger, Ros, Mersmann, Tu{\v{s}}ar, and
  Brockhoff}]{hansen2021coco}
Hansen, N.; Auger, A.; Ros, R.; Mersmann, O.; Tu{\v{s}}ar, T.; and Brockhoff,
  D. 2021.
\newblock {COCO}: A Platform for Comparing Continuous Optimizers in a Black-Box
  Setting.
\newblock \emph{Optimization Methods and Software}, 36(1): 114--144.

\bibitem[{Hollmann et~al.(2023)Hollmann, M{\"u}ller, Eggensperger, and
  Hutter}]{hollmann2023tabpfn}
Hollmann, N.; M{\"u}ller, S.; Eggensperger, K.; and Hutter, F. 2023.
\newblock {TabPFN}: A Transformer That Solves Small Tabular Classification
  Problems in a Second.
\newblock In \emph{International Conference on Learning Representations}.

\bibitem[{Hvarfner, Hellsten, and Nardi(2024)}]{hvarfner2024vanilla}
Hvarfner, C.; Hellsten, E.~O.; and Nardi, L. 2024.
\newblock Vanilla {Bayesian} Optimization Performs Great in High Dimensions.
\newblock In \emph{Proceedings of the 41st International Conference on Machine
  Learning}, volume 235 of \emph{Proceedings of Machine Learning Research},
  20793--20817. PMLR.

\bibitem[{Jamil and Yang(2013)}]{jamil2013literature}
Jamil, M.; and Yang, X.-S. 2013.
\newblock A Literature Survey of Benchmark Functions for Global Optimization
  Problems.
\newblock \emph{International Journal of Mathematical Modelling and Numerical
  Optimisation}, 4(2): 150--194.

\bibitem[{Jones and Anjos(2025)}]{jones2025mopta08}
Jones, D.; and Anjos, M. 2025.
\newblock {MOPTA} 2008 Jones Benchmark.
\newblock Edinburgh DataShare dataset.

\bibitem[{Jones, Schonlau, and Welch(1998)}]{jones1998efficient}
Jones, D.~R.; Schonlau, M.; and Welch, W.~J. 1998.
\newblock Efficient Global Optimization of Expensive Black-Box Functions.
\newblock \emph{Journal of Global Optimization}, 13: 455--492.

\bibitem[{Kandasamy, Schneider, and Poczos(2015)}]{kandasamy2015high}
Kandasamy, K.; Schneider, J.; and Poczos, B. 2015.
\newblock High Dimensional Bayesian Optimisation and Bandits via Additive
  Models.
\newblock In \emph{Proceedings of the 32nd International Conference on Machine
  Learning}, volume~37 of \emph{Proceedings of Machine Learning Research},
  295--304. PMLR.

\bibitem[{Kohira et~al.(2018)Kohira, Kemmotsu, Oyama, and
  Tatsukawa}]{kohira2018proposal}
Kohira, T.; Kemmotsu, H.; Oyama, A.; and Tatsukawa, T. 2018.
\newblock Proposal of Benchmark Problem Based on Real-World Car Structure
  Design Optimization.
\newblock In \emph{Proceedings of the Genetic and Evolutionary Computation
  Conference Companion}, GECCO '18, 183--184. ACM.

\bibitem[{Letham et~al.(2020)Letham, Calandra, Rai, and
  Bakshy}]{letham2020reexamining}
Letham, B.; Calandra, R.; Rai, A.; and Bakshy, E. 2020.
\newblock Re-Examining Linear Embeddings for High-Dimensional {Bayesian}
  Optimization.
\newblock In \emph{Advances in Neural Information Processing Systems},
  volume~33, 1546--1558.

\bibitem[{Mania, Guy, and Recht(2018)}]{mania2018simple}
Mania, H.; Guy, A.; and Recht, B. 2018.
\newblock Simple Random Search of Static Linear Policies {Is} Competitive for
  Reinforcement Learning.
\newblock In \emph{Advances in Neural Information Processing Systems},
  volume~31.

\bibitem[{M{\"u}ller et~al.(2023)M{\"u}ller, Feurer, Hollmann, and
  Hutter}]{muller2023pfns4bo}
M{\"u}ller, S.; Feurer, M.; Hollmann, N.; and Hutter, F. 2023.
\newblock {PFN}s4{BO}: In-Context Learning for Bayesian Optimization.
\newblock In \emph{Proceedings of the 40th International Conference on Machine
  Learning}, volume 202 of \emph{Proceedings of Machine Learning Research},
  25444--25470. PMLR.

\bibitem[{M{\"u}ller et~al.(2022)M{\"u}ller, Hollmann, Pineda~Arango, Grabocka,
  and Hutter}]{muller2022transformers}
M{\"u}ller, S.; Hollmann, N.; Pineda~Arango, S.; Grabocka, J.; and Hutter, F.
  2022.
\newblock Transformers Can Do Bayesian Inference.
\newblock In \emph{International Conference on Learning Representations}.

\bibitem[{Nayebi, Munteanu, and Poloczek(2019)}]{nayebi2019framework}
Nayebi, A.; Munteanu, A.; and Poloczek, M. 2019.
\newblock A Framework for {Bayesian} Optimization in Embedded Subspaces.
\newblock In \emph{Proceedings of the 36th International Conference on Machine
  Learning}, volume~97 of \emph{Proceedings of Machine Learning Research},
  4752--4761. PMLR.

\bibitem[{Papenmeier, Nardi, and Poloczek(2022)}]{papenmeier2023increasing}
Papenmeier, L.; Nardi, L.; and Poloczek, M. 2022.
\newblock Increasing the Scope as You Learn: Adaptive {Bayesian} Optimization
  in Nested Subspaces.
\newblock In \emph{Advances in Neural Information Processing Systems},
  volume~35, 11586--11601.

\bibitem[{Papenmeier, Nardi, and Poloczek(2023)}]{papenmeier2023bounce}
Papenmeier, L.; Nardi, L.; and Poloczek, M. 2023.
\newblock Bounce: Reliable High-Dimensional {Bayesian} Optimization for
  Combinatorial and Mixed Spaces.
\newblock In \emph{Advances in Neural Information Processing Systems},
  volume~36, 1764--1793.

\bibitem[{Papenmeier, Poloczek, and Nardi(2025)}]{papenmeier2025understanding}
Papenmeier, L.; Poloczek, M.; and Nardi, L. 2025.
\newblock Understanding High-Dimensional Bayesian Optimization.
\newblock In \emph{Proceedings of the 42nd International Conference on Machine
  Learning}, volume 267 of \emph{Proceedings of Machine Learning Research},
  47902--47923. PMLR.

\bibitem[{Rolland et~al.(2018)Rolland, Scarlett, Bogunovic, and
  Cevher}]{rolland2018high}
Rolland, P.; Scarlett, J.; Bogunovic, I.; and Cevher, V. 2018.
\newblock High-Dimensional {Bayesian} Optimization via Additive Models with
  Overlapping Groups.
\newblock In \emph{Proceedings of the Twenty-First International Conference on
  Artificial Intelligence and Statistics}, volume~84 of \emph{Proceedings of
  Machine Learning Research}, 298--307. PMLR.

\bibitem[{{\v{S}}ehi{\'c} et~al.(2022){\v{S}}ehi{\'c}, Gramfort, Salmon, and
  Nardi}]{sehic2022lassobench}
{\v{S}}ehi{\'c}, K.; Gramfort, A.; Salmon, J.; and Nardi, L. 2022.
\newblock {LassoBench}: A High-Dimensional Hyperparameter Optimization
  Benchmark Suite for {Lasso}.
\newblock In \emph{Proceedings of the First International Conference on
  Automated Machine Learning}, volume 188 of \emph{Proceedings of Machine
  Learning Research}, 2/1--24. PMLR.

\bibitem[{Shahriari et~al.(2016)Shahriari, Swersky, Wang, Adams, and
  de~Freitas}]{shahriari2016taking}
Shahriari, B.; Swersky, K.; Wang, Z.; Adams, R.~P.; and de~Freitas, N. 2016.
\newblock Taking the Human Out of the Loop: A Review of Bayesian Optimization.
\newblock \emph{Proceedings of the IEEE}, 104(1): 148--175.

\bibitem[{Snoek, Larochelle, and Adams(2012)}]{snoek2012practical}
Snoek, J.; Larochelle, H.; and Adams, R.~P. 2012.
\newblock Practical Bayesian Optimization of Machine Learning Algorithms.
\newblock In \emph{Advances in Neural Information Processing Systems},
  volume~25, 2951--2959.

\bibitem[{Stanton et~al.(2024)Stanton, Alberstein, Frey, Watkins, and
  Cho}]{stanton2024closed}
Stanton, S.; Alberstein, R.; Frey, N.; Watkins, A.; and Cho, K. 2024.
\newblock Closed-Form Test Functions for Biophysical Sequence Optimization
  Algorithms.
\newblock arXiv:2407.00236.

\bibitem[{Todorov, Erez, and Tassa(2012)}]{todorov2012mujoco}
Todorov, E.; Erez, T.; and Tassa, Y. 2012.
\newblock {MuJoCo}: A Physics Engine for Model-Based Control.
\newblock In \emph{2012 IEEE/RSJ International Conference on Intelligent Robots
  and Systems}, 5026--5033.

\bibitem[{Wang et~al.(2016)Wang, Hutter, Zoghi, Matheson, and
  de~Freitas}]{wang2016bayesian}
Wang, Z.; Hutter, F.; Zoghi, M.; Matheson, D.; and de~Freitas, N. 2016.
\newblock Bayesian Optimization in a Billion Dimensions via Random Embeddings.
\newblock \emph{Journal of Artificial Intelligence Research}, 55: 361--387.

\bibitem[{Yu, Picard, and Ahmed(2026)}]{yu2026gitbo}
Yu, R. T.-Y.; Picard, C.; and Ahmed, F. 2026.
\newblock {GIT-BO}: High-Dimensional Bayesian Optimization with Tabular
  Foundation Models.
\newblock arXiv:2505.20685.

\bibitem[{Ziomek and Bou-Ammar(2023)}]{ziomek2023random}
Ziomek, J.; and Bou-Ammar, H. 2023.
\newblock Are Random Decompositions All We Need in High-Dimensional {Bayesian}
  Optimisation?
\newblock In \emph{Proceedings of the 40th International Conference on Machine
  Learning}, volume 202 of \emph{Proceedings of Machine Learning Research},
  43347--43368. PMLR.

\end{thebibliography}
